\pdfoutput=1
\documentclass[10pt,twocolumn,letterpaper]{article}
\usepackage[pagenumbers]{cvpr}%
\usepackage{amsmath,amssymb,booktabs,array}
\usepackage{multirow}
\usepackage{colortbl}
\usepackage{afterpage}
\newif\ifrevmarks\revmarksfalse

\newcommand{\rsret}{\mbox{RegionSeek\textsubscript{ret}}}\newcommand{\rsplus}{\mbox{RegionSeek\textsuperscript{+}}}\newcommand{\rsplusho}{\mbox{RegionSeek\textsuperscript{+}-Heldout}}%
\usepackage[above]{placeins}
\usepackage[normalem]{ulem}
\ifrevmarks
\newcommand{\latestedit}{\bgroup\markoverwith{\textcolor{yellow!40}{\rule[-0.5ex]{2pt}{2.6ex}}}\ULon}
\else\newcommand{\latestedit}[1]{#1}\fi
\ifrevmarks\else\fi%

\newlength{\tabedge}

\definecolor{cvprblue}{rgb}{0.21,0.49,0.74}
\usepackage[pagebackref,breaklinks,colorlinks,allcolors=cvprblue]{hyperref}
\title{Text-Guided Protein Region Retrieval and Grounding\\via Residue-Level Matching}
\author{Chenchen Han\textsuperscript{1,2}\qquad Fajie Yuan\textsuperscript{2,*}\\[0.5ex]
\textsuperscript{1}Zhejiang University\qquad \textsuperscript{2}Westlake University}
\begin{document}
\maketitle
\begin{abstract}
Searching proteins with a functional description raises two questions: which proteins carry the function, and where it resides. Such functions often map to a domain or motif spanning a small region and recurring across families, yet existing text--protein retrieval models score whole proteins without linking text to residues.
We formulate text-guided protein region search, retrieving proteins and locating matching regions, and build a sequence-split benchmark whose grounded-retrieval metric requires both protein relevance and region overlap (IoU $\geq 0.5$).
To learn this task, we propose region-in-context alignment, tying each description to its annotated region's residues while encoding the full protein, supervised by InterPro annotations drawn from a pool of 5.2 billion UniParc region instances.
RegionSeek pairs a late-interaction residue-level retriever with a query-conditioned cross-attention grounder, deploying as a three-stage search via compressed residue indexing and a millisecond curve detector, alongside a joint global--local extension (\rsplus{}) for unlocalized and cross-ontology queries.
On 4,357 queries over 13,720 test proteins, RegionSeek reaches 66.07\% grounded-retrieval MAP@100 and 82.61\% Family Recall@100 (more than doubling ProTrek-650M with complete-protein predictions, 29.97\% and 34.89\%), exceeds ProTrek-650M by 28.0 points in text-to-protein MAP@100, and keeps a 30.87-point grounded lead with one million distractors (46.62\% versus 15.75\%; 44.29\% with a 7$\times$ smaller 4-bit index).
Against an exact same-data single-vector control using the same grounder, RegionSeek leads by 5.44 text-to-protein and 4.08 grounded MAP@100 points (widening to 9.99 and 8.03 at one million distractors) and surpasses its full top-100 grounding (8.26\,s) in both grounded MAP@100 and Family Recall@100 by $k=10$ (0.86\,s estimated latency).
Beyond InterPro task training, controlled checkpoints transfer to absent families, low-identity regions, and held-out labels, while \rsplus{} improves GO and M-CSA retrieval and the grounder localizes curated catalytic residues (12.33\% versus 2.24\% top-1).
\end{abstract}

\section{Introduction}
\label{sec:intro}
\begingroup\renewcommand\thefootnote{}\footnotetext{\textsuperscript{*}Corresponding author.}\endgroup
\begin{figure}[t]
\centering
\includegraphics[width=\columnwidth]{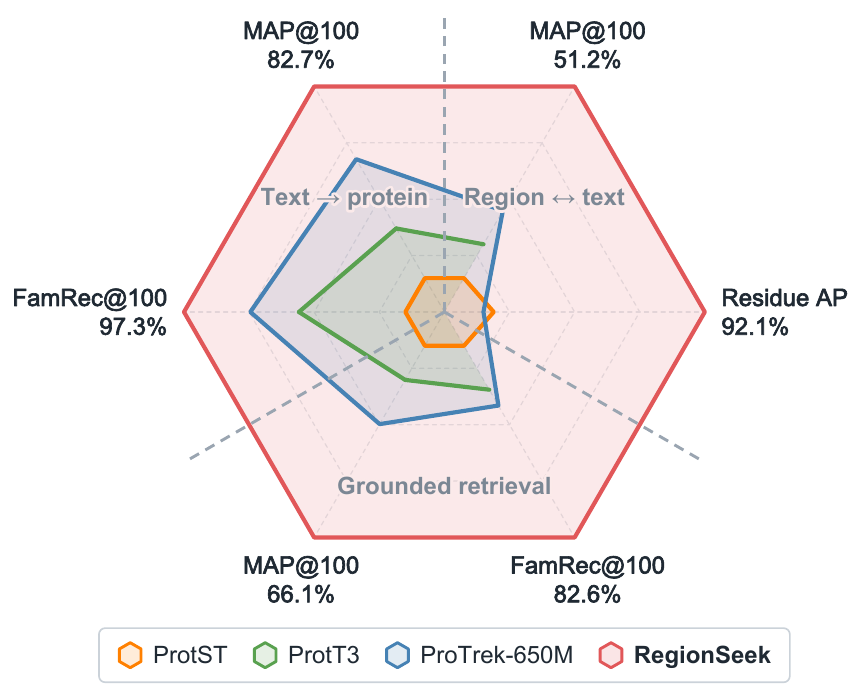}
\caption{\textbf{Joint protein region retrieval and grounding from text.} RegionSeek aligns text with protein regions: a retriever scores proteins by residue-level similarity, and a grounder localizes the matching residues in each retrieved protein. With this residue-level design, it leads on all six metrics and more than doubles ProTrek-650M in grounded-retrieval MAP@100, Family Recall@100 and region-to-text MAP@100 (2.2$\times$, 2.4$\times$ and 2.7$\times$).}
\label{fig:main-results-radar}
\vspace{-0.75mm}%
\end{figure}

\afterpage{\afterpage{\begin{table}[t]
\centering\scriptsize
\setlength{\tabcolsep}{4.8pt}
\renewcommand{\arraystretch}{1.08}
\caption{\protect\textbf{Comparison with related paradigms.} Granularity: what a positive text is aligned with. Scoring: how a candidate is scored against the text (Max over queries: maximum similarity over Q-Former query vectors). Retrieval: designed and evaluated for searching a collection. Grounding: returns the region that matches the text.}
\label{tab:method-comparison}
\begin{tabular*}{\linewidth}{@{\hspace{\tabedge}\extracolsep{\fill}}lcccc@{\hspace{\tabedge}}}
\toprule
\textbf{Method} & \textbf{Granularity} & \textbf{Scoring} & \textbf{Retrieval} & \textbf{Grounding} \\
\midrule
ProTrek~\cite{su2024protrek} & Protein & Global vector & \checkmark & $\times$ \\
ProtT3~\cite{liu2024prott3} & Protein & Max over queries & \checkmark & $\times$ \\
BLIP-2~\cite{li2023blip2} & Image & Max over queries & \checkmark & $\times$ \\
FILIP~\cite{yao2022filip} & Image & Token MaxSim & \checkmark & $\times$ \\
ColBERT~\cite{khattab2020colbert} & Document & Token MaxSim & \checkmark & $\times$ \\
MDETR~\cite{kamath2021mdetr} & Image region & -- & $\times$ & \checkmark \\
ProLoc~\cite{liu2026proloc} & Protein region & -- & $\times$ & \checkmark \\
\midrule
RegionSeek & Protein region & Token MaxSim & \checkmark & \checkmark \\
\bottomrule
\end{tabular*}
\vspace{-0.75mm}%
\end{table}
}}
A biological feature described in text---such as a RING zinc-finger domain or an active site---may be confined to a small region of a protein yet recur across different protein families.
Searching for such a feature therefore calls for finding relevant proteins across protein families and locating the matching regions within each protein.

Sequence search~\cite{altschul1990blast,steinegger2017mmseqs2,su2024protrek,cohn2026protocol} finds homologous proteins from a representative sequence, whereas text lets users specify the desired biological property directly.
InterPro, a database of annotated protein families, domains and functional sites, annotates such features with sequence locations~\cite{blum2025interpro,jones2014interproscan}, but annotation-based search requires first identifying the relevant entries or signatures.
Text--protein retrieval models~\cite{su2024protrek,xu2023protst,liu2024prott3} allow users to search protein databases directly with natural-language descriptions.
Their protein-level scores and training pairs do not link a description to the residues it refers to, so local matches in otherwise dissimilar proteins can be missed.

We formulate text-guided protein region search: given a textual description, retrieve the proteins in a database that contain a matching region and locate that region in each retrieved protein.
Grounded retrieval counts a retrieved protein as correct only if it is relevant and its predicted region overlaps the annotation; Family Recall measures coverage of the relevant protein families.

\begin{figure*}[t]
\centering
\includegraphics[width=\textwidth]{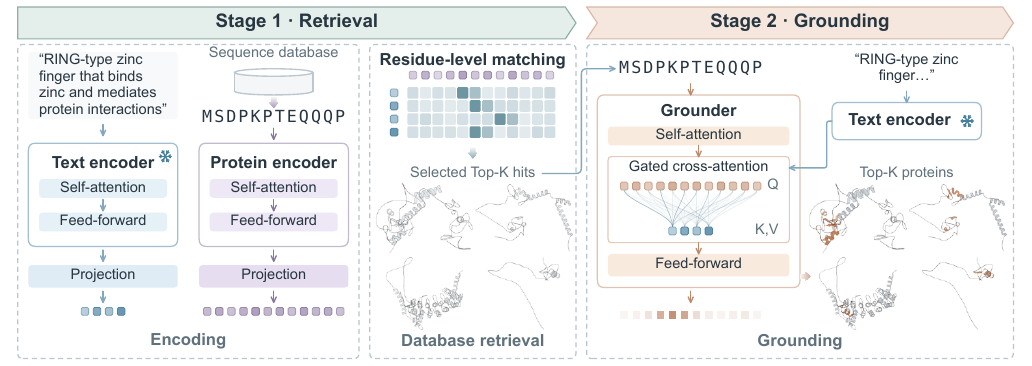}
\caption[Two-component architecture: protein retrieval and query-conditioned grounding.]{\textbf{Two-component architecture: protein retrieval and query-conditioned grounding.} The retriever (left) encodes text tokens (blue) and residues (purple) separately and ranks proteins by mean-MaxSim. The grounder (right) gives each residue of the Top-$K$ proteins a query-conditioned probability, thresholded into regions (orange), and keeps the ranking. At scalable deployment, compressed residue indexing and a millisecond curve detector bridge retrieval and top-$k$ grounding in a three-stage inference pipeline (Sec.~\ref{sec:method-inference}). Sequences and links are schematic; structures: AlphaFold DB~\cite{bertoni2026alphafolddb}.}
\label{fig:model-framework}
\vspace{-0.75mm}%
\end{figure*}

Our approach aligns text with protein regions in their sequence context: each region is encoded within the full protein, while the supervision ties the description to the residues of that region. We call this region-in-context alignment.
We introduce RegionSeek, a sequence-based, two-component architecture built on this alignment (Fig.~\ref{fig:model-framework}, Table~\ref{tab:method-comparison}).
Its retriever keeps residue-level protein representations and ranks complete proteins by local matches between the description and residues, which allows region supervision without degrading ranking and improves retrieval over a same-data single-vector control on multidomain proteins and large libraries.
Its grounder uses the annotated regions as residue-wise targets and predicts the matching residues in each retrieved protein without reranking.
At deployment, this two-component architecture unfolds into a three-stage inference pipeline---compressed residue-index retrieval, millisecond curve-based localization on the retriever's residue scores, and cross-attention grounding on only the top $k$ hits---cutting query latency fivefold and index storage sevenfold within 0.71 MAP@100 points (Fig.~\ref{fig:si-grounder-budget}, Table~\ref{tab:si-funnel}).
For unlocalized and cross-ontology functional queries beyond InterPro, a lightweight joint global--local extension (\rsplus{}) attaches a parallel protein-level head to the same encoder pass without changing the grounder (Sec.~\ref{sec:method-retrieval}).

Our contributions are:
\begin{itemize}
\item \textbf{Task and benchmark.} We formulate text-guided protein region search---jointly retrieving proteins and localizing matching regions---and build a sequence-split InterPro benchmark evaluating grounded retrieval, family coverage, and residue localization on unseen proteins (benchmark and code to be released).
\item \textbf{Unified architecture and scalable inference.} We introduce region-in-context alignment and RegionSeek, pairing a residue-level retriever with a query-conditioned grounder trained from a pool of 5.2 billion UniParc region instances, a compressed three-stage inference pipeline (residual indexing, millisecond curve localization, and top-$k$ grounding), and a parallel global--local head (\rsplus{}) for unlocalized queries.
\item \textbf{Retrieval, localization, and scaling gains.} RegionSeek more than doubles ProTrek-650M (complete-protein predictions) in grounded retrieval (66.07\% MAP@100, 82.61\% Family Recall@100; Table~\ref{tab:main-results}, Fig.~\ref{fig:main-results-radar}) and keeps a 30.87-point lead at one million distractors (28.54 with a 4-bit index, 4.5$\times$ ProTrek's FP32 storage and 7$\times$ smaller than FP32 residues; Table~\ref{tab:si-distractors}). Against an exact same-data single-vector control sharing the same grounder, it leads overall (+5.44 / +4.08 MAP@100), widens its margin on multidomain proteins and million-scale libraries (+9.99 / +8.03; Fig.~\ref{fig:scale-poolwhole}), cuts estimated query latency fivefold at top-20 (1.68--1.69\,s), and surpasses full top-100 single-vector grounding in both grounded MAP@100 and Family Recall@100 using a tenth of the grounder budget (Fig.~\ref{fig:si-grounder-budget}, Table~\ref{tab:si-funnel}).
\item \textbf{Biological generalization.} Controlled checkpoints generalize beyond families and labels seen during task training: UniProtKB@12M beats ProTrek-650M on absent multi-family functions and low-identity regions ($<$30\% local identity or no qualifying alignment; Fig.~\ref{fig:family-generalization}), while \rsplusho{} surpasses ProTrek-650M across all four reported metrics on 940 evaluable held-out queries (Table~\ref{tab:withheld}); \rsplus{} improves GO and M-CSA retrieval (Table~\ref{tab:si-mcsa-e2e}); and the grounder localizes curated M-CSA catalytic residues at 12.33\% versus 2.24\% top-1 overall and 12.95\% versus 2.16\% without InterPro site annotations (Table~\ref{tab:si-mcsa}).
\end{itemize}

\section{Related Work}

\paragraph{Text--protein retrieval.}
OntoProtein incorporates Gene Ontology knowledge into protein pretraining~\cite{zhang2022ontoprotein}, while ProtCLIP learns segment-level information through text-guided segment reconstruction and alignment~\cite{zhou2025protclip}. FunBind contrastively aligns protein sequences with text descriptions, domain annotations, structures and GO terms for zero-shot function prediction~\cite{boadu2026funbind}, and ProteinDT aligns text with proteins for text-guided protein design~\cite{liu2025proteindt}.
For direct text-based search, ProtST aligns protein-level representations with biomedical descriptions~\cite{xu2023protst}, and ProTrek aligns protein sequence, structure and functional text for cross-modal retrieval~\cite{su2024protrek}.
ProtT3 instead compares text with multiple protein-conditioned Q-Former query vectors and can refine candidate rankings with a protein--text matching reranker~\cite{liu2024prott3}.
ProCyon retrieves proteins or supplied domain sequences with instruction-conditioned query embeddings by global-vector similarity~\cite{queen2024procyon}.

\paragraph{Text-conditioned grounding.}
Grounding associates a description with a location within an object~\cite{mao2016generation}.
MDETR and GLIP learn language-conditioned image-region alignment~\cite{kamath2021mdetr,li2022glip}, while video corpus moment retrieval searches a collection for both a relevant video and its matching temporal segment~\cite{escorcia2019temporal,lei2020tvr}.
In proteins, PFresGO uses GO-aware attention to analyze functionally relevant residues in an annotation setting~\cite{pan2023pfresgo}.
More directly, ProLoc predicts functional spans within a supplied protein that is assumed to carry the queried function~\cite{liu2026proloc}; its weights are unreleased, so it cannot be evaluated as a baseline.
Our task also requires finding relevant proteins in a database before grounding the description.

\paragraph{Fine-grained matching and staged inference.}
ColBERT and ColBERTv2 rank documents through late interaction between independently encoded token representations~\cite{khattab2020colbert,santhanam2022colbertv2}, while FILIP uses token-wise maximum-similarity (MaxSim) matching for image--text pretraining~\cite{yao2022filip}, and RegionCLIP aligns image-region features with region-level concepts~\cite{zhong2022regionclip}.
ProtoCol applies such residue-level MaxSim to protein homolog search with a protein query~\cite{cohn2026protocol}; RegionSeek instead matches text tokens to residues and localizes the matched region.
BLIP-2 and ProtT3 use a retrieve-then-rerank inference pipeline, applying richer cross-modal interaction to selected candidates~\cite{li2023blip2,liu2024prott3}.
RegionSeek restricts token-level matching to the annotated region during training and scores complete proteins at search time (Table~\ref{tab:method-comparison}); unlike retrieve-then-rerank methods, its localization stages predict the region in each retrieved protein while retaining the ranking.

\section{Method}
\label{sec:method}
RegionSeek aligns each description with the residues of its annotated region, while encoding the whole protein to keep their sequence context (Secs.~\ref{sec:method-task}--\ref{sec:method-retrieval}). At search time region boundaries are unknown, so RegionSeek uses a two-component architecture (Fig.~\ref{fig:model-framework}): the retriever encodes the database once independently of the query and ranks complete proteins by residue-level matches (Sec.~\ref{sec:method-retrieval}), while a query-conditioned grounder predicts the matching residues in each Top-$K$ protein without changing the ranking (Sec.~\ref{sec:method-cross-encoder}).
\subsection{Task formulation and regional supervision}
\label{sec:method-task}
Given a text query $t$ and a protein database $\mathcal{D}$, the task is to retrieve proteins containing a region that matches the description and identify that region within each hit. The output is a ranked list of proteins, each accompanied by a set of predicted residue positions.

We use InterPro region annotations and their descriptions as regional supervision~\cite{blum2025interpro}.
Let $x=(x_1,\ldots,x_L)$ denote a protein sequence of length $L$, where $x_i$ is its $i$th amino acid. An annotated region is represented by the set $R\subseteq\{1,\ldots,L\}$ of positions it occupies in the sequence; the region may comprise multiple disjoint fragments. The InterPro label $y$ supplies a description $t_y$, formed from its name and abstract. Because InterPro entries form a parent--child hierarchy, a protein carrying label $y$ or one of its descendants is treated as carrying the function described by $t_y$; this rule determines the negatives of the retriever (Sec.~\ref{sec:method-retrieval}) and the targets of the grounder (Sec.~\ref{sec:method-cross-encoder}).

\subsection{Region-supervised protein retrieval}
\label{sec:method-retrieval}
The retriever independently encodes the protein and query, retaining one representation $h_i$ per residue and one representation $g_j$ per text token. Linear projections map them into a shared space, followed by normalization:
\begin{equation}
 u_i=\frac{W_s h_i}{\|W_s h_i\|_2},\qquad
 v_j=\frac{W_t g_j}{\|W_t g_j\|_2},
\end{equation}
where $W_s$ and $W_t$ are trainable projections.

\paragraph{Region--text training.}
Each training positive pairs a description with one sampled region instance $R$ of its InterPro label. The protein is encoded in its sequence context, and the residue representations within $R$ are used for matching---the core of region-in-context alignment. We use mean-MaxSim late interaction~\cite{khattab2020colbert,yao2022filip,cohn2026protocol}: each of the description's $M$ retained text tokens (excluding special, padding and punctuation-only tokens) is matched to its most similar residue within $R$, and these matches are averaged to score the positive text--region pair:
\begin{equation}
 S(t,R)=\frac{1}{M}\sum_{j=1}^{M}\max_{i\in R}v_j^\top u_i.
 \label{eq:region-score}
\end{equation}
In the reverse direction, each residue in $R$ is matched to its most similar text token, and these matches are averaged to score the region--text pair. The two directional contrastive losses~\cite{radford2021clip} receive equal weight.

For each description, negatives are the other proteins in the batch that do not carry the described function (Sec.~\ref{sec:method-task}), together with the residues of its own protein outside all annotated regions, scored with the same mean-MaxSim rule. The exact negative-filtering rules, loss and encoder settings are detailed in Supp.~\ref{sec:si-retriever-training}, and the separate effects of region supervision and residue-level matching are analyzed in Sec.~\ref{sec:ablations} and Supp.~\ref{sec:si-region-in-context}.

\paragraph{Joint global--local alignment (\rsplus{}).}
While the base retriever aligns text purely at the residue level from region-annotated InterPro entries, many functional annotations---such as Gene Ontology terms, whole-protein Swiss-Prot records, and non-positional protein--text pairs---describe protein-level properties without residue boundaries and span vocabularies beyond InterPro.
To combine fine-grained residue matching with whole-protein semantics in a single encoder pass, \rsplus{} continues retriever training on mixed InterPro, Swiss-Prot, GO, and ProTrek pairs while adding a parallel protein-level head on the encoder's first-token (CLS) representation.
In the residue-level contrastive objective, region- and span-annotated pairs continue to supervise their residue spans, whereas unlocalized pairs supervise the full sequence; simultaneously, the CLS head is trained on every example to match the frozen text-level embedding with an InfoNCE loss of weight 0.5.
At search time, \rsplus{} ranks proteins by averaging the per-query z-scored local (MaxSim) and global (protein-level) scores, leaving the grounder unchanged (Supp.~\ref{sec:si-protrek-continuations}).

\subsection{Query-conditioned region grounding}
\label{sec:method-cross-encoder}
The grounder processes the query and each retrieved protein jointly to identify the matching residues. It is a cross-encoder initialized from the retriever after UniProtKB training (Sec.~\ref{sec:experiments}), with gated cross-attention from residues to text tokens inserted in every protein-encoder block. The gates are initialized to zero. A residue classification head maps the query-conditioned residue representations to sigmoid probabilities $p_i(t,x)$ of belonging to the described region.

The grounder is trained with residue-wise binary cross-entropy against targets derived from the annotations. For the matched description, the target-region mask combines all regions annotated with the query label or its descendants. Positions covered by ancestor annotations but not by this mask are ignored. The remaining valid residues outside the mask form the background. Because the described region can cover only a small fraction of the protein, target-region and background residues are averaged separately, and target-region residues receive half of the loss weight. To make predictions depend on the query, the other half is shared equally between the background and a randomly sampled mismatched description whose targets are all zero. Mask construction, mismatch sampling and empty-background handling are detailed in Supp.~\ref{sec:si-grounder-training}.

\begin{table*}[t]
\centering\small
\setlength{\tabcolsep}{3pt}
\renewcommand{\arraystretch}{1.08}
\caption{\textbf{Main results on the test split.} Grounded: grounded retrieval; +100k: 100,000 benchmark-negative UniProtKB proteins added (Supp.~\ref{sec:si-distractors}). Baselines predict the complete protein in Grounded (shared-grounder controls in Sec.~\ref{sec:main-results} and Fig.~\ref{fig:si-grounder-budget}) and encode the full protein in Region $\to$ text. All metrics at cutoff 100, in \%.}
\label{tab:main-results}
\begin{tabular*}{\linewidth}{@{\hspace{\tabedge}\extracolsep{\fill}}l*{10}{w{c}{1.2cm}}@{\hspace{\tabedge}}}
\toprule
\multirow{2}{*}[-0.5ex]{\textbf{Method}} & \multicolumn{2}{c}{\textbf{Grounded}} & \multicolumn{2}{c}{\textbf{Grounded +100k}} & \multicolumn{2}{c}{\textbf{Text $\boldsymbol{\to}$ protein}} & \multicolumn{2}{c}{\makebox[0pt]{\textbf{Text $\boldsymbol{\to}$ protein +100k}}} & \multicolumn{2}{c}{\textbf{Region $\boldsymbol{\to}$ text}} \\
\cmidrule(lr){2-3}\cmidrule(lr){4-5}\cmidrule(lr){6-7}\cmidrule(lr){8-9}\cmidrule(l){10-11}
 & \textbf{MAP} & \textbf{FamRec} & \textbf{MAP} & \textbf{FamRec} & \textbf{MAP} & \textbf{FamRec} & \textbf{MAP} & \textbf{FamRec} & \textbf{MAP} & \textbf{MRR} \\
\midrule
ProtST~\cite{xu2023protst} & 5.04 & 13.29 & 2.35 & 8.49 & 8.84 & 29.04 & 4.19 & 16.92 & 1.87 & 1.99 \\
ProtT3~\cite{liu2024prott3} & 15.90 & 29.16 & 9.79 & 22.29 & 27.97 & 61.87 & 17.34 & 45.78 & 10.60 & 10.96 \\
ProTrek-650M~\cite{su2024protrek} & 29.97 & 34.89 & 21.36 & 27.69 & 54.63 & 76.86 & 38.83 & 61.54 & 19.23 & 19.67 \\
\midrule
RegionSeek & \textbf{66.07} & \textbf{82.61} & \textbf{57.29} & \textbf{81.25} & \textbf{82.65} & \textbf{97.33} & \textbf{71.49} & \textbf{95.71} & \textbf{51.24} & \textbf{52.08} \\
\bottomrule
\end{tabular*}
\vspace{-0.75mm}%
\end{table*}

\subsection{\texorpdfstring{Inference}{Inference}}
\label{sec:method-inference}
The database is encoded once into residue representations. For a new query, the retriever encodes the text and scores every protein. Candidate region boundaries are not provided at this stage, so the matching rule of Eq.~\eqref{eq:region-score} is applied over all $L$ residue representations of each complete protein:
\begin{equation}
 S(t,x)=\frac{1}{M}\sum_{j=1}^{M}\max_{1\leq i\leq L}v_j^\top u_i.
 \label{eq:protein-score}
\end{equation}
The Top-$K$ proteins under this score ($K=100$ in our evaluations) are returned. The grounder then processes each of these proteins with the same query. Residues with probability at least 0.5 form the predicted region:
\begin{equation}
 \widehat R(t,x)=\{i\in\{1,\ldots,L\}:p_i(t,x)\geq 0.5\}.
 \label{eq:grounded-region}
\end{equation}
If no residue reaches 0.5, the complete protein is returned instead, so every retrieved protein carries a predicted region. The predicted region may consist of disjoint fragments; gaps between them are not filled.
The same representations also support region-to-text retrieval: for a supplied annotated region $R$, descriptions are ranked by the reverse-direction score used in training.

\paragraph{Three-stage search for scalable deployment.}
Storing one FP32 vector per residue uses $40.5\times$ the storage of ProTrek's single protein vector, and running cross-attention grounding over all $K=100$ hits dominates query latency ($8.28$\,s on one A40 GPU).
To remove both bottlenecks without retraining the backbone, RegionSeek deploys as a three-stage coarse-to-fine inference pipeline whose localization stages (Stages~2--3) leave the candidate ranking unchanged (Table~\ref{tab:si-funnel}, Supp.~\ref{sec:si-boundary-heads}):
(1) \emph{Compressed residue retrieval}: a ColBERTv2-style residual index ranks the library by centroid lookup and decompresses (or re-encodes) only the Top-$K$ candidates for MaxSim rescoring on reconstructed residue vectors, reducing index size to $3.0\times$ with 2-bit residuals (1.11 MAP@100 points lost in two-stage lookup, or 0.92 with full decompression) or $0.47\times$ with centroid identifiers alone (5.75 points lost; Table~\ref{tab:si-storage}).
(2) \emph{Millisecond curve-based localization}: a lightweight 1D convolutional curve detector (78K parameters, 4.65\,ms per query) reads the residue-similarity curves already computed in Stage~1 to localize regions across all Top-$K$ candidates without adding any index or changing the ranking.
(3) \emph{Top-$k$ cross-attention grounding}: the grounder refines only the top $k$ proteins (e.g., $k=20$), while the remaining candidates keep Stage~2's curve-detector regions. This cuts estimated end-to-end query latency fivefold ($8.28$\,s to $1.69$\,s in FP32, or $1.68$\,s at sevenfold smaller 4-bit storage) within 0.27--0.71 grounded-retrieval MAP@100 points of full Top-100 grounding.

\section{Experiments}
\label{sec:experiments}
\subsection{Setup}
\paragraph{Data and benchmark.}
We construct a protein retrieval and grounding benchmark from InterPro 109 annotations~\cite{blum2025interpro}.
UniProtKB 2026\_02~\cite{uniprot2025} sequences are clustered with MMseqs2~\cite{steinegger2017mmseqs2} at 30\% identity and 80\% coverage of both aligned sequences, and clusters are assigned to training, validation and test. Because cluster representatives can leave cross-cluster boundary pairs above 30\% identity, training and validation sequences with at least 30\% identity and 80\% coverage to any test sequence are then removed (13.3 million and 484 sequences, respectively).
The validation and test sets of our benchmark contain only complete proteins shorter than 1,022 residues (the protein encoder's context limit).
Each evaluation query combines the name and abstract of one InterPro entry and is searched against all retained proteins in its split.
The resulting InterPro109 benchmark contains 4,357 test queries against 13,720 proteins and 4,194 validation queries against 15,537 proteins, and every query has at least one relevant protein.

\begin{table}[t]
\centering\small
\setlength{\tabcolsep}{8pt}
\renewcommand{\arraystretch}{1.08}
\caption{\textbf{Within-protein grounding on the test split.} Residues of 32,544 query--protein pairs are ranked by each model's score (\%); baseline scores are training-free adaptations of their global heads (Supp.~\ref{sec:si-baselines}). Random: expected values of a random residue ranking (annotated regions average 55.1\% of protein length).}
\label{tab:grounding}
\begin{tabular}{@{\hspace{\tabedge}}lcc@{\hspace{\tabedge}}}
\toprule
\textbf{Method} & \textbf{Residue AP} & \textbf{AUROC} \\
\midrule
Random & 55.81 & 50.00 \\
ProtST~\cite{xu2023protst} & 58.04 & 52.77 \\
ProTrek-650M~\cite{su2024protrek} & 56.39 & 48.13 \\
\midrule
\rsret{} & 83.69 & 88.09 \\
RegionSeek grounder & \textbf{92.06} & \textbf{94.81} \\
\bottomrule
\end{tabular}
\vspace{-0.75mm}%
\end{table}

\paragraph{Tasks and metrics.}
A protein is relevant to a query if it carries the query's InterPro label or one of its descendants. Proteins carrying only an ancestor of the label are ignored: they count neither as relevant nor as negatives, and are removed from the raw top 100 without refilling (removing them before truncation changes MAP@100 by under 0.01 points; effective-budget AP definition and full sensitivity analyses appear in Supp.~\ref{sec:si-ignore}). All other candidates are benchmark negatives.
We evaluate four tasks:
\textbf{Text-to-protein retrieval} ranks the protein library for each query and reports mean average precision (MAP@100) and Family Recall@100, the fraction of distinct PANTHER~\cite{thomas2022panther} families among relevant proteins reached by correct hits (over the 628 test and 575 validation queries spanning at least two families).
\textbf{Grounded retrieval}, analogous to corpus moment retrieval in video, uses the same raw top 100 and metrics, but counts a retrieved protein as a hit only if it is relevant and its predicted region has intersection over union (IoU) $\geq 0.5$ against the union of regions annotated with the query label or its descendants.
\textbf{Within-protein grounding} ranks the residues of a given protein for a description and reports residue AP and the area under the ROC curve (AUROC), macro-averaged over 32,544 test query--protein pairs (Supp.~\ref{sec:si-data}).
\textbf{Region-to-text retrieval} ranks all 54,190 InterPro descriptions for each annotated region and reports MAP@100 and mean reciprocal rank (MRR@100).
Unless stated otherwise, 95\% confidence intervals (CI) of model differences are paired query bootstraps~\cite{efron1979bootstrap} (2,000 resamples), and reported differences are computed before rounding.
Baseline and component comparisons use the test split; checkpoint selection and design ablations use the validation split.

\paragraph{Baselines.}
We compare with ProTrek (35M and 650M)~\cite{su2024protrek}, ProtST~\cite{xu2023protst} and ProtT3~\cite{liu2024prott3}, exporting rankings with their official code and checkpoints and scoring them with our evaluator (Supp.~\ref{sec:si-baselines}).
Each ranks complete proteins with its native global score; ProtT3 reranks its top 128 candidates with protein--text matching.
None of these models outputs residue scores, so for grounding (Table~\ref{tab:grounding}) we adapt ProTrek and ProtST without training: their global protein projection is applied to contextual residue states and compared with their global text vector.
ProtT3 has no comparable residue-level score and is not evaluated for grounding.
In grounded retrieval, baselines predict the whole protein as the region of every hit, a no-localization control. For region-to-text retrieval, they encode the full-length protein with their native readout.

\paragraph{Our models.}
The \rsret{} retriever starts from ProTrek-650M~\cite{su2024protrek}, and the grounder initializes its protein encoder from the retriever after UniProtKB training while training its cross-attention layers and residue head from scratch.
Both are trained in three training stages (Table~\ref{tab:si-training-settings}): (1) on the UniProtKB training split; (2) on examples sampled from the 383.7 million eligible UniParc 2026\_02 proteins remaining after excluding withheld labels and their relatives; and (3) on the full 800.0-million-protein eligible UniParc pool with all labels restored (spanning 5.2 billion candidate region instances across 993.9 million sequences filtered against validation and test). Stages 1 and 2 exclude every training protein that carries any of 1,000 withheld InterPro labels per evaluation split or their ancestors or descendants (Sec.~\ref{sec:generalization}), whereas ProTrek-650M's pretraining did not exclude these labels.
In the UniParc stages, Pfam descriptions and LLM-generated paraphrases replace the InterPro text with probability 0.5 (Supp.~\ref{sec:si-prompts}). The text tower is kept frozen, and the remaining parameters are trained with AdamW~\cite{loshchilov2019adamw} at learning rate $10^{-5}$ in FP32 on eight A100 GPUs. RegionSeek denotes the full system and \rsret{} its retriever alone; without the grounder, regions are read from the retriever's residue scores at a threshold selected on validation (Supp.~\ref{sec:si-readout-threshold}).
For functional queries outside InterPro (GO and M-CSA) and strict held-out label transfer, we also evaluate the joint global--local continuation of the same retriever (Sec.~\ref{sec:method-retrieval}, Supp.~\ref{sec:si-protrek-continuations}), denoted \rsplus{} (and \rsplusho{} when applied to the held-out stage with every protein carrying a withheld label, its relatives, or a test-similar sequence excluded throughout our post-pretraining stages).
All other named models are controlled ablation or transfer checkpoints, written \textit{data@examples} with cumulative example counts rounded (@2M = 1.92M, @12M = 11.52M; full glossary including validation controls in Table~\ref{tab:si-model-names}): on UniProtKB only (excluding withheld labels, making comparisons with ProTrek-650M conservative), UniProtKB@2M is the stage-1 retriever, UniProtKB@2M-Pool replaces MaxSim with the cosine of mean-pooled text and residue vectors, UniProtKB@2M-Whole uses whole-protein positives with MaxSim, and UniProtKB@12M continues stage 1 on UniProtKB to 11.52M examples; on UniParc without withheld labels, UniParc@12M is the InterPro-only holdout control; and Pool-Whole-Full is the full-scale single-vector control trained with the exact three-stage data, schedule and label restoration of \rsret{} using whole-protein positives and pooled scoring.

\begin{figure}[t]
\centering
\includegraphics[width=\columnwidth]{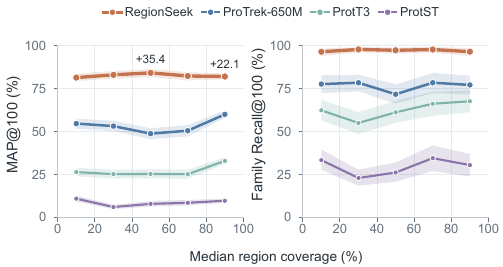}
\caption{\textbf{Retrieval by region coverage on the test split.} Queries grouped by the median annotation coverage of relevant proteins, in 20-point bins plotted at their centers. Shading: 95\% bootstrap CIs; numbers: RegionSeek's MAP@100 gain over ProTrek-650M.}
\label{fig:region-coverage}
\vspace{-0.75mm}%
\end{figure}

\subsection{Retrieval and grounding results}
\label{sec:main-results}
\paragraph{Grounded retrieval.}
RegionSeek reaches 66.07\% MAP@100 and 82.61\% Family Recall@100, more than doubling the 29.97\% and 34.89\% of ProTrek-650M, the strongest baseline; the other baseline pipelines in Table~\ref{tab:main-results} reach at most 15.90\% MAP@100. With the RegionSeek grounder on its ranking, ProTrek-650M reaches 41.56\% and 64.69\% (Table~\ref{tab:si-iou}), so both the retriever and the grounder contribute.

\paragraph{Text-to-protein and region-to-text retrieval.}
For text-to-protein retrieval, RegionSeek reaches 82.65\% MAP@100 and 97.33\% Family Recall@100, 28.02 and 20.47 points above ProTrek-650M (95\% CI 26.67 to 29.28 and 18.16 to 22.85).
With 25,000 to 1,000,000 distractor proteins added to the library (Table~\ref{tab:si-distractors}, Supp.~\ref{sec:si-distractors}), RegionSeek's lead over ProTrek-650M remains similar or larger on every metric: at 1,000,000 distractors it reaches 46.62\% grounded-retrieval and 58.33\% text-to-protein MAP@100 versus 15.75\% and 28.53\% for ProTrek-650M, and a 4-bit residual index (sevenfold smaller than FP32) retains 44.29\% and 55.28\%.
\colorlet{hm}{black}
\begin{table*}[t]
\centering\scriptsize
\setlength{\tabcolsep}{1.9pt}
\renewcommand{\arraystretch}{1.08}
\caption{\textbf{Larger protein library.} Test results with 0 to 1,000,000 distractor proteins added to the 13,720 test proteins; smaller sets are subsets of larger ones; distractors are sampled from UniProtKB (Supp.~\ref{sec:si-distractors}). Grounded: grounded retrieval. --: not run with 1,000,000 distractors. $^\ddagger$Residue index stored as 4-bit residual codes (Table~\ref{tab:si-funnel}) with 131,072 centroids fitted on 10 million residues sampled from the library with 1,000,000 distractors; the library is ranked by centroid lookup, the top 1,000 proteins are decompressed and rescored, and the top 100 are grounded. Shading: column-wise, darker is better; bold: best per column. All metrics at cutoff 100, in \%.}
\label{tab:si-distractors}
\begin{tabular*}{\linewidth}{@{\hspace{\tabedge}\extracolsep{\fill}}lcccccccccccccccccccc@{\hspace{\tabedge}}}
\toprule
\multirow{3}{*}[-1ex]{\textbf{Method}} & \multicolumn{10}{c}{\textbf{Grounded}} & \multicolumn{10}{c}{\textbf{Text $\boldsymbol{\to}$ protein}} \\
\cmidrule(lr){2-11}\cmidrule(l){12-21}
 & \multicolumn{5}{c}{\textbf{MAP}} & \multicolumn{5}{c}{\textbf{FamRec}} & \multicolumn{5}{c}{\textbf{MAP}} & \multicolumn{5}{c}{\textbf{FamRec}} \\
\cmidrule(lr){2-6}\cmidrule(lr){7-11}\cmidrule(lr){12-16}\cmidrule(l){17-21}
 & \textbf{+0} & \textbf{+25k} & \textbf{+50k} & \textbf{+100k} & \textbf{+1M} & \textbf{+0} & \textbf{+25k} & \textbf{+50k} & \textbf{+100k} & \textbf{+1M} & \textbf{+0} & \textbf{+25k} & \textbf{+50k} & \textbf{+100k} & \textbf{+1M} & \textbf{+0} & \textbf{+25k} & \textbf{+50k} & \textbf{+100k} & \textbf{+1M} \\
\midrule
ProtST & \cellcolor{hm!3}5.04 & \cellcolor{hm!3}3.52 & \cellcolor{hm!3}2.94 & \cellcolor{hm!3}2.35 & -- & \cellcolor{hm!3}13.29 & \cellcolor{hm!3}10.93 & \cellcolor{hm!3}10.38 & \cellcolor{hm!3}8.49 & -- & \cellcolor{hm!3}8.84 & \cellcolor{hm!3}6.18 & \cellcolor{hm!3}5.23 & \cellcolor{hm!3}4.19 & -- & \cellcolor{hm!3}29.04 & \cellcolor{hm!3}22.87 & \cellcolor{hm!3}21.06 & \cellcolor{hm!3}16.92  & -- \\
ProtT3 & \cellcolor{hm!7}15.90 & \cellcolor{hm!6}12.11 & \cellcolor{hm!6}11.02 & \cellcolor{hm!6}9.79 & -- & \cellcolor{hm!8}29.16 & \cellcolor{hm!8}26.07 & \cellcolor{hm!7}24.21 & \cellcolor{hm!7}22.29 & -- & \cellcolor{hm!9}27.97 & \cellcolor{hm!8}21.37 & \cellcolor{hm!8}19.41 & \cellcolor{hm!7}17.34 & -- & \cellcolor{hm!14}61.87 & \cellcolor{hm!12}54.05 & \cellcolor{hm!11}49.66 & \cellcolor{hm!11}45.78  & -- \\
ProTrek-650M & \cellcolor{hm!12}29.97 & \cellcolor{hm!11}25.09 & \cellcolor{hm!11}23.19 & \cellcolor{hm!11}21.36 & \cellcolor{hm!3}15.75 & \cellcolor{hm!10}34.89 & \cellcolor{hm!9}31.77 & \cellcolor{hm!9}30.06 & \cellcolor{hm!9}27.69 & \cellcolor{hm!3}19.27 & \cellcolor{hm!17}54.63 & \cellcolor{hm!15}45.60 & \cellcolor{hm!15}42.15 & \cellcolor{hm!14}38.83 & \cellcolor{hm!3}28.53 & \cellcolor{hm!18}76.86 & \cellcolor{hm!17}69.72 & \cellcolor{hm!16}66.61 & \cellcolor{hm!15}61.54  & \cellcolor{hm!3}42.43 \\
\midrule
RegionSeek & \cellcolor{hm!25}\textbf{66.07} & \cellcolor{hm!25}\textbf{61.46} & \cellcolor{hm!25}\textbf{59.56} & \cellcolor{hm!25}\textbf{57.29} & \cellcolor{hm!25}\textbf{46.62} & \cellcolor{hm!25}\textbf{82.61} & \cellcolor{hm!25}\textbf{82.14} & \cellcolor{hm!25}\textbf{81.79} & \cellcolor{hm!25}\textbf{81.25} & \cellcolor{hm!25}\textbf{73.28} & \cellcolor{hm!25}\textbf{82.65} & \cellcolor{hm!25}\textbf{76.80} & \cellcolor{hm!25}\textbf{74.39} & \cellcolor{hm!25}\textbf{71.49} & \cellcolor{hm!25}\textbf{58.33} & \cellcolor{hm!25}97.33 & \cellcolor{hm!25}\textbf{96.74} & \cellcolor{hm!25}\textbf{96.29} & \cellcolor{hm!25}\textbf{95.71}  & \cellcolor{hm!25}\textbf{86.16} \\
RegionSeek, 4-bit$^\ddagger$ & \cellcolor{hm!25}65.10 & \cellcolor{hm!25}60.54 & \cellcolor{hm!25}58.50 & \cellcolor{hm!24}56.02 & \cellcolor{hm!23}44.29 & \cellcolor{hm!25}82.53 & \cellcolor{hm!25}81.98 & \cellcolor{hm!25}81.64 & \cellcolor{hm!25}81.00 & \cellcolor{hm!25}72.86 & \cellcolor{hm!25}81.48 & \cellcolor{hm!25}75.60 & \cellcolor{hm!25}73.07 & \cellcolor{hm!24}69.94 & \cellcolor{hm!23}55.28 & \cellcolor{hm!25}\textbf{97.40} & \cellcolor{hm!25}96.66 & \cellcolor{hm!25}96.16 & \cellcolor{hm!25}95.43 & \cellcolor{hm!25}85.26 \\
\bottomrule
\end{tabular*}
\end{table*}

For the reverse region-to-text task, we compare three inputs: the full-length protein, the cropped region alone, and the region encoded within its full-length protein. RegionSeek reaches 37.36\%, 43.59\% and 51.24\% MAP@100 across these three inputs, whereas ProTrek-650M reaches 19.23\% on the full protein and 13.94\% on the cropped region (Supp.~\ref{sec:si-baseline-region-input}), confirming that for RegionSeek, encoding the region in its sequence context works best.

\paragraph{Within-protein grounding.}
Given a protein and a description (Table~\ref{tab:grounding}), the residue scores of RegionSeek's retriever (\rsret{}) achieve 83.69\% residue AP and 88.09\% AUROC. The grounder improves these to 92.06\% and 94.81\%, reaching 68.54\% residue AP on regions covering under a tenth of the protein (against 8.37\% for ProTrek-650M and 6.72\% random) and 70.2\% and 70.6\% on active and binding sites, which span only a few residues, compared with 4.8\% and 11.9\% for ProTrek-650M (Supp.~\ref{sec:si-entry-types}). Residue scores adapted from the baselines yield near-chance AUROC, from 48.13\% to 52.77\%, against 50\% for a random ranking; on the GO-mapped subset where PFresGO applies, RegionSeek's grounder also leads PFresGO by 12.29 residue AP points (69.63\% versus 57.34\%; Table~\ref{tab:si-pfresgo-grounding}).

\subsection{Analysis}
\label{sec:matching-analysis}

\paragraph{Effect of region coverage.}
Figure~\ref{fig:region-coverage} groups test queries by how much of each relevant protein the annotated region covers (median over relevant proteins). RegionSeek has the highest MAP@100 and Family Recall@100 in every group, and its MAP@100 stays between 81.6\% and 84.3\% across groups. Its margin over ProTrek-650M ranges from 22.1 to 35.4 points and is smallest when the region covers at least 80\% of the protein, where a whole-protein embedding already describes the annotated region.

\begin{figure}[t]
\centering
\includegraphics[width=\columnwidth]{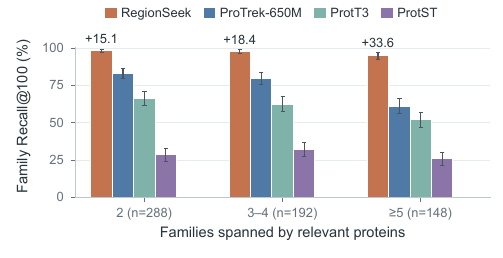}
\includegraphics[width=\columnwidth]{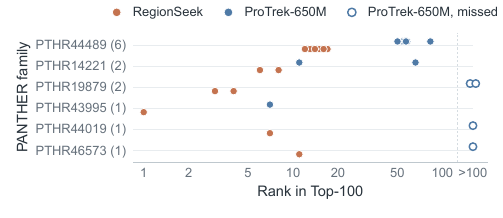}
\caption{\textbf{Family coverage on the test split.} Top: Family Recall@100 on the 628 multi-family queries by the number of PANTHER families spanned; error bars: 95\% bootstrap CIs; numbers: RegionSeek's gain over ProTrek-650M. Bottom: raw ranks of the relevant proteins for a query drawn at random from multi-family small-region test queries (IPR020472), by family; hollow: outside ProTrek-650M's raw top 100.}
\label{fig:quality-coverage}
\label{fig:ring-family-hits}
\vspace{-0.75mm}%
\end{figure}

\begin{figure}[t]
\centering
\includegraphics[width=\linewidth]{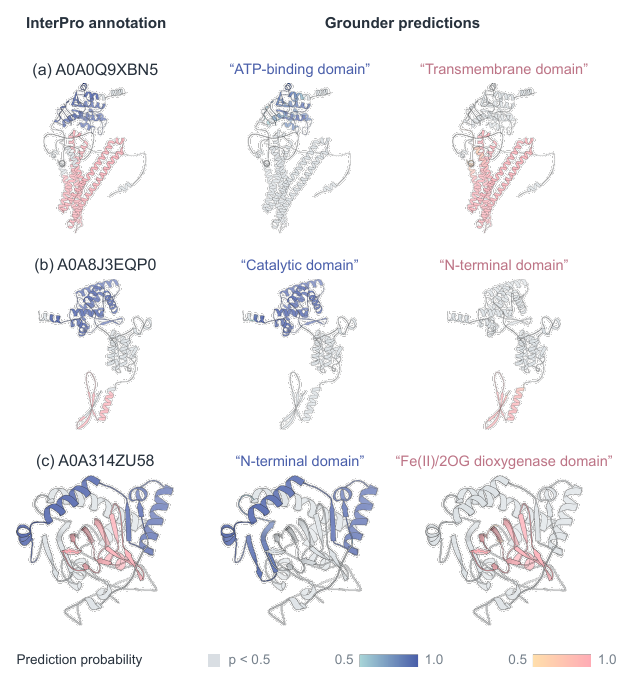}
\caption{\textbf{Switching the query within the same protein.} Three test proteins (a)--(c) with two annotated domains: InterPro regions (left) and grounder predictions for each description (right) on AlphaFold structures~\cite{bertoni2026alphafolddb}. Each row changes only the query. Gray: probability below 0.5. Descriptions abbreviated.}
\label{fig:text-residue-cases}
\vspace{-0.75mm}%
\end{figure}

\paragraph{Retrieval across protein families.}
Figure~\ref{fig:quality-coverage} reports family coverage for the methods of Table~\ref{tab:main-results}.
RegionSeek reaches more families at every evaluated depth (Fig.~\ref{fig:si-famrec-at-k}), with the largest lead near the top of the ranking (Family Recall@10 75.82\% versus 50.07\% for ProTrek-650M).
The paired Family Recall@100 gap over ProTrek-650M widens with family diversity, from 15.1 points (95\% CI 12.0 to 18.4) for two families to 18.4 (14.4 to 22.5) for three or four and 33.6 (28.8 to 38.6) for five or more.

Figure~\ref{fig:quality-coverage} (bottom) shows a test query drawn at random from multi-family small-region queries, PAC1/LIS1-like WD-40 repeat (selection in Supp.~\ref{sec:si-ring-query}), whose 13 relevant proteins belong to six families; ProTrek-650M retrieves 9 of them, from three families, and RegionSeek retrieves all 13, from all six, all within its top 17.

\paragraph[Query-dependent grounding.]{Query-dependent grounding.}
To test whether predicted regions follow the query, we take the 2,245 test proteins with two non-overlapping InterPro domains, hold each protein fixed, and test whether pairing domain A with domain B's swapped description still activates domain A (4,490 domain--description pairs). With the matched versus swapped description, the grounder recovers the domain (IoU $\geq 0.5$) in 67.7\% versus 3.4\% of pairs and achieves 89\% versus 25\% residue AP. By contrast, regions read from the retriever's own residue scores cover 75\% of the protein on average, recovering the domain in 25.5\% versus 8.7\% of pairs with 68\% versus 29\% residue AP.
Figure~\ref{fig:text-residue-cases} visualizes this query switch on the same protein: for both domains of an ABC transporter (a), an integrase (b) and a dioxygenase (c), the predicted region follows the description.

\subsection{Generalization}
\label{sec:generalization}
\begin{figure}[t]
\centering
\includegraphics[width=\columnwidth]{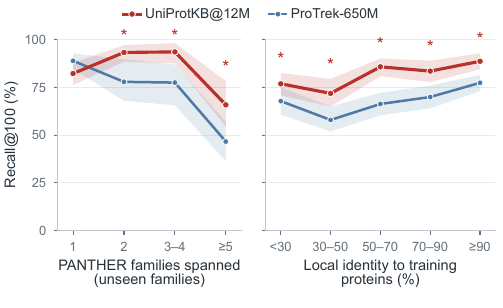}
\caption{\protect\textbf{Generalization beyond the training data.} Recall@100 of relevant query--protein pairs for UniProtKB@12M (trained on UniProtKB only, 11.52M examples) versus pretrained ProTrek-650M. Left: pairs whose PANTHER families are absent from the UniProtKB training data, by the number of families the query function spans. Right: all test pairs, by the highest identity of the annotated region to any UniProtKB training protein (pairs without a $\geq 50\%$-coverage alignment fall into $<$30\%). Shading: 95\% bootstrap CIs; *: paired 95\% CI excludes 0 (red where UniProtKB@12M leads).}
\label{fig:family-generalization}
\vspace{-0.75mm}%
\end{figure}

\paragraph{New wording.}
To test whether retrieval depends on InterPro's wording, we evaluate two query rewrites generated with a different LLM and prompt than training-text augmentation (Table~\ref{tab:si-reworded}, Supp.~\ref{sec:si-reworded}): paraphrased queries (4,299 queries that may retain entry names) and reworded queries (3,663 queries with entry-identifying names, codes and symbols filtered). RegionSeek leads ProTrek-650M on all four metrics under both rewrites: on paraphrased queries it reaches 75.39\% versus 51.45\% text-to-protein MAP@100 and 55.47\% versus 28.52\% grounded-retrieval MAP@100, and on name-filtered reworded queries it reaches 55.15\% versus 36.06\% text-to-protein MAP@100 and 38.71\% versus 20.61\% grounded-retrieval MAP@100.

\paragraph{Unseen families and dissimilar regions.}
Controlled checkpoints generalize to PANTHER families absent from UniProtKB task training and to regions with $<$30\% local identity or no qualifying alignment to the UniProtKB training pool, outperforming ProTrek-650M on absent multi-family functions (+15.42 to +19.25 Recall@100 points) and in the lowest local-identity bin (+9.07 Recall@100; +14.69 grounded Recall@100 with the shared grounder; Fig.~\ref{fig:family-generalization}). Because full UniParc training covers every test family, we evaluate controlled transfer with UniProtKB@12M (trained on UniProtKB only to the same 11.52M-example budget) using pair-level Recall@100. Across the 5,566 relevant pairs from PANTHER families absent from UniProtKB training (Fig.~\ref{fig:family-generalization}, left), UniProtKB@12M leads whenever a function spans two or more families (reaching 65.97\% versus 46.73\% for functions spanning five or more families), with a lower point estimate on single-family functions whose CI includes zero (82.39\% versus 89.05\%; 95\% CI $-13.81$ to 0.08).

Grouped by local region identity to the 51.8M eligible UniProtKB training proteins (Fig.~\ref{fig:family-generalization}, right; Supp.~\ref{sec:si-local-similarity}), UniProtKB@12M significantly leads in every bin, including the $<$30\% / no-alignment bin (77.01\% versus 67.95\%, 95\% CI 3.14 to 15.12) and 30--50\% identity (71.99\% versus 58.05\%, +13.93 points). On the same UniProtKB-defined lowest-identity bin with the shared final grounder, \rsret{}'s ranking leads ProTrek-650M by 14.69 grounded Recall@100 points (64.02\% versus 49.32\%, 95\% CI 11.42 to 18.11).

\paragraph{Withheld labels.}
Under a strict post-pretraining label holdout removing every training protein carrying any of 1,000 withheld test labels or their relatives (41.9\% of UniParc; 577.5 million sequences left; 940 evaluable queries after the length limit), \rsplusho{} surpasses ProTrek-650M on all four reported metrics in Table~\ref{tab:withheld}: 59.94\% versus 55.95\% text-to-protein MAP@100 (+3.99 points, 95\% CI 1.70 to 6.29), 86.30\% versus 76.95\% Family Recall@100 (+9.35 points), 65.97\% versus 49.97\% residue AP, and 74.10\% versus 48.86\% residue AUROC (+25.24 points; full controls including BM25 entry lookup, shared-grounder scores and region-to-text in Supp.~\ref{sec:si-withheld}).

By contrast, the InterPro-only holdout control UniParc@12M already beats ProTrek-650M in family coverage (82.85\% versus 76.95\%) and residue localization (76.01\% versus 48.86\% AUROC), but trails in ranking MAP@100 (43.26\% versus 55.95\%), potentially reflecting prior exposure (ProTrek-650M's pretraining pairs name 247 of these 940 labels verbatim). Continuing over the same allowed proteins with Swiss-Prot, GO, and ProTrek pairs filtered under the same post-pretraining protein-exclusion protocol (\rsplusho{}, Supp.~\ref{sec:si-protrek-continuations}) recovers this ranking deficit under mixed supervision while excluding all withheld-label proteins throughout our training stages.
\begin{table}[t]
\centering\scriptsize
\setlength{\tabcolsep}{2.5pt}
\caption{\protect\textbf{Withheld labels.} Test queries for the 1,000 labels withheld from training (940 queries with relevant test proteins; grounding from each retriever's own residue scores on 7,383 pairs). \protect\rsplusho{} never trains on any protein carrying a withheld label or resembling a test protein throughout our post-pretraining stages (Supp.~\ref{sec:si-protrek-continuations}). All values in \%; full discussion including the InterPro-only holdout control (UniParc@12M), BM25 lookups and shared-grounder scores in Supp.~\ref{sec:si-withheld}.}
\label{tab:withheld}
\begin{tabular*}{\linewidth}{@{\hspace{\tabedge}\extracolsep{\fill}}lcccc@{\hspace{\tabedge}}}
\toprule
\multirow{2}{*}[-0.5ex]{\textbf{Method}} & \multicolumn{2}{c}{\textbf{Text $\boldsymbol{\to}$ protein}} & \multicolumn{2}{c}{\textbf{Grounding}} \\
\cmidrule(lr){2-3}\cmidrule(l){4-5}
 & \textbf{MAP} & \textbf{FamRec} & \textbf{Residue AP} & \textbf{AUROC} \\
\midrule
ProTrek-650M & 55.95 & 76.95 & 49.97 & 48.86 \\
\rsplusho{} & \textbf{59.94} & \textbf{86.30} & \textbf{65.97} & \textbf{74.10} \\
\bottomrule
\end{tabular*}
\vspace{-0.75mm}%
\end{table}

\paragraph{Non-InterPro text and experimental sites.}
To evaluate text and residue truth independent of InterPro signatures, we test on manually curated catalytic residues from the Mechanism and Catalytic Site Atlas (M-CSA; 892 entry--protein pairs, 4,433 catalytic residues) using masked mechanism descriptions (Table~\ref{tab:si-mcsa}), and on retrieval with 163 molecular-function GO terms and 756 M-CSA EC-level mechanism queries (Table~\ref{tab:si-mcsa-e2e}; details in Supp.~\ref{sec:si-non-interpro}). On M-CSA catalytic localization, RegionSeek's grounder ranks a catalytic residue first in 12.33\% of pairs, over five times ProTrek-650M's adapted readout (2.24\%) and well ahead of a Swiss-Prot amino-acid enrichment prior at top-1 (7.92\%) and top-3 (23.21\% versus 19.05\%); replacing the query with another enzyme's mechanism text lowers top-10 recovery from 44.73\% to 32.17\%. While the amino-acid prior achieves high top-10 coverage (48.39\%) by ranking rare catalytic amino-acid types across the entire protein, the grounder localizes the active region, so multiplying the two combines position with residue chemistry and lifts performance to 19.39\% top-1, 34.75\% top-3, and 60.65\% top-10. Crucially, on the 139 pairs where InterPro annotates no residue site of any type, the grounder still reaches 12.95\% top-1 versus 2.16\% for ProTrek-650M (17.27\% with the prior).

Because \rsplus{} extends only the first-stage retriever with whole-protein annotations and a parallel protein-level head (Sec.~\ref{sec:method-retrieval}, leaving the grounder unchanged), within-protein catalytic localization (Table~\ref{tab:si-mcsa}) uses the same RegionSeek grounder, whereas retrieval with non-InterPro text (Table~\ref{tab:si-mcsa-e2e}) evaluates \rsplus{}, which surpasses ProTrek-650M on both GO terms (44.18\% versus 39.97\% MAP@100) and M-CSA mechanism text (31.71\% versus 28.74\%).
\colorlet{hm}{black}
\begin{table}[!t]
\centering\scriptsize
\setlength{\tabcolsep}{2.6pt}
\renewcommand{\arraystretch}{1.08}
\caption{\textbf{Catalytic residues from mechanism text.} 892 M-CSA entry--protein pairs (887 proteins, 4,433 catalytic residues), and the 139 of them on which InterPro reports no residue site of any type, to test whether the grounder only recovers sites that InterPro annotates. Text-conditioned rows use the entry's masked mechanism description as the query. Top-$k$: pairs with at least one catalytic residue among the $k$ highest-scoring residues; tied scores are evaluated as the expectation over random tie-breaking. $^\ddagger$Same proteins, with the mechanism text of another entry whose EC class (first digit) differs. Intervals: Supp.~\ref{sec:si-mcsa-catalytic}. Random and mismatched text are neither shaded nor bolded. Shading: column-wise, darker is better; bold: best per column. --: not evaluated. All values in \%.}
\label{tab:si-mcsa}
\begin{tabular*}{\linewidth}{@{\hspace{\tabedge}\extracolsep{\fill}}lcccccc@{\hspace{\tabedge}}}
\toprule
 & \multicolumn{3}{c}{\textbf{All pairs (892)}} & \multicolumn{3}{c}{\textbf{No InterPro site (139)}} \\
\cmidrule(lr){2-4}\cmidrule(l){5-7}
\textbf{Method} & \textbf{Top-1} & \textbf{Top-3} & \textbf{Top-10} & \textbf{Top-1} & \textbf{Top-3} & \textbf{Top-10} \\
\midrule
Random & 1.52 & 4.46 & 13.96 & 1.43 & 4.21 & 13.25 \\
\midrule
\multicolumn{7}{@{\hspace{\tabedge}}l}{\textit{Without text}} \\
Amino-acid prior & \cellcolor{hm!10}7.92 & \cellcolor{hm!12}19.05 & \cellcolor{hm!18}48.39 & \cellcolor{hm!9}6.55 & \cellcolor{hm!11}17.68 & \cellcolor{hm!17}47.56 \\
\midrule
\multicolumn{7}{@{\hspace{\tabedge}}l}{\textit{With mechanism text}} \\
ProTrek-650M readout & \cellcolor{hm!3}2.24 & \cellcolor{hm!3}8.18 & \cellcolor{hm!3}21.30 & \cellcolor{hm!3}2.16 & \cellcolor{hm!3}10.07 & \cellcolor{hm!6}28.78 \\
RegionSeek retriever readout & \cellcolor{hm!6}4.48 & \cellcolor{hm!5}10.65 & \cellcolor{hm!5}24.10 & \cellcolor{hm!9}6.47 & \cellcolor{hm!4}11.51 & \cellcolor{hm!3}24.46 \\
RegionSeek grounder & \cellcolor{hm!16}12.33 & \cellcolor{hm!15}23.21 & \cellcolor{hm!16}44.73 & \cellcolor{hm!19}12.95 & \cellcolor{hm!11}17.99 & \cellcolor{hm!12}38.85 \\
Grounder, mismatched text$^\ddagger$ & 10.20 & 18.61 & 32.17 & -- & -- & -- \\
Grounder $\times$ amino-acid prior & \cellcolor{hm!25}\textbf{19.39} & \cellcolor{hm!25}\textbf{34.75} & \cellcolor{hm!25}\textbf{60.65} & \cellcolor{hm!25}\textbf{17.27} & \cellcolor{hm!25}\textbf{31.65} & \cellcolor{hm!25}\textbf{59.71} \\
\bottomrule
\end{tabular*}
\end{table}

\begin{table}[t]
\centering\scriptsize
\setlength{\tabcolsep}{3pt}
\renewcommand{\arraystretch}{1.08}
\caption{\textbf{Retrieval with text not written from InterPro.} GO: text-to-protein retrieval with the name and definition of 163 molecular-function GO terms over the 13,720 test proteins. M-CSA: mechanism text over the 104,045 Swiss-Prot proteins of the entry's EC numbers; 756 EC-level queries with proteins of the same EC relevant. \protect\rsplus{}: Supp.~\ref{sec:si-protrek-continuations}; the M-CSA reference proteins are excluded from its training pairs. Bold: best per column. All values in \%.}
\label{tab:si-mcsa-e2e}
\begin{tabular*}{\linewidth}{@{\hspace{\tabedge}\extracolsep{\fill}}lcc@{\hspace{\tabedge}}}
\toprule
\textbf{Retriever} & \textbf{GO terms, MAP@100} & \textbf{M-CSA, MAP@100} \\
\midrule
ProTrek-650M & 39.97 & 28.74 \\
\rsplus{} & \textbf{44.18} & \textbf{31.71} \\
\bottomrule
\end{tabular*}
\end{table}

\subsection{Ablations}
\label{sec:ablations}
\begin{figure*}[t]
\centering
\includegraphics[width=\textwidth]{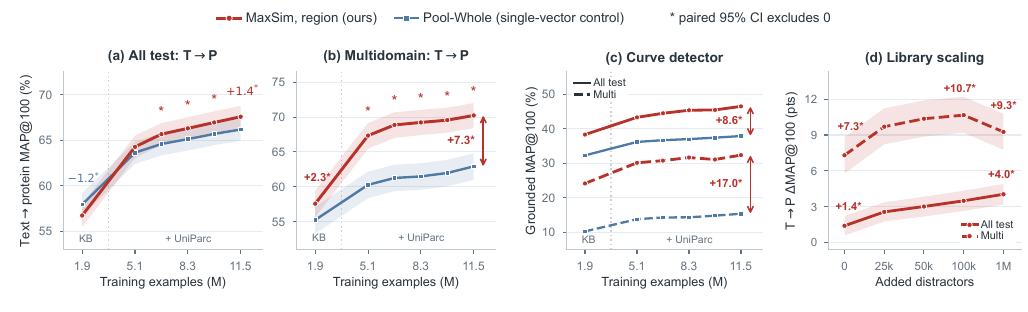}
\caption[Single-vector control versus region-supervised MaxSim across training scale and library size.]{\textbf{Single-vector control versus region-supervised MaxSim across training scale and library size.} Both retrievers share initialization, data, and training examples along the UniParc@12M schedule (without restoring the 1,000 withheld test labels; full statistics and Family Recall@100 in Supp.~\ref{sec:si-e-scale}; full-scale label-restored endpoint in Fig.~\ref{fig:si-grounder-budget} and Sec.~\ref{sec:ablations}). \textbf{(a)} All test queries, text-to-protein MAP@100 vs.\ training scale: Pool-Whole leads slightly at 1.92M ($-1.22$ points), but region-supervised MaxSim overtakes it on UniParc and reaches $+1.40$ points at 11.52M. \textbf{(b)} Multidomain test queries, text-to-protein MAP@100: the lead widens from $+2.33$ to $+7.30$ points. \textbf{(c)} Grounded-retrieval MAP@100 using each retriever's lightweight curve detector (no grounder): $+8.59$ points overall and $+16.98$ points on multidomain proteins at 11.52M (Pool-Whole's curve detector stays near complete-protein predictions, 37.88\% versus 36.86\% at 11.52M, rising mainly with retrieval ranking). \textbf{(d)} Text-to-protein MAP@100 lead (MaxSim minus Pool-Whole) at 11.52M as up to 1,000,000 distractor proteins are added: the overall lead nearly triples from $+1.40$ to $+4.04$ points ($+7.30$ to $+9.26$ at 1,000,000 distractors, peaking at $+10.67$, on multidomain proteins). Shading: 95\% bootstrap CIs; *: paired 95\% CI excludes 0.}
\label{fig:scale-poolwhole}
\vspace{-0.75mm}%
\end{figure*}

\begin{figure}[t]
\centering
\includegraphics[width=\columnwidth]{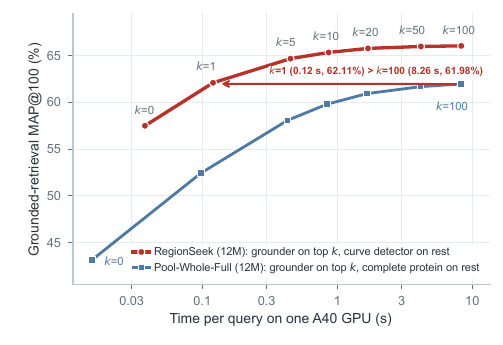}
\caption{\protect\textbf{Three-stage latency--accuracy tradeoff at full scale (12M).} Grounded-retrieval MAP@100 against estimated query latency on one A40 GPU for full-scale RegionSeek and its exact same-data single-vector control Pool-Whole-Full (11.52M examples, all labels restored). The grounder localizes the top $k$ hits; the rest use the 4.65\,ms curve detector for RegionSeek and the complete protein for Pool-Whole-Full. Grounding just $k=1$ hit with RegionSeek (0.12\,s, 62.11\% MAP@100) matches or slightly exceeds grounding all $k=100$ with Pool-Whole-Full (8.26\,s, 61.98\%) in MAP@100 point estimate, $k=10$ (0.86\,s) surpasses it on both MAP@100 (65.36\%) and Family Recall@100 (80.74\% versus 80.32\%), and $k=20$ reaches 65.80\% in 1.69\,s (fivefold faster than $k=100$; Table~\ref{tab:si-funnel}).}
\label{fig:si-grounder-budget}
\vspace{-0.75mm}%
\end{figure}

\paragraph[Retrieval and grounding components.]{Retrieval and grounding components.}
Three conclusions emerge from controlled ablations against exact same-data single-vector baselines (Figs.~\ref{fig:scale-poolwhole} and~\ref{fig:si-grounder-budget}, Supp.~\ref{sec:si-region-in-context}).
First, region-supervised MaxSim overtakes whole-protein pooled retrieval as training scale, domain complexity, or library size increases. Along the held-out UniParc@12M schedule (Fig.~\ref{fig:scale-poolwhole}a--d), Pool-Whole edges out MaxSim at 1.92M ($57.95\%$ versus $56.74\%$, $-1.22$ points), but region-supervised MaxSim overtakes it on UniParc to reach $+1.40$ text-to-protein MAP@100 overall ($67.57\%$ versus $66.17\%$), $+7.30$ on multidomain proteins ($70.23\%$ versus $62.93\%$), $+8.59$ / $+16.98$ grounded MAP@100 with the lightweight curve detector, and $+4.04$ overall with 1,000,000 added distractors.

At full label-restored scale against Pool-Whole-Full (identical data, schedule and final grounder), RegionSeek leads by 5.44 text-to-protein and 4.08 grounded-retrieval MAP@100 points overall (82.65\% versus 77.21\% and 66.07\% versus 61.98\%; 95\% CIs 4.66--6.24 and 3.40--4.77), widening to 12.94 and 9.59 points on multidomain proteins (85.12\% versus 72.18\% and 55.52\% versus 45.93\%) and to 9.99 and 8.03 points with one million distractors (58.33\% versus 48.34\% and 46.62\% versus 38.59\%; 18.24 and 14.18 on multidomain proteins).
Second, each localization stage adds substantial grounded-retrieval gain: with RegionSeek's ranking fixed, grounded MAP@100 rises from 44.33\% (complete protein) to 51.71\% (retriever readout), 57.51\% (4.65\,ms Stage~2 curve detector; 74.84\% Family Recall@100), and 66.07\% (Stage~3 grounder; 82.61\%), whereas the single-vector retriever provides little useful native localization under our tested readouts (43.14\% complete-protein baseline; Fig.~\ref{fig:si-grounder-budget}, Supp.~\ref{sec:si-grounding-analyses}).
Third, mechanism controls at 1.92M examples (Supp.~\ref{sec:si-e-positives}, Fig.~\ref{fig:si-score-positive}) show why region positives and MaxSim must be paired: removing region positives (UniProtKB@2M-Whole) leaves overall ranking unchanged (56.72\% versus 56.74\%) but loses native localization, whereas replacing MaxSim with pooling under region supervision (UniProtKB@2M-Pool) collapses ranking by 18.58 points (38.16\% versus 56.74\%). Grounder initialization is compared in Supp.~\ref{sec:si-grounding-stage}.

\paragraph{Training and retrieval scoring.}
On validation (Supp.~\ref{sec:si-ablation-design}), we use a 35M-parameter retriever (\rsret{}-35M, initialized from ProTrek-35M and trained on InterPro text for 10,000 steps per variant) to cross three training scores with four retrieval readouts. Pool matches mean-pooled text and residue vectors, Text-pool matches a pooled text vector to its best-matching residue, MaxSim (the reference) averages over text tokens their maximum residue similarity, and Symmetric (inference only) averages the two directional MaxSim scores; at inference, every readout scores the complete protein.
Using MaxSim for both training and inference reaches 45.26\% text-to-protein MAP@100, compared with 32.88\% when both use Pool. Replacing only the inference score with Pool lowers it to 35.83\%, and replacing only the training score lowers it to 25.13\%.
Text-pool retains comparable retrieval performance: 45.20\% MAP@100 versus 45.26\% for the reference (difference $-0.06$ points; 95\% CI $-0.28$ to $0.17$). Thus the benefit of local matching lies in keeping residue-level protein representations until matching; token-level matching on the text side adds little to overall ranking, though we retain it in \rsret{} because it enables token-to-residue attribution at negligible extra cost.

\paragraph{Sequence and label coverage.}
On validation, we group queries into three disjoint label sets: $\mathcal{L}_1$ and $\mathcal{L}_2$ split the withheld labels (Sec.~\ref{sec:generalization}), and $\mathcal{L}_0$ contains all other labels. Trained on $\mathcal{L}_0$ only, continuing from UniProtKB@2M (63.64\% MAP@100 on $\mathcal{L}_0$) onto UniParc raises $\mathcal{L}_0$ to 71.17\% at 5.12M examples and 75.13\% at 11.52M examples (UniParc@12M). Holding cumulative training examples fixed at 11.52M while varying only label coverage, adding $\mathcal{L}_1$ to UniParc@12M raises MAP@100 on $\mathcal{L}_1$ from 46.37\% to 76.03\%, but on $\mathcal{L}_2$ only from 46.22\% to 49.04\% (paired gain 2.81 points, 95\% CI 0.70 to 5.01); adding $\mathcal{L}_2$ as well (\rsret{}) raises it to 78.49\%. $\mathcal{L}_0$ gains 4.11 and 4.71 points at these two steps, reflecting both the restored training proteins and broader multi-label co-occurrence with $\mathcal{L}_0$. With total training examples fixed at 11.52M, retrieval gains thus come mainly from covering a label itself, with small positive transfer to uncovered labels.

\paragraph{Three-stage search: storage and efficiency.}
Table~\ref{tab:si-funnel} evaluates the three-stage inference pipeline (Sec.~\ref{sec:method-inference}; details in Supps.~\ref{sec:si-storage} and~\ref{sec:si-boundary-heads}) across residue-index compression levels and top-$k$ grounder budgets on the 13,720-protein test library on one A40 GPU (noting that the million-distractor 4-bit evaluation in Table~\ref{tab:si-distractors} decompresses top-1,000 candidates). Without calling the grounder at all ($k=0$), Stage~1 + Stage~2 across FP32, 4-bit and 2-bit residual indexes reach 57.09--57.51\% grounded-retrieval MAP@100 in 31.7--37.6\,ms per query (56.26\% for 1-bit), far above complete-protein predictions (44.33\%). Adding Stage~3 grounding on only the top 20 proteins cuts estimated query latency fivefold in FP32 (8.28\,s to 1.69\,s) while staying within 0.27 grounded-retrieval MAP@100 points of grounding all 100 (65.80\% versus 66.07\%). Combining 4-bit residual compression (sevenfold smaller than FP32 at 22,666\,B/protein) with top-20 grounding reaches 65.36\% MAP@100 in 1.68\,s, and storing only centroid identifiers (1,916\,B/protein, less than half ProTrek-650M's 4,096\,B FP32 protein vector) with on-the-fly top-100 re-encoding retains 65.44\% at $k=20$.

Moreover, because Stage~2 leverages residue-level similarity curves, RegionSeek grounding only the top $k=1$ hit (0.12\,s estimated latency, 62.11\% MAP@100) already matches or slightly exceeds Pool-Whole-Full grounding all $k=100$ hits (8.26\,s, 61.98\%) in MAP@100 point estimate, and by $k=10$ (0.86\,s) exceeds it in point estimates on both grounded MAP@100 (65.36\%) and Family Recall@100 (80.74\% versus 80.32\%; single-protein grounder batching, Fig.~\ref{fig:si-grounder-budget}). Additional ablations on text-tower freezing, encoder initialization, sequence context, same-protein background and training-text augmentation appear in Supps.~\ref{sec:si-text-tower}--\ref{sec:si-text-supervision}.

\section{Conclusion}
RegionSeek aligns text with protein regions in their sequence context, combining a residue-level retriever with a query-conditioned grounder to retrieve proteins and locate matching functional regions. Across controlled ablations, region-level supervision makes residue matches informative about location, while residue-level scoring preserves and widens retrieval accuracy as multidomain complexity and library size grow. On our sequence-split InterPro benchmark, RegionSeek more than doubles ProTrek-650M (complete-protein predictions) in grounded retrieval and family coverage, retains a 30.87-point grounded lead at one million distractors, and overtakes exact same-data single-vector controls as training scales (+5.44 retrieval and +4.08 grounded MAP@100 at full scale, widening to +9.99 and +8.03 at one million distractors). Its three-stage inference pipeline cuts estimated query latency fivefold to 1.68\,s at 4-bit storage and exceeds full top-100 single-vector grounding in both grounded MAP@100 and Family Recall@100 by $k=10$ (Fig.~\ref{fig:si-grounder-budget}, Table~\ref{tab:si-funnel}). Beyond InterPro task training, controlled checkpoints generalize to absent PANTHER families, low-identity regions (UniProtKB@12M), and held-out labels (\rsplusho{}), while \rsplus{} improves GO and M-CSA retrieval and the grounder localizes curated M-CSA catalytic residues. Cross-attention grounding remains the primary latency bottleneck at larger candidate budgets, and future work includes extending grounding to broader experimental sites, free-form user queries, and proteome-wide search.

{\footnotesize\bibliographystyle{ieeenat_fullname}\bibliography{references}}
\clearpage
\maketitlesupplementary
\appendix
\setcounter{table}{0}\renewcommand{\thetable}{S\arabic{table}}
\setcounter{figure}{0}\renewcommand{\thefigure}{S\arabic{figure}}
\raggedbottom%

\textbf{Overview.} Supp.~\ref{sec:supplement} reports design ablations, Supp.~\ref{sec:si-generalization} generalization tests (Tables~\ref{tab:si-reworded} and~\ref{tab:withheld}, Fig.~\ref{fig:family-generalization}), and Supp.~\ref{sec:si-robustness} additional evaluations: the benchmark and its metrics (Tables~\ref{tab:si-ignore} and~\ref{tab:si-distractors}, Fig.~\ref{fig:si-famrec-at-k}), results by entry type and region size (Fig.~\ref{fig:entry-types}), and search cost with library storage (Supp.~\ref{sec:si-storage}, Table~\ref{tab:si-storage}); Supp.~\ref{sec:si-method-details} gives implementation details. Supp.~\ref{sec:si-region-in-context} analyzes region-in-context alignment: training scale, library size, context encoding, region positives and search without predefined regions (Tables~\ref{tab:si-context-controls} and~\ref{tab:si-argmax-hits}, Figs.~\ref{fig:scale-poolwhole}, \ref{fig:si-grounder-budget} and~\ref{fig:si-score-positive}). Supp.~\ref{sec:si-grounding-analyses} examines grounding: the IoU threshold of grounded retrieval (Table~\ref{tab:si-iou}) and localizers of increasing cost on one ranking, from the retriever's residue scores to the grounder and their combination (Tables~\ref{tab:si-boundary-scale}--\ref{tab:si-curve-ablation}, Table~\ref{tab:si-funnel}, Fig.~\ref{fig:si-grounder-budget}). Supp.~\ref{sec:si-non-interpro} evaluates text not derived from InterPro: catalytic residues from M-CSA mechanism descriptions and retrieval with GO and M-CSA text (Tables~\ref{tab:si-mcsa} and~\ref{tab:si-mcsa-e2e}). Retriever names are listed in Table~\ref{tab:si-model-names}.

\textbf{Conventions.} Unless stated otherwise, tables report the test split in \% at cutoff 100; shading is column-wise within each block (darker is better) and bold marks the best value. \rsret{} is the final retriever, and in the text 2M and 4M abbreviate UniProtKB@2M and UniProtKB@4M (Table~\ref{tab:si-model-names}). Differences in the text are computed from unrounded values and may differ by 0.01 from those of the rounded table entries. Intervals are paired bootstrap confidence intervals over queries.

\section{Design ablations}
\label{sec:supplement}
The ablations in this section use \rsret{}-35M at step 10,000 as the reference model (Supp.~\ref{sec:si-retriever-training}), except for one 650M validation row and a 40,000-step 35M test result in Supp.~\ref{sec:si-encoder-choice} and the 650M models of Supp.~\ref{sec:si-grounding-stage}.

\subsection{Text-tower freezing}
\label{sec:si-text-tower}
Freezing the text tower raises validation MAP@100 on reworded queries by 7.34 points, at a cost of 3.10 points on original queries and 4.60 in region-to-text retrieval. Table~\ref{tab:text-tower-freezing} compares a frozen and a trainable text tower under the same 10,000-step budget, including original and reworded validation queries and reverse region-to-text retrieval. Both settings share encoder initialization, queries, candidate proteins and training exposure. Text-to-protein queries are the 4,194 original validation descriptions and the reworded queries of the 3,547 entries with a valid generated query (Family Recall over 575 and 505 multi-family queries); region-to-text queries are the 76,059 annotated validation regions. Paired bootstrap, trainable minus frozen: MAP@100 is 3.10 points higher on original queries (95\% CI 1.98 to 4.30) and 7.34 points lower on reworded queries (6.21 to 8.46).

Updating the text tower improves MAP@100 on original queries but lowers it on reworded queries; we therefore keep the text tower frozen to preserve retrieval performance under changed query wording. Freezing the tower costs region-to-text retrieval, which is 4.60 MAP@100 points higher with a trainable tower (22.54\% versus 17.95\%).

\begin{table}[t]
\centering\small
\setlength{\tabcolsep}{3pt}
\renewcommand{\arraystretch}{1.08}
\caption{\textbf{Text-tower freezing.} Validation split; both models start from ProTrek-35M and train for 10,000 steps, and the trainable variant also updates the text tower. All metrics at cutoff 100, in \%.}
\label{tab:text-tower-freezing}
\begin{tabular*}{\linewidth}{@{\hspace{\tabedge}\extracolsep{\fill}}lcccc@{\hspace{\tabedge}}}
\toprule
 & \multicolumn{2}{c}{\textbf{Trainable}} & \multicolumn{2}{c}{\textbf{Frozen (reference)}} \\
\cmidrule(lr){2-3}\cmidrule(l){4-5}
\textbf{\textit{Text $\boldsymbol{\to}$ protein}} & \textbf{MAP} & \textbf{FamRec} & \textbf{MAP} & \textbf{FamRec} \\
Original & \textbf{48.36} & \textbf{87.44} & 45.26 & 86.48 \\
Reworded & 17.53 & 54.40 & \textbf{24.87} & \textbf{62.68} \\
\midrule
\textbf{\textit{Region $\boldsymbol{\to}$ text}} & \textbf{MAP} & \textbf{MRR} & \textbf{MAP} & \textbf{MRR} \\
Annotated regions & \textbf{22.54} & \textbf{22.92} & 17.95 & 18.14 \\
\bottomrule
\end{tabular*}
\end{table}

\subsection{Protein and text encoders}
\label{sec:si-encoder-choice}
Initializing both towers from ProTrek-650M gives the best validation text-to-protein MAP@100 (57.61\%), and replacing either ProTrek-35M tower with an encoder not aligned between proteins and text lowers it from 45.26\% to 35.68\% or 18.13\%. Table~\ref{tab:encoder-choice} varies encoder initialization under the same 10,000-step budget, with a frozen text tower and MaxSim scoring. Starting the protein tower from ESM-2 35M~\cite{lin2023esm2} rather than ProTrek-35M lowers text-to-protein MAP@100 from 45.26\% to 35.68\%. Replacing ProTrek's trained text tower with the original abstract-only PubMedBERT~\cite{gu2020pubmedbert} lowers it to 18.13\% (the text tower is frozen in every row, so this row tests a text encoder never aligned with proteins), whereas taking both towers from ProTrek-650M raises it to 57.61\%. These comparisons favor the aligned ProTrek initialization and the larger encoder pair. The PubMedBERT swap also replaces ProTrek's tokenizer, so this row changes both the weights and the vocabulary. The ProTrek-650M row is the model reported as UniProtKB@2M in Supp.~\ref{sec:si-e-positives} (test), here evaluated on validation.

\colorlet{hm}{black}
\begin{table}[t]
\centering\small
\setlength{\tabcolsep}{1.4pt}
\renewcommand{\arraystretch}{1.08}
\caption{\textbf{Protein and text encoders.} Validation split; 10,000 steps with a frozen text tower and the same data and scoring. The first row is the reference; every MAP@100 difference from it has a 95\% CI excluding zero. Shading: column-wise, darker is better; bold: best per column. All metrics at cutoff 100, in \%.}
\label{tab:encoder-choice}
\begin{tabular*}{\linewidth}{@{\hspace{\tabedge}\extracolsep{\fill}}llcccc@{\hspace{\tabedge}}}
\toprule
\multirow{2}{*}[-0.5ex]{\textbf{Protein}} & \multirow{2}{*}[-0.5ex]{\textbf{Text}} & \multicolumn{2}{c}{\textbf{Text $\boldsymbol{\to}$ protein}} & \multicolumn{2}{c}{\textbf{Region $\boldsymbol{\to}$ text}} \\
\cmidrule(lr){3-4}\cmidrule(l){5-6}
 & & \textbf{MAP} & \textbf{FamRec} & \textbf{MAP} & \textbf{MRR} \\
\midrule
ProTrek-35M & ProTrek-35M & \cellcolor{hm!18}45.26 & \cellcolor{hm!22}86.48 & \cellcolor{hm!12}17.95 & \cellcolor{hm!12}18.14 \\
ESM-2 35M & ProTrek-35M & \cellcolor{hm!13}35.68 & \cellcolor{hm!17}80.81 & \cellcolor{hm!8}15.25 & \cellcolor{hm!7}15.37 \\
ProTrek-35M & PubMedBERT & \cellcolor{hm!3}18.13 & \cellcolor{hm!3}63.53 & \cellcolor{hm!3}12.33 & \cellcolor{hm!3}12.51 \\
ProTrek-650M & ProTrek-650M & \cellcolor{hm!25}\textbf{57.61} & \cellcolor{hm!25}\textbf{89.85} & \cellcolor{hm!25}\textbf{26.40} & \cellcolor{hm!25}\textbf{26.64} \\
\bottomrule
\end{tabular*}
\end{table}

On the test split, a separate 40,000-step continuation of \rsret{}-35M improves text-to-protein MAP@100 over ProTrek-35M from 51.11\% to 56.20\% and Family Recall@100 from 74.32\% to 86.25\%.

\subsection{Sequence context in region-to-text retrieval}
\label{sec:si-region-context}
Encoding a region within its full-length protein raises region-to-text MAP@100 by 1.13 points. On the 73,596 single-segment validation regions ranking 54,190 descriptions (isolated-region encoding requires one contiguous segment, so the reference MAP differs slightly from 17.95\% in Table~\ref{tab:text-tower-freezing}), encoding the full-length protein rather than the isolated region raises the region-to-text MAP@100 of \rsret{}-35M from 16.66\% (MRR 16.85\%) to 17.79\% (MRR 17.99\%) when the same annotated residues are scored (gain: 1.13 points; 95\% CI 0.99 to 1.27), whereas scoring all protein residues gives 14.45\% (MRR 14.63\%). Shuffled and donor flank controls across the 650M retrievers are reported in Supp.~\ref{sec:si-e-context} (Table~\ref{tab:si-context-controls}).

\subsection{Same-protein background}
\label{sec:si-background}
Using only residues outside all annotated regions as same-protein background works better than also using regions of unrelated labels, by 1.22 validation MAP@100 points. The reference model uses residues outside all annotated regions of the anchor protein as same-protein background for the text-to-region contrast. Also treating residues in regions of unrelated labels as background, with the same initialization, data and 10,000-step budget, lowers validation text-to-protein MAP@100 from 45.26\% to 44.04\% (difference $-1.22$ points; 95\% CI $-1.57$ to $-0.85$) and Family Recall@100 from 86.48\% to 85.46\% ($-1.02$; $-1.82$ to $-0.23$).

\subsection{\texorpdfstring{Training-text augmentation}{Training-text augmentation}}
\label{sec:si-text-supervision}
Among the added training texts, LLM-generated descriptions help most on reworded queries (1.69 MAP@100 points), whereas GO descriptions lower MAP@100 on original queries by 2.40 points. Table~\ref{tab:text-supervision} adds each text source separately to InterPro supervision: LLM-generated descriptions, Pfam descriptions, whole-protein Swiss-Prot annotations or GO descriptions~\cite{go2023}. All variants use the same training proteins, initialization, frozen text tower and 10,000-step budget. Only training-side entries are augmented. LLM, Pfam and GO text each replace the InterPro text with probability 0.5. Pfam descriptions are the native Pfam 38.2 descriptions of signatures integrated into the region's InterPro entry, used when the signature match coincides with the region (25,801 of 45,796 training entries; the 54,190 InterPro entries less the 3,838 withheld labels with their relatives and 4,556 entries without an eligible occurrence in the training pool); Swiss-Prot augmentation instead replaces 25\% of training samples with an approved Swiss-Prot protein, used whole, paired with one of its annotation texts; GO text is the mapped molecular-function name and definition.
On original InterPro queries, Pfam and LLM text augmentation produce no clearly resolved MAP@100 difference from the reference, while GO descriptions change MAP@100 by $-$2.40 points (95\% CI $-$2.94 to $-$1.89).
On reworded queries, LLM text augmentation raises MAP@100 from 24.87\% to 26.56\% (95\% CI for the gain: 1.18 to 2.21 points). Swiss-Prot and Pfam text give smaller MAP@100 gains, to 25.80\% and 25.41\%, whereas GO text lowers MAP@100 to 24.02\%. LLM descriptions thus help retrieval under changed wording even when the original-query score changes little.

\colorlet{hm}{black}
\begin{table}[t]
\centering\small
\setlength{\tabcolsep}{2pt}
\renewcommand{\arraystretch}{1.10}
\caption{\textbf{Training-text augmentation.} Validation MAP@100 and Family Recall@100 (\%) on original InterPro queries and reworded queries; each source is added separately to InterPro text. Shading: column-wise, darker is better; bold: best per column, which does not imply a significant difference.}
\label{tab:text-supervision}
\begin{tabular*}{\linewidth}{@{\hspace{\tabedge}\extracolsep{\fill}}lcccc@{\hspace{\tabedge}}}
\toprule
\multirow{2}{*}[-0.5ex]{\textbf{Training text}} & \multicolumn{2}{c}{\textbf{Original queries}} & \multicolumn{2}{c}{\textbf{Reworded}} \\
\cmidrule(lr){2-3}\cmidrule(l){4-5}
 & \textbf{MAP} & \textbf{FamRec} & \textbf{MAP} & \textbf{FamRec} \\
\midrule
InterPro only (reference) & \cellcolor{hm!23}45.26 & \cellcolor{hm!25}\textbf{86.48} & \cellcolor{hm!10}24.87 & \cellcolor{hm!10}62.68 \\
+ LLM & \cellcolor{hm!25}\textbf{45.44} & \cellcolor{hm!16}85.88 & \cellcolor{hm!25}\textbf{26.56} & \cellcolor{hm!25}\textbf{64.67} \\
+ Pfam & \cellcolor{hm!23}45.24 & \cellcolor{hm!20}86.14 & \cellcolor{hm!15}25.41 & \cellcolor{hm!3}61.81 \\
+ Swiss-Prot & \cellcolor{hm!18}44.67 & \cellcolor{hm!7}85.22 & \cellcolor{hm!18}25.80 & \cellcolor{hm!8}62.41 \\
+ GO & \cellcolor{hm!3}42.86 & \cellcolor{hm!3}84.94 & \cellcolor{hm!3}24.02 & \cellcolor{hm!12}63.00 \\
\bottomrule
\end{tabular*}
\end{table}

\subsection{Grounder initialization}
\label{sec:si-grounding-stage}
With the ranking of 2M fixed, initializing the grounder from 2M rather than from ProTrek-650M raises validation grounded-retrieval MAP@100 from 39.71\% to 40.65\% (difference 0.94 points; 95\% CI 0.33 to 1.62) and Family Recall@100 from 61.80\% to 64.39\% (2.60 points; 0.86 to 4.27), with the same data, training budget and fixed threshold 0.5. Initialized from ProTrek-650M, the grounder is a trained localizer on ProTrek's encoders: with region targets it reaches 39.71\%, against 29.95\% for the complete protein, and initializing it from the region-supervised retriever adds 0.94 points. A curve detector trained on ProTrek-650M's residue scores instead stays near the complete protein (Supp.~\ref{sec:si-grounding-analyses}).

\subsection{Training and inference scores}
\label{sec:si-ablation-design}
Family Recall@100 broadly follows the MAP@100 pattern of Sec.~\ref{sec:ablations} and is highest when MaxSim is used for both training and inference (86.48\%, versus 75.83\% when both use Pool and 85.81\% with Text-pool; 35M retriever trained for 10,000 steps and evaluated on validation), so MaxSim remains the best choice for text-to-protein and grounded retrieval; only region-to-text retrieval prefers pooled scores (21.74\% versus 17.95\% for MaxSim). Pooled scores also give the best region-to-text retrieval at 650M (Supp.~\ref{sec:si-e-positives}); we keep MaxSim because text-to-protein and grounded retrieval are the primary tasks.

\section{Generalization}
\label{sec:si-generalization}
Away from the training wording, labels, sequences and families, our controlled checkpoints and full models keep their lead in localization and family coverage, while their lead in MAP shrinks, and on withheld labels \rsplusho{} leads ProTrek-650M.

\subsection{Reworded queries}
\label{sec:si-reworded}
RegionSeek keeps a large lead over ProTrek-650M when the queries are rewritten, 18.10 to 26.96 grounded-retrieval MAP@100 points with or without entry names. Original test queries reuse the wording of InterPro descriptions. Table~\ref{tab:si-reworded} evaluates two kinds of rewrites, generated by an LLM prompted to rewrite each entry while preserving its scope (Supp.~\ref{sec:si-prompts}): paraphrased queries, which may keep entry names and symbols, and reworded queries, which remove them. Paraphrased queries give 4,299 test queries (616 multi-family) after near-verbatim copies are removed. For reworded queries, automatic checks filter entry-identifying names, codes and symbols, while common biochemical abbreviations are allowed, leaving 3,663 test queries (548 multi-family). RegionSeek is compared with ProTrek-650M, the strongest baseline in Table~\ref{tab:main-results}, and leads on every metric under both rewrites. On paraphrased queries it is higher by 26.96 grounded-retrieval MAP@100 points (95\% CI 25.50 to 28.32) and 23.94 text-to-protein MAP@100 points (22.67 to 25.14). On reworded queries it is higher by 18.10 grounded-retrieval MAP@100 points (16.73 to 19.52) and 30.69 Family Recall@100 points (27.45 to 34.04), and by 19.09 text-to-protein MAP@100 points (17.65 to 20.55) and 24.68 Family Recall@100 points (21.60 to 27.87).

\begin{table}[t]
\centering\footnotesize
\setlength{\tabcolsep}{3pt}
\renewcommand{\arraystretch}{1.08}
\caption{\protect\textbf{Queries in new wording.} Test queries against the 13,720 test proteins. Original: the 4,357 InterPro descriptions of Table~\ref{tab:main-results}; paraphrased: 4,299 rewrites that may keep entry names and symbols; reworded: 3,663 rewrites without them. Grounded: grounded retrieval. All metrics at cutoff 100, in \%.}
\label{tab:si-reworded}
\begin{tabular*}{\linewidth}{@{\hspace{\tabedge}\extracolsep{\fill}}lcccc@{\hspace{\tabedge}}}
\toprule
\multirow{2}{*}[-0.5ex]{\textbf{Method}} & \multicolumn{2}{c}{\textbf{Grounded}} & \multicolumn{2}{c}{\textbf{Text $\boldsymbol{\to}$ protein}} \\
\cmidrule(lr){2-3}\cmidrule(l){4-5}
 & \textbf{MAP} & \textbf{FamRec} & \textbf{MAP} & \textbf{FamRec} \\
\midrule
\multicolumn{5}{@{}l}{\textit{Original queries}} \\
ProTrek-650M~\cite{su2024protrek} & 29.97 & 34.89 & 54.63 & 76.86 \\
RegionSeek & \textbf{66.07} & \textbf{82.61} & \textbf{82.65} & \textbf{97.33} \\
\midrule
\multicolumn{5}{@{}l}{\textit{Paraphrased queries}} \\
ProTrek-650M & 28.52 & 32.07 & 51.45 & 71.69 \\
RegionSeek & \textbf{55.47} & \textbf{71.69} & \textbf{75.39} & \textbf{94.74} \\
\midrule
\multicolumn{5}{@{}l}{\textit{Reworded queries}} \\
ProTrek-650M & 20.61 & 29.38 & 36.06 & 59.95 \\
RegionSeek & \textbf{38.71} & \textbf{60.08} & \textbf{55.15} & \textbf{84.63} \\
\bottomrule
\end{tabular*}
\end{table}

\subsection{Local similarity to training regions}
\label{sec:si-local-similarity}
Retrieval of regions with low measured local sequence identity to UniProtKB training proteins improves with training: below 30\% identity UniProtKB@12M exceeds ProTrek-650M by 9.07 Recall@100 points, and for families absent from UniProtKB task training it leads by 15.42 to 19.25 points whenever a function spans at least two families. The benchmark separates test and training proteins by full-length sequence identity (Supp.~\ref{sec:si-data}); here we ask how retrieval depends on the local similarity of each test region to training proteins. For each relevant test pair, we search its annotated region against the 51.8 million eligible UniProtKB training proteins (Supp.~\ref{sec:si-data}; the training pool of the UniProtKB controls, without proteins carrying withheld labels) with MMseqs2 (sensitivity 7.5) and record the identity of its closest training protein: the highest sequence identity among the alignments, to any training protein, that cover at least half of the region. Pairs without such an alignment are placed in the lowest group (3,437 of its 5,547 pairs). Grounded recall uses the residue readout of each MaxSim retriever with one residue-score threshold for all proteins, selected on validation (0.3, and 0.4 for UniProtKB@12M; Supp.~\ref{sec:si-readout-threshold}). Figure~\ref{fig:family-generalization} (right) reports Recall@100 across these five identity strata for UniProtKB@12M versus ProTrek-650M (overall 80.05\% versus 66.11\%). Below 30\% identity, UniProtKB@12M exceeds ProTrek-650M by 9.07 points in Recall@100 (77.01\% versus 67.95\%; 95\% CI 3.14 to 15.12) and 5.52 in grounded Recall@100 (43.75\% versus 38.24\%; 1.72 to 9.25). For families absent from training (Fig.~\ref{fig:family-generalization}, left), UniProtKB@12M exceeds ProTrek-650M in Recall@100 by 15.42 to 19.25 points whenever the function spans at least two families and remains 6.66 points below it on single-family functions (95\% CI $-13.81$ to 0.08). With the same final grounder, \rsret{}'s ranking exceeds ProTrek-650M's below 30\% identity by 14.69 grounded Recall@100 points (64.02\% versus 49.32\%; 95\% CI 11.42 to 18.11). Intervals are paired bootstrap CIs over queries with 10,000 resamples.

\subsection{Withheld labels}
\label{sec:si-withheld}
On labels withheld from training, UniParc@12M trails ProTrek-650M by 12.69 MAP@100 points but leads by 5.90 Family Recall@100 points and localizes the regions far better (residue AUROC 76.01\% versus 48.86\%); \rsplusho{} (Supp.~\ref{sec:si-protrek-continuations}) overtakes ProTrek-650M (59.94\% against 55.95\% MAP@100). The holdout is strict: every training protein that carries a withheld label or one of its ancestors or descendants is removed, 41.9\% of the UniParc and 42.9\% of the UniProtKB training proteins, so that 577.5 million of the 993.9 million UniParc sequences remain (Sec.~\ref{sec:generalization}). Table~\ref{tab:withheld} summarizes the main held-out comparison; here we report the full controls comparing UniParc@12M (the InterPro-only holdout control), \rsplusho{} (our final held-out model, trained under the same label exclusion), BM25 lookups, and \rsret{}, whose last stage restores these proteins (Table~\ref{tab:si-model-names}).

\textbf{Ranking.} On the 940 withheld-label queries, UniParc@12M reaches 43.26\% MAP@100, above the BM25 + MMseqs2 entry lookup (24.99\%) but below ProTrek-650M (55.95\%; difference $-$12.69 points, 95\% CI $-$15.86 to $-$9.56), and exceeds ProTrek-650M in Family Recall@100 (82.85\% versus 76.95\%; 5.90 points, 1.42 to 10.60). The training pairs of ProTrek-650M~\cite{su2024protrek} name 247 of these 940 labels verbatim in their domain, region, repeat, protein-name or family-similarity text, whereas no training protein of UniParc@12M or \rsplusho{} carries them. \rsplusho{} (Supp.~\ref{sec:si-protrek-continuations}) reaches 59.94\% MAP@100, 3.99 points above ProTrek-650M (1.70 to 6.29), and 86.30\% Family Recall@100, 9.35 points above (5.67 to 13.22). The lookup, restricted to the same training data, ranks the InterPro entry texts with BM25 and searches the library with MMseqs2 using training regions of the top entry, with the withheld entries removed from its catalog and their proteins from its regions; it reaches 8.09\% grounded-retrieval MAP@100 and 12.89\% grounded Family Recall@100. Taking the matches of the top entry's InterPro signatures on the test proteins instead reaches 30.71\% MAP@100 and 15.31\% grounded-retrieval MAP@100; for 541 of the 940 queries the top entry matches no test protein.

\textbf{Localization.} With the protein given, both held-out retrievers localize withheld-label regions far better than ProTrek-650M's adapted readout (residue AP 67.71\% for UniParc@12M and 65.97\% for \rsplusho{} versus 49.97\%; AUROC 76.01\% and 74.10\% versus 48.86\%). The grounder after its first two training stages, 10,000 steps on UniProtKB and 10,000 on UniParc (3.84M examples without the withheld labels; Table~\ref{tab:si-training-settings}), localizes better still (residue AP 69.28\%; 1.57 points, 1.10 to 2.04). With this shared held-out grounder, \rsplusho{} leads ProTrek-650M in both grounded-retrieval MAP@100 (31.94\% versus 30.47\%) and grounded Family Recall@100 (52.78\% versus 46.01\%); on UniParc@12M's ranking, the same grounder reaches 22.73\% grounded-retrieval MAP@100 and raises grounded Family Recall@100 from 39.04\% to 50.07\% (versus 32.06\% to 46.01\% on ProTrek-650M's ranking).

\textbf{Region-to-text.} On withheld labels, UniParc@12M (16.58\%) and \rsplusho{} (16.13\%) are close to ProTrek-650M (16.94\% MAP@100).

\textbf{With the labels restored.} \rsret{} branches from the UniParc@12M run at step 20,000 and trains its last 5,000 steps with the excluded sequences added back and with descriptions of all 54,190 InterPro entries, so it sees as many training examples as UniParc@12M. It reaches 81.12\% text-to-protein MAP@100 on withheld labels, against 43.26\% for UniParc@12M and 83.07\% on the other labels (where UniParc@12M and \rsplusho{} reach 74.26\% and 76.66\%, versus 54.27\% for ProTrek-650M), so the gap on withheld labels comes mainly from not having seen them in training.

\section{Additional evaluations}
\label{sec:si-robustness}

\subsection{Performance by InterPro entry type}
\label{sec:si-entry-types}
\begin{figure*}[t]
\centering
\includegraphics[width=\textwidth]{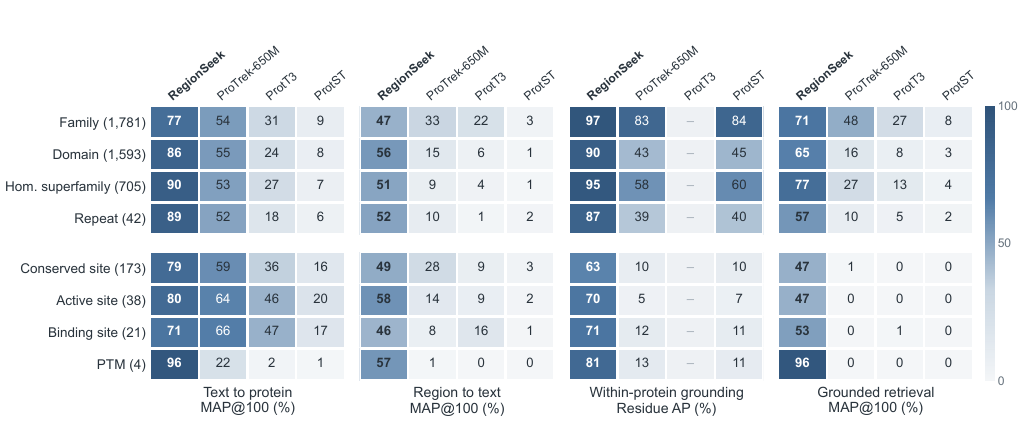}
\caption{\textbf{Performance by InterPro entry type.} Baselines predict the complete protein in grounded retrieval; RegionSeek uses the grounder for residue AP and grounded retrieval. Test results grouped by the entry type of the query (number of text queries in parentheses), in \%; dashes: no score for the task (ProtT3 has no residue-level score); for site entries (lower group), whose regions span a few residues, grounded retrieval counts a retrieved relevant protein as a hit when its highest-scoring residue lies in the site, so complete-protein predictions score the site's share of the protein; random residue AP per entry type is given in Supp.~\ref{sec:si-data}.}
\label{fig:entry-types}
\end{figure*}

RegionSeek leads ProTrek-650M for every entry type and region size, in both ranking and localization; its ranking lead is largest for long regions and its localization lead for sites of a few residues. Figure~\ref{fig:entry-types} groups the test results of Table~\ref{tab:main-results} and Table~\ref{tab:grounding} by the entry type of the query's label; each query is still ranked against the full library.

\textbf{Longer regions.} For Family, Domain, Homologous superfamily and Repeat entries, RegionSeek leads ProTrek-650M in every task of Fig.~\ref{fig:entry-types}. Its text-to-protein advantage is largest for Homologous superfamily (90.1 versus 52.8 MAP@100), Repeat (88.8 versus 51.9) and Domain entries (86.2 versus 54.9), and it also leads on Family entries (76.9 versus 54.5). With the same grounder, its ranking gives 64.62\%, 56.60\% and 77.13\% grounded-retrieval MAP@100 for Domain, Repeat and Homologous superfamily entries, against 37.94\%, 34.39\% and 43.41\% with ProTrek-650M's ranking (differences 26.68, 22.20 and 33.72 points, all 95\% CIs above zero).

\textbf{Sites.} For conserved-site, active-site, binding-site and PTM entries, which span only a few residues, RegionSeek leads in ranking and, by a much wider margin, in localization. It ranks proteins better for them (79.2, 80.0 and 70.8 MAP@100 for conserved, active and binding sites, against 59.5, 63.9 and 65.5; 38, 21 and 4 queries for active, binding and PTM sites). Within a protein, threshold-free residue AP is more informative than an IoU threshold for such sites: the grounder reaches 70.2 and 70.6 on active and binding sites, against 4.8 and 11.9 for ProTrek-650M (random 4.60 and 8.00; 270 and 311 query--protein pairs). Because an IoU of 0.5 requires an almost exact match on a few residues, Fig.~\ref{fig:entry-types} counts a retrieved relevant protein as a grounded hit when its highest-scoring residue lies in the site. RegionSeek then reaches 47.23, 47.26, 53.20 and 96.22 grounded-retrieval MAP@100 for conserved-site, active-site, binding-site and PTM entries, against 32.03, 36.45, 49.13 and 22.37 for ProTrek-650M's ranking with the same grounder (differences 15.19, 10.81, 4.07 and 73.85 points; the binding-site interval, over 21 queries, includes zero) and at most 0.59 for complete-protein predictions.

\textbf{By region size.} RegionSeek's ranking leads in every region-size group, and the grounder's advantage within a protein is largest for small regions. Grouped by the region's share of the protein (under 0.1, 0.1 to 0.3, 0.3 to 0.6 and at least 0.6), RegionSeek's ranking leads ProTrek-650M's ranking, both followed by the same grounder, by 12.53 to 31.91 grounded-retrieval MAP@100 points in every group (all 95\% CIs above zero): 19.53\% and 47.98\% against 7.00\% and 23.06\% for shares under 0.1 and 0.1 to 0.3, where a complete-protein prediction scores zero, 72.01\% against 40.10\% for 0.3 to 0.6, and 81.15\% against 53.39\% for at least 0.6. Within a protein, the grounder reaches IoU $\geq 0.5$ for 28.32\% of the 2,599 pairs whose region covers under a tenth of the protein, against 4.85\% for the retriever's own readout at threshold 0.6 (difference 23.47 points, 95\% CI 13.62 to 33.41), and 63.08\% against 22.93\% for 0.1 to 0.3; for regions covering at least 0.6 of the protein, which the complete protein recovers by construction, it adds 3.54 points, and complete-protein predictions reach 83.03\% grounded-retrieval MAP@100 with RegionSeek's ranking, 1.88 points above the grounder. For regions under a tenth of the protein, the grounder's residue AP is 68.54\%, against 8.37\% for ProTrek-650M (random 6.72\%), and its residue AUROC exceeds ProTrek-650M's by 36.5 to 52.1 points in every group.

\subsection{Family coverage versus retrieval depth}
\label{sec:si-famrec-depth}
\begin{figure}[t]
\centering
\includegraphics[width=\columnwidth]{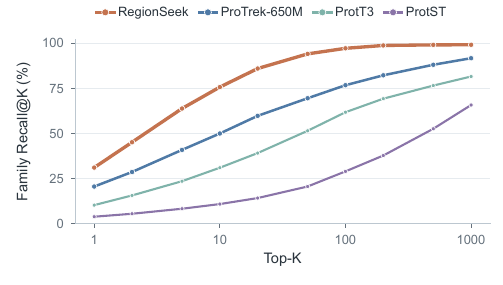}
\caption{\textbf{Family coverage versus retrieval depth.} Family Recall@$K$ on the 628 multi-family test queries.}
\label{fig:si-famrec-at-k}
\end{figure}

Figure~\ref{fig:si-famrec-at-k} extends the Family Recall@100 comparison of Fig.~\ref{fig:quality-coverage} to depths from 1 to 1,000; RegionSeek leads at every depth.

\subsection{Comparison with a GO-conditioned residue predictor}
\label{sec:si-pfresgo-grounding}
Conditioned on the same GO term as PFresGO, RegionSeek's grounder reaches 69.63\% residue AP, against 57.34\% for PFresGO, and 92.87\% with the InterPro description. Table~\ref{tab:si-pfresgo-grounding} compares RegionSeek and the ProTrek residue-projection adapter with PFresGO~\cite{pan2023pfresgo} on identical test pairs.
This subset retains only InterPro labels with a unique direct mapping to a molecular-function GO term supported by PFresGO, and proteins no longer than 1,000 residues. Of its 6,936 test pairs, 81 whose region covers the whole protein are excluded; the mean positive-residue fraction of the remaining 6,855 pairs is 50.27\%.
PFresGO is conditioned on the mapped GO term; RegionSeek is evaluated both with the same term, as its name and definition, and with the InterPro description used throughout the benchmark.
All methods use the same InterPro fragment-union targets.
With the GO term, RegionSeek's grounder reaches 69.63\% residue AP and 70.52\% AUROC, 12.29 and 12.81 points above PFresGO (95\% CI 11.59 to 13.01 and 11.92 to 13.69), and its retriever's own readout 67.15\% and 72.15\%. With the InterPro description, the grounder reaches 92.87\% residue AP and the retriever 82.83\%, compared with 51.88\% for ProTrek-650M.

\begin{table}[t]
\centering\small
\setlength{\tabcolsep}{3pt}
\renewcommand{\arraystretch}{1.08}
\caption{\textbf{Grounding on the PFresGO-compatible subset.} 6,855 test pairs whose label maps to a PFresGO-supported molecular-function GO term (\%); a random residue ordering gives 51.09\% AP and 50\% AUROC. GO term: every method is conditioned on the mapped term (name and definition for RegionSeek); InterPro description: the benchmark query.}
\label{tab:si-pfresgo-grounding}
\begin{tabular*}{\linewidth}{@{\hspace{\tabedge}\extracolsep{\fill}}lcc@{\hspace{\tabedge}}}
\toprule
\textbf{Method} & \textbf{Residue AP} & \textbf{AUROC} \\
\midrule
\multicolumn{3}{@{}l}{\textit{GO term}} \\
PFresGO & 57.34 & 57.71 \\
\rsret{} & 67.15 & \textbf{72.15} \\
RegionSeek grounder & \textbf{69.63} & 70.52 \\
\midrule
\multicolumn{3}{@{}l}{\textit{InterPro description}} \\
ProTrek-650M + projection & 51.88 & 48.39 \\
\rsret{} & 82.83 & 88.51 \\
RegionSeek grounder & \textbf{92.87} & \textbf{96.26} \\
\bottomrule
\end{tabular*}
\end{table}

\subsection{Baseline input for region-to-text retrieval}
\label{sec:si-baseline-region-input}
RegionSeek leads in region-to-text retrieval under every input setting, and region-in-context input gives its best result, 51.24\% MAP@100 against 19.23\% for the strongest baseline input. Table~\ref{tab:si-baseline-region-input} compares full-protein encoding, cropped-region encoding and region-specific representations within the protein context. Whole-protein encoding uses the native global readout, so all regions of a protein share one ranking (the setting of Table~\ref{tab:main-results}). Cropped-region encoding encodes the span from the first to the last fragment of the region, gaps included. Region-in-context encoding encodes the whole protein and pools only the region's residues before the native projection head (ProtST, ProTrek) or restricts the Q-Former cross-attention to those residues (ProtT3). ProtT3 uses its protein--text contrastive (PTC) scores for all inputs; its pipeline reranked with the protein--text matching (PTM) head with whole-protein input is reported in Table~\ref{tab:main-results}. For RegionSeek, whole-protein and cropped-region inputs score all residues of the encoded sequence. Full-protein encoding is strongest for ProtT3 and both ProTrek models, while ProtST remains near zero across settings. RegionSeek reaches 51.24\% MAP@100 with region-in-context input, 43.59\% with cropped regions and 37.36\% with whole proteins, compared with 19.23\% for the strongest baseline input configuration. It leads under each input setting, with its highest score obtained by encoding the full protein and scoring only the annotated residues.

\colorlet{hm}{black}
\begin{table}[t]
\centering\footnotesize
\setlength{\tabcolsep}{3pt}
\renewcommand{\arraystretch}{1.08}
\caption{\textbf{Baseline input for region-to-text retrieval.} Test MAP@100 and MRR@100 (\%). Whole protein: native global readout for baselines, all-residue scoring for RegionSeek; cropped region: span from the first to the last fragment; region in context: annotated residues encoded within the full protein. Shading: column-wise, darker is better; bold: best per column. ProtT3 uses its PTC similarity (Supp.~\ref{sec:si-baselines}), hence 12.95\% rather than the 10.60\% of the pipeline reranked by protein--text matching (PTM) in Table~\ref{tab:main-results}.}
\label{tab:si-baseline-region-input}
\begin{tabular*}{\linewidth}{@{\hspace{\tabedge}\extracolsep{\fill}}lcccccc@{\hspace{\tabedge}}}
\toprule
\multirow{2}{*}[-0.5ex]{\textbf{Method}} & \multicolumn{2}{c}{\textbf{\shortstack{Whole\\protein}}} & \multicolumn{2}{c}{\textbf{\shortstack{Cropped\\region}}} & \multicolumn{2}{c}{\textbf{\shortstack{Region\\in context}}} \\
\cmidrule(lr){2-3}\cmidrule(lr){4-5}\cmidrule(l){6-7}
 & \textbf{MAP} & \textbf{MRR} & \textbf{MAP} & \textbf{MRR} & \textbf{MAP} & \textbf{MRR} \\
\midrule
ProtST~\cite{xu2023protst} & \cellcolor{hm!3}1.87 & \cellcolor{hm!3}1.99 & \cellcolor{hm!3}1.89 & \cellcolor{hm!3}1.97 & \cellcolor{hm!4}1.85 & \cellcolor{hm!4}1.95 \\
ProtT3 (PTC)~\cite{liu2024prott3} & \cellcolor{hm!10}12.95 & \cellcolor{hm!10}13.28 & \cellcolor{hm!7}10.15 & \cellcolor{hm!7}10.46 & \cellcolor{hm!7}10.40 & \cellcolor{hm!8}10.81 \\
ProTrek-35M~\cite{su2024protrek} & \cellcolor{hm!13}18.13 & \cellcolor{hm!13}18.62 & \cellcolor{hm!9}12.85 & \cellcolor{hm!9}13.18 & \cellcolor{hm!3}0.10 & \cellcolor{hm!3}0.10 \\
ProTrek-650M~\cite{su2024protrek} & \cellcolor{hm!14}19.23 & \cellcolor{hm!14}19.67 & \cellcolor{hm!9}13.94 & \cellcolor{hm!9}14.26 & \cellcolor{hm!3}0.37 & \cellcolor{hm!3}0.42 \\
\midrule
RegionSeek & \cellcolor{hm!25}\textbf{37.36} & \cellcolor{hm!25}\textbf{38.05} & \cellcolor{hm!25}\textbf{43.59} & \cellcolor{hm!25}\textbf{44.27} & \cellcolor{hm!25}\textbf{51.24} & \cellcolor{hm!25}\textbf{52.08} \\
\bottomrule
\end{tabular*}
\end{table}

\subsection{Sensitivity to ancestor-only proteins}
\label{sec:si-ignore}
The treatment of ancestor-only proteins changes MAP@100 by at most 0.55 points and does not change the comparison. Under the effective-budget treatment, the $I$ ancestor-only proteins in the raw top 100 are removed without refilling, leaving $B=100-I$ ranked candidates whose AP uses denominator $\min(N,B)$ over the query's $N$ relevant proteins (and 0 if $B=0$). We recompute the main test comparisons from saved rankings under two alternatives: removing ancestor-only proteins before truncation, with AP denominator $\min(N,100)$, or counting them as negatives. The raw top 100 contains 0.38 (ProTrek-650M) and 0.60 (RegionSeek) ignored proteins per query. For both methods, removing them before truncation changes MAP@100 by less than 0.01 points and leaves Family Recall@100 unchanged. Counting them as negatives lowers text-to-protein MAP@100 by 0.36 (ProTrek-650M) and 0.55 points (RegionSeek) and grounded-retrieval MAP@100 by 0.17 and 0.35 points (differences of unrounded values), with Family Recall@100 unchanged (not shown), so the comparison keeps its direction (Table~\ref{tab:si-ignore}).
\begin{table}[t]
\centering\scriptsize
\setlength{\tabcolsep}{2.2pt}
\renewcommand{\arraystretch}{1.08}
\caption{\textbf{Ancestor-only proteins.} Test MAP@100 (\%) under the effective-budget treatment (Cur.), removal before truncation (Drop) or counting as negatives (Neg.). $\bar{I}$: mean ignored proteins per query in the raw top 100. Grounded: grounded retrieval.}
\label{tab:si-ignore}
\begin{tabular*}{\linewidth}{@{\hspace{\tabedge}\extracolsep{\fill}}lccccccc@{\hspace{\tabedge}}}
\toprule
\multirow{2}{*}[-0.5ex]{\textbf{Method}} & \multirow{2}{*}[-0.5ex]{\textbf{$\boldsymbol{\bar{I}}$}} & \multicolumn{3}{c}{\textbf{Grounded}} & \multicolumn{3}{c}{\textbf{Text $\boldsymbol{\to}$ protein}} \\
\cmidrule(lr){3-5}\cmidrule(l){6-8}
 & & \textbf{Cur.} & \textbf{Drop} & \textbf{Neg.} & \textbf{Cur.} & \textbf{Drop} & \textbf{Neg.} \\
\midrule
ProTrek-650M & 0.38 & 29.97 & 29.97 & 29.80 & 54.63 & 54.63 & 54.27 \\
RegionSeek & 0.60 & 66.07 & 66.07 & 65.71 & 82.65 & 82.65 & 82.10 \\
\bottomrule
\end{tabular*}
\end{table}

\subsection{Larger protein library}
\label{sec:si-distractors}
RegionSeek keeps its lead as benchmark-negative distractors are added: with 100,000 of them, it reaches 57.29\% grounded-retrieval MAP@100, against 21.36\% for ProTrek-650M, and with 1,000,000 it reaches 46.62\% grounded-retrieval and 58.33\% text-to-protein MAP@100, against 15.75\% and 28.53\%. Stored as 4-bit residual codes at one seventh of the FP32 storage, its index keeps 44.29\% and 55.28\%. Table~\ref{tab:si-distractors} extends the 100,000-distractor comparison of Table~\ref{tab:main-results} to 25,000, 50,000 and 1,000,000 distractors; smaller sets are subsets of larger ones. All evaluated methods lose accuracy as the library grows, and the ranking of the primary uncompressed models is preserved at every size. Distractors are a random sample of UniProtKB proteins shorter than 1,022 residues that carry no InterPro entry related to any test query and match no test sequence; they are never relevant. When a distractor ties exactly with an original protein, the original protein is ranked first.

\subsection{\texorpdfstring{Library storage and search cost}{Library storage and search cost}}
\label{sec:si-storage}
Compressed residue indexes reduce storage from 40.5 to 3.0 times ProTrek's with at most 0.92 points lost under full decompression (1.11 in two-stage lookup), and retrieval takes about 30 ms per query; grounding the top 100 dominates the cost, and multi-level localization cuts the time per query including retrieval from 8.28 to 1.69 s while staying within 0.27 grounded-retrieval MAP@100 points (Table~\ref{tab:si-storage}; Supp.~\ref{sec:si-boundary-heads}, Table~\ref{tab:si-funnel}). RegionSeek keeps one 128-dimensional vector per residue and therefore needs 40.5 times the storage of ProTrek's single protein vector in FP32. FP16 halves this storage, with all four reported metrics unchanged to two decimal places. A ColBERTv2-style 2-bit residual code, a 4-byte centroid identifier and 2 bits per dimension per residue with one shared table of 32,768 FP16 centroids, reduces it to 3.0 times ProTrek, lowering MAP@100 and Family Recall@100 by at most 0.92 points. Keeping only the centroid identifier of each residue needs 0.47 times ProTrek's storage and still reaches 76.90\% text-to-protein MAP@100, 5.75 points below FP32 (82.65\%) and above ProTrek-650M (54.63\%). Library totals are 56.2 MB for ProTrek (FP32) and 2,277.6, 1,138.9, 168.6 and 26.3 MB for RegionSeek in FP32, FP16, 2-bit residual and centroid-identifier form. With the 1,000,000 distractors of Table~\ref{tab:si-distractors} (1,013,720 proteins, 259,514,488 residues), the index takes 132.9 GB in FP32 and 17.66 GB as 4-bit residuals plus 1.04 GB of centroid ids, against 4.15 GB for ProTrek-650M. Scaled linearly from this library, 250 million proteins would need about 0.26 TB of centroid ids (plus the protein sequences, which the grounder reads anyway), against about 1.02 TB (0.51 TB in FP16) for ProTrek-650M's single vectors. Grounded retrieval in this table uses the retriever's own residue readout at the validation-selected threshold 0.6, not the grounder.
\begin{table}[t]
\centering\scriptsize
\setlength{\tabcolsep}{2.5pt}
\renewcommand{\arraystretch}{1.08}
\caption{\textbf{Library storage and search time.} Bytes per protein for the 13,720-protein test library, ratio to ProTrek in FP32, retrieval time per query on one A40 (FP32 without TF32, including text encoding; Supp.~\ref{sec:si-search-cost}) and test retrieval with the decompressed vectors. Grounded uses the retriever's residue readout; ProTrek rows predict the complete protein. Ratios of the compressed forms include shared tables amortized over this library. $^\S$Centroid lookup over the library, then decompression and rescoring of the top 100 only.}
\label{tab:si-storage}
\begin{tabular*}{\linewidth}{@{\hspace{\tabedge}\extracolsep{\fill}}lrrrcccc@{\hspace{\tabedge}}}
\toprule
\multirow{2}{*}[-0.5ex]{\textbf{Storage}} & \multirow{2}{*}[-0.5ex]{\textbf{B/protein}} & \multirow{2}{*}[-0.5ex]{\textbf{Ratio}} & \multirow{2}{*}[-0.5ex]{\textbf{ms}} & \multicolumn{2}{c}{\textbf{Grounded}} & \multicolumn{2}{c}{\textbf{Text $\boldsymbol{\to}$ protein}} \\
\cmidrule(lr){5-6}\cmidrule(l){7-8}
 & & & & \textbf{MAP} & \textbf{FamRec} & \textbf{MAP} & \textbf{FamRec} \\
\midrule
\multicolumn{8}{@{}l}{\textit{ProTrek (one vector per protein)}} \\
35M, FP32 & 4,096 & 1.0$\times$ & 15.31 & 28.29 & 33.28 & 51.11 & 74.32 \\
650M, FP32 & 4,096 & 1.0$\times$ & 15.23 & 29.97 & 34.89 & 54.63 & 76.86 \\
\midrule
\multicolumn{8}{@{}l}{\rsret{} \textit{(one vector per residue)}} \\
FP32 & 166,007 & 40.5$\times$ & 32.96 & 51.71 & 61.25 & 82.65 & 97.33 \\
FP16 & 83,007 & 20.3$\times$ & 38.74 & 51.71 & 61.25 & 82.65 & 97.33 \\
2-bit residual & 12,291 & 3.0$\times$ & 92.39 & 51.09 & 60.57 & 81.73 & 97.17 \\
2-bit, two-stage$^\S$ & 12,291 & 3.0$\times$ & 27.59 & 50.97 & 60.53 & 81.54 & 97.03 \\
Centroid id & 1,916 & 0.47$\times$ & 26.25 & 47.61 & 60.38 & 76.90 & 97.03 \\
\bottomrule
\end{tabular*}
\end{table}

\par\phantomsection\label{sec:si-search-cost}\textbf{Search cost.} Retrieval takes tens of milliseconds per query and grounding dominates the cost. Table~\ref{tab:si-storage} times search on the test library on one NVIDIA A40 GPU (medians over three rotated passes). Per query, ProTrek-650M takes 15.23 ms and RegionSeek's retriever 32.96 ms with FP32 residue vectors; text encoding costs about 15 ms in both, and the difference is scoring, 0.29 ms for one vector per protein against 17.83 ms for the 4,448,250 residue vectors of the library. Scoring centroid ids through a query--centroid lookup avoids decompression and takes 26.25 ms, with the same ranking as decompressed centroid ids. Ranking the library by centroid lookup and rescoring only the top 100 proteins with their 2-bit residuals takes 27.59 ms per query, faster than FP32 scoring, with the storage of the 2-bit form and 0.19 points below its text-to-protein MAP@100 (81.54\% against 81.73\%). Running the grounder alone on the top 100 proteins takes 8.25 s per query (7.27 s in batches of 20), more than two orders of magnitude above retrieval, so localization scales with the number of proteins that are grounded, not with the library size; Supp.~\ref{sec:si-boundary-heads} combines these index forms with lighter localization (Table~\ref{tab:si-funnel}).

\section{\texorpdfstring{Implementation details}{Implementation details}}
\label{sec:si-method-details}

\subsection{Data, splits and benchmark}
\label{sec:si-data}
\paragraph{Training pools.}
The UniProtKB training pool, after excluding the 58,547,581 of 136,446,937 proteins that carry withheld labels or their relatives, contains 77,899,356 proteins with 224,652,482 region instances; region-supervised training samples only its 51,816,194 eligible training proteins. The complete UniParc pool contains 993,876,059 sequences with 5,232,459,194 region instances, including 193,580,090 sequences without InterPro annotations, which are never sampled as queries, and 277,546 annotated sequences without an eligible label; region-supervised training samples only the 800,018,423 eligible training proteins, which carry at least one label that has an annotated region instance and occurs in at least two training proteins; 383,700,099 of them remain once proteins carrying withheld labels or their relatives are excluded. These pool sizes differ from the number of sampled training examples (Table~\ref{tab:si-training-settings}).

\paragraph{Split separation.}
We remove from the UniParc pool every sequence similar to a validation or test protein, using the same criterion as for the UniProtKB split. All 1,086,882,406 UniParc 2026\_02 sequences were searched with MMseqs2 (17-b804f; sensitivity 5.7, E-value $10^{-3}$, one iteration, no limit on the number of reported targets) against the 16,174 validation and 14,349 test sequences of the split, counted before the 1,022-residue length limit of the benchmark. Every UniParc sequence with at least 30\% identity and 80\% coverage of both sequences to any of them was removed: 93,006,347 sequences, of which 53,249,329 matched a test sequence, 45,379,340 a validation sequence and 5,622,322 both (the test and validation counts each include these). The remaining 993,876,059 sequences form the training pool. This removal uses sequence similarity only. Labels are held out separately: the first two training stages exclude every protein that carries one of the 1,000 withheld labels or their ancestors or descendants (Sec.~\ref{sec:generalization}), and the last stage restores them (Supp.~\ref{sec:si-retriever-training}). The 1,000 withheld labels of the validation split and those of the test split are disjoint, as are the two sets with their relatives (1,630 and 2,208 labels); every model that withholds labels excludes the union of 3,838 labels. Relatives of withheld labels are not benchmark queries, so the non-withheld test labels (Supp.~\ref{sec:si-withheld}) and the validation label set $\mathcal{L}_0$ (Sec.~\ref{sec:ablations}) contain none of them. Under the 1,022-residue limit, 60 withheld test labels and 91 withheld validation labels keep no relevant protein, leaving 940 and 909 queries. Regions of test proteins that resemble training regions are analyzed in Supp.~\ref{sec:si-local-similarity}.

\paragraph{Benchmark.}
Each region instance pairs the description of an InterPro label with one annotated region of that label, given by its fragments at their sequence positions; hierarchy rules determine eligible negatives and ignored proteins. The test split has 4,357 queries, 13,720 proteins, 33,160 relevant query--protein pairs and 57,620 annotated regions; a region with several fragments enters the IoU as the union of its fragments. The evaluation proteins are all members of the UniProtKB clusters at 30\% identity that a seeded hash of the cluster representative assigns to the split (probability $10^{-4}$ for each split), restricted to complete proteins shorter than 1,022 residues. A test query has 7.61 relevant proteins on average (median 2; 40.5\% of queries have one). Family Recall@100 counts the PANTHER families of a query's relevant proteins; relevant proteins without a PANTHER family (1,586 of the 10,917 relevant test proteins) add no family to the numerator or the denominator.

Within-protein grounding excludes the 616 of 33,160 test pairs whose annotated region covers the whole protein: AUROC is undefined for these all-positive pairs, and the same 32,544 eligible pairs are used for both AP and AUROC. The Random row of Table~\ref{tab:grounding} gives the exact expected AP of a uniformly random residue ordering, computed for each pair from its length $n$ and number of positive residues $k$ as $\frac{1}{n}\bigl[\frac{k-1}{n-1}(n-H_n)+H_n\bigr]$, where $H_n$ is the $n$-th harmonic number, and averaged over the 32,544 pairs: 55.81\%. Five random shufflings agree to within 0.01 points (55.80\%, s.d.\ 0.01). The mean positive-residue fraction is 55.09\%. By entry type, random AP is 4.60\% for active sites (270 pairs), 8.00\% for binding sites (311), 9.40\% for conserved sites (1,563), 10.18\% for PTM sites (14), 35.98\% for repeats (317), 42.73\% for domains (10,993), 57.00\% for homologous superfamilies (10,160) and 82.70\% for families (8,916).

We will release the benchmark: the validation and test splits, the original and reworded queries, relevance and ignore labels, region annotations and the evaluation code.

\paragraph{Example query.}
\label{sec:si-ring-query}
The query of Fig.~\ref{fig:ring-family-hits} (IPR020472, PAC1/LIS1-like WD-40 repeat) was drawn uniformly at random with a fixed seed from the 31 test queries whose relevant proteins number at least ten, span at least five PANTHER families and have a median region fraction below 0.2. The draw used no model output; the filters select queries whose relevant proteins span several families and carry small regions, the setting the example is meant to illustrate and in which RegionSeek's advantage is large (Fig.~\ref{fig:quality-coverage}). As in the benchmark, the query is the complete InterPro description, and it has no ignored proteins, so every retrieved protein is either relevant or a negative. The three proteins of Fig.~\ref{fig:text-residue-cases} were drawn uniformly at random with a fixed seed from the 2,245 proteins of the domain swap (Sec.~\ref{sec:matching-analysis}) before any score was inspected, and were not redrawn; only their panel order was chosen for layout.

\subsection{Prompts for training text and reworded queries}
\label{sec:si-prompts}
\textit{Training-text augmentation.} Besides InterPro names and abstracts, the final models see other descriptions of the same regions: the native Pfam~\cite{PaysanLafosse2025Pfam} description of the signature whose match defines the region, and text written by an LLM (GLM-5.3-flash, a model of the GLM-5 family~\cite{GLM5Team2026}) from the InterPro description, namely one paraphrase and two short search sentences.
When a region has such a description, it replaces the InterPro text with probability 0.5.

\textit{Reworded query evaluation.} We generate reworded test queries with a different LLM (DeepSeek-V4-Pro~\cite{DeepSeekAI2026V4}, thinking mode disabled, temperature 0.2) and a different prompt, which asks for one text of at most 80 words that describes the same entry in new wording and keeps its scope, neither broader nor narrower. Automatic checks reject entry-identifying names and their variants, identifiers, database names and disallowed abbreviations or symbols; common biochemical abbreviations such as DNA, RNA, ATP and NAD are explicitly allowed, leaving reworded queries for 3,663 of the 4,357 test entries. Paraphrased queries use the same model and a prompt that allows names and symbols; checks remove only accessions, texts over 80 words and near-verbatim copies.
The validation ablations in Tables~\ref{tab:text-tower-freezing} and~\ref{tab:text-supervision} use reworded queries generated in the same way for 3,547 of the 4,194 validation entries.

Figures~\ref{fig:si-prompt-train} and~\ref{fig:si-prompt-eval} reproduce the training-text augmentation and reworded query generation prompts, respectively.

\subsection{Retriever training}
\label{sec:si-retriever-training}
Training samples one protein, one eligible InterPro label and one annotated region instance. Let $U_R=\{u_i:i\in R\}$ be its contextual residue vectors and $V_t$ the retained text-token vectors. We write $S(Q,D)$ for the mean-MaxSim rule of Eq.~\eqref{eq:region-score}, with $Q$ as query vectors and $D$ as candidate vectors. The two training directions use $S(V_t,U_R)$ and $S(U_R,V_t)$. Proteins within the 1,022-residue input limit are encoded in full; longer proteins use a window containing the complete selected instance.

For text-to-region training, the positive is the selected region. Cross-protein negatives use all valid residues of the other proteins in the batch, as encoded, that do not carry the label or its descendants, so proteins carrying only an ancestor remain negatives in training, whereas evaluation ignores them; the same-protein negative, when nonempty, uses the residues outside all annotated regions. For region-to-text training, negatives are distinct batch descriptions whose label and descendants are absent from the protein. \rsret{}-35M, and the 650M retriever during training on UniProtKB, draw negatives from the device-local batch only. During training on UniParc, the 650M retriever gathers the proteins and descriptions of all eight devices before applying the same eligibility rules; tensors gathered from remote devices carry no gradient, while the local tensors retain theirs.

For query vectors $Q$, positive candidate vectors $D^+$ and eligible negatives $\mathcal{N}$, the directional contrastive loss is
\begin{equation}
 \begin{aligned}
 \ell(Q,D^+,\mathcal{N})={}&-S(Q,D^+)/\tau\\
 &+\log\!\sum_{D\in\{D^+\}\cup\mathcal{N}}\!\exp(S(Q,D)/\tau),
 \end{aligned}
\end{equation}
with temperature $\tau=0.1$. Let $\mathcal{I}_t$ and $\mathcal{I}_r$ index examples with at least one eligible negative in that direction. The retriever objective is
\begin{equation}
 \mathcal{L}_{\mathrm{ret}}=
 \tfrac12\operatorname{avg}_{i\in\mathcal{I}_t}\ell_i^{t\to r}
 +\tfrac12\operatorname{avg}_{i\in\mathcal{I}_r}\ell_i^{r\to t},
 \label{eq:loss}
\end{equation}
with an empty directional average defined as zero.

Table~\ref{tab:si-training-settings} summarizes the training schedules of the retriever and grounder; the architecture and objectives are described in Sec.~\ref{sec:method}. When the retriever is evaluated alone, it is written \rsret{}; the 35M variant has the 35M protein encoder and no grounder. Special, padding and punctuation-only text tokens are excluded from scoring. Earlier training stages and ablation models without explicit label restoration exclude proteins carrying any of 1,000 withheld InterPro labels per evaluation split, or their ancestors or descendants (577.5 million UniParc sequences remain, 383.7 million of them eligible queries); the final continuation (and its full-scale single-vector control Pool-Whole-Full) restores these proteins and uses descriptions of all 54,190 InterPro entries. The 35M ablation reference is used at step 10,000, trained with per-device batch size 24 on eight GPUs. The separate 35M test result in Supp.~\ref{sec:si-encoder-choice} uses its 40,000-step continuation, with the per-device batch increased to 120 after step 20,000.\par\phantomsection\label{sec:si-protrek-continuations}\textbf{RegionSeek\textsuperscript{+}.} \rsplus{} extends the training of \rsret{} in two stages and adds a protein-level score. For 12,500 steps, Swiss-Prot and GO text are mixed in: with probability 0.15 a training example is replaced by a whole Swiss-Prot protein paired with one of its annotation fields, and an example whose label maps to GO molecular-function terms takes the name and definition of one such term with probability 0.5; the Swiss-Prot entries and GO terms of the withheld labels enter for the last 7,500 steps. For a further 3,750 steps, the protein--text pairs used to train ProTrek-650M make up a quarter of the training examples, every pair whose protein is sequence-dissimilar from the test proteins (35,938,690 pairs): pairs carrying a residue span within the sequence window supervise that span in $\mathcal{L}_{\mathrm{ret}}$ without in-protein background negatives, while whole-protein Swiss-Prot and non-positional ProTrek pairs supervise the full encoded sequence. In parallel, a protein-level head maps the protein encoder's first-token vector through ProTrek-650M's protein projection, trained on every training example (InterPro/GO, Swiss-Prot, and ProTrek pairs) to match ProTrek-650M's frozen embedding of the paired text (InfoNCE loss with weight 0.5, added to $\mathcal{L}_{\mathrm{ret}}$). \rsplus{} ranks by the average of the residue-level (MaxSim) and protein-level scores after z-scoring each over the library proteins for every query. The 163 GO query terms, the 887 M-CSA reference proteins and proteins of the validation and test splits are never used. \rsplusho{} applies the same training to UniParc@12M and relates to \rsplus{} as UniParc@12M to \rsret{}: its 7,500 Swiss-Prot and GO steps use 273,309 Swiss-Prot entries and GO terms, none tied to a withheld label, and it takes only the ProTrek-650M pairs whose protein is already among its training proteins (17,438,722 pairs), so throughout our post-pretraining stages it never trains on a protein that carries a withheld label or resembles a test protein.

\begin{table}[t]
\centering\footnotesize
\setlength{\tabcolsep}{3pt}
\renewcommand{\arraystretch}{1.08}
\caption{\textbf{Training settings of RegionSeek.} Three stages: UniProtKB; UniParc with the withheld labels excluded; UniParc with all entries restored. The final stage restores the excluded proteins in two steps: half of them during its first 2,500 steps and all of them for the remaining steps. Joint global--local continuations (\protect\rsplus{}, \protect\rsplusho{}) are detailed in Supp.~\ref{sec:si-protrek-continuations}.}
\label{tab:si-training-settings}
\begin{tabular*}{\linewidth}{@{\hspace{\tabedge}\extracolsep{\fill}}l>{\raggedright\arraybackslash}p{0.325\linewidth}>{\raggedright\arraybackslash}p{0.325\linewidth}@{\hspace{\tabedge}}}
\toprule
 & \textbf{Retriever} & \textbf{Grounder} \\
\midrule
Initialization & ProTrek-650M & UniProtKB@2M \\
Trained & Protein encoder, alignment projections & Protein encoder, cross-attention, residue head \\
Text encoder & Frozen & Frozen \\
Data & UniProtKB, then UniParc 2026\_02 & UniProtKB, then UniParc 2026\_02 \\
Steps per stage & 10,000 + 10,000 + 5,000 & 10,000 + 10,000 + 7,500 \\
Examples per stage & 1.92M + 6.40M + 3.20M & 1.92M + 1.92M + 1.44M \\
Batch per device & 24, then 80 & 24 \\
Negatives & Device-local on UniProtKB; gathered over 8 devices on UniParc & One mismatched description \\
Loss & Bidirectional contrastive, $\tau=0.1$ & Balanced residue BCE \\
Optimizer & AdamW, LR $10^{-5}$, FP32 & AdamW, LR $10^{-5}$, FP32 \\
Max.\ length & 1,022 residues; 512 tokens & 1,022 residues; 512 tokens \\
Selection & Validation text-to-protein MAP@100; final stage: fixed step & Validation grounded-retrieval MAP@100; final stage: fixed step \\
Residue threshold & 0.6 (validation) & 0.5 (fixed) \\
\bottomrule
\end{tabular*}
\end{table}
\begin{table*}[t]
\centering\scriptsize
\setlength{\tabcolsep}{1.6pt}
\renewcommand{\arraystretch}{1.08}
\caption{\textbf{Retrievers named in the paper and supplement.} All 650M retrievers start, directly or through the model they continue, from ProTrek-650M (\rsret{}-35M starts from ProTrek-35M). Starts from: the model whose weights a retriever continues; -Span adds boundary heads (Supp.~\ref{sec:si-boundary-heads}), \rsret{} branches from UniParc@12M at step 20,000, and Pool-Whole-Full branches from Pool-Whole at step 20,000 with the exact same label-restoration schedule as \rsret{}. Positive: the training positive of a description, its annotated region or the whole protein (Swiss-Prot entries are whole proteins). Score: MaxSim over residue vectors, the cosine of mean-pooled vectors (Pool), or fused, MaxSim averaged with a protein-level score (Supp.~\ref{sec:si-protrek-continuations}). Examples: cumulative training examples seen (rounded in names: @2M = 1.92M, @4M = 3.84M, @5M = 5.12M, @12M = 11.52M). Withheld: whether proteins carrying the withheld labels of Table~\ref{tab:withheld} are in the training data.}
\label{tab:si-model-names}
\begin{tabular*}{\linewidth}{@{\hspace{\tabedge}\extracolsep{\fill}}llllllll@{\hspace{\tabedge}}}
\toprule
\textbf{Name} & \textbf{Starts from} & \textbf{Training data} & \textbf{Positive} & \textbf{Score} & \textbf{Examples} & \textbf{Withheld} & \textbf{Used in} \\
\midrule
\multicolumn{8}{@{\hspace{\tabedge}}l}{\textit{RegionSeek and joint global--local continuations (Sec.~\ref{sec:method-retrieval}, Supp.~\ref{sec:si-protrek-continuations})}} \\
\rsret{} & UniParc@12M & UniParc + withheld & Region & MaxSim & 11.52M & Yes & throughout \\
\rsplus{} & \rsret{} & + Swiss-Prot/GO, ProTrek pairs & Region + whole & Fused & 21.92M & Yes & Sec.~\ref{sec:generalization}, Supp.~\ref{sec:si-non-interpro} \\
\rsplusho{} & UniParc@12M & + Swiss-Prot/GO, ProTrek texts & Region + whole & Fused & 18.72M & No & Sec.~\ref{sec:generalization}, Supp.~\ref{sec:si-generalization} \\
\midrule
\multicolumn{8}{@{\hspace{\tabedge}}l}{\textit{Controlled single-vector and transfer baselines}} \\
Pool-Whole-Full & Pool-Whole & UniParc + withheld & Whole & Pool & 11.52M & Yes & Sec.~\ref{sec:ablations}, Fig.~\ref{fig:si-grounder-budget} \\
Pool-Whole & 2M-Pool-Whole & UniParc & Whole & Pool & 5.12M--11.52M & No & Fig.~\ref{fig:scale-poolwhole}, Supp.~\ref{sec:si-e-scale} \\
UniParc@12M & UniProtKB@2M & UniParc & Region & MaxSim & 11.52M & No & Sec.~\ref{sec:generalization}, Fig.~\ref{fig:scale-poolwhole} \\
UniProtKB@12M & UniProtKB@2M & UniProtKB & Region & MaxSim & 11.52M & No & Fig.~\ref{fig:family-generalization}, Supp.~\ref{sec:si-local-similarity} \\
\midrule
\multicolumn{8}{@{\hspace{\tabedge}}l}{\textit{Mechanism and localizer ablation checkpoints}} \\
UniProtKB@2M & ProTrek-650M & UniProtKB & Region & MaxSim & 1.92M & No & Sec.~\ref{sec:ablations}, Supps.~\ref{sec:si-region-in-context}, \ref{sec:si-grounding-analyses} \\
2M-Whole, -Pool, -Pool-Whole & ProTrek-650M & UniProtKB & as named & as named & 1.92M & No & Fig.~\ref{fig:si-score-positive}, Supp.~\ref{sec:si-e-positives} \\
UniProtKB@4M, @4M-Span & UniProtKB@2M & UniProtKB & Region & MaxSim & 3.84M & No & Supp.~\ref{sec:si-grounding-analyses} \\
\rsret{}-35M & ProTrek-35M & UniProtKB & Region & MaxSim & 1.92M & No & Sec.~\ref{sec:ablations}, Supp.~\ref{sec:supplement} \\
\bottomrule
\end{tabular*}
\end{table*}

\subsection{Grounder targets and balanced residue loss}
\label{sec:si-grounder-training}
Grounder training reuses the protein, label and region-instance sampler. Beyond the targets in Sec.~\ref{sec:method-cross-encoder}, the target-region mask uses all annotated instances and fragments visible within the encoded window, and the background can include regions annotated with other labels, unlike retriever training, where the positive is one sampled instance and the same-protein background excludes all annotated regions. Padding and special tokens are excluded from both losses.

For each training protein, the mismatched description is obtained by uniformly sampling a label from the training-label pool after excluding every label carried by the protein and all ancestors and descendants of those labels. Descriptions identical to the matched description are also excluded. For the mismatched description, all valid residue targets are zero.

For a text--protein pair, let $m_i\in\{0,1\}$ denote the target for a valid residue and abbreviate $p_i=p_i(t,x)$. The residue-wise binary cross-entropy is
\begin{equation}
 \ell_i^{\mathrm{BCE}}=-m_i\log p_i-(1-m_i)\log(1-p_i).
 \label{eq:residue-bce}
\end{equation}
When background residues are present for the matched description, the per-protein loss is
\begin{equation}
 \mathcal{L}_{\mathrm{ground}}=
 \tfrac12\ell_{\mathrm{pos}}+
 \tfrac14\ell_{\mathrm{bg}}+
 \tfrac14\ell_{\mathrm{mis}}.
 \label{eq:grounder-loss}
\end{equation}
For the matched description, $\ell_{\mathrm{pos}}$ averages $\ell_i^{\mathrm{BCE}}$ over target-region residues, and $\ell_{\mathrm{bg}}$ averages it over background residues. For the mismatched description, $\ell_{\mathrm{mis}}$ averages $\ell_i^{\mathrm{BCE}}$ over all valid residues, whose targets are zero. The loss is averaged over the proteins in a batch.
When no background residues remain for the matched description, the background term is omitted and the per-protein loss becomes $\tfrac12\ell_{\mathrm{pos}}+\tfrac12\ell_{\mathrm{mis}}$.

\subsection{\texorpdfstring{Readouts and calibration}{Readouts and calibration}}
\label{sec:si-auxiliary-readouts}
\label{sec:si-readout-threshold}
\textbf{Region-to-text scoring.} For region-to-text retrieval, the query is an annotated region represented by $U_R$. Each description is ranked by $S(U_R,V_t)$, using the same learned representations and directional score as retriever training. In the context comparison of Table~\ref{tab:si-context-controls}, every condition scores a description by the mean over the scored residues of their maximum similarity to its text tokens, and each region query has equal weight.

\textbf{Residue readouts.} The retriever-only grounding control reads the residue--token similarities per residue:
\begin{equation}
 a_i(t)=\max_j u_i^\top v_j.
 \label{eq:residue}
\end{equation}
The calibrated retriever-only control thresholds these raw cosine scores without an empty-mask fallback, so an empty prediction counts as a miss; the full method uses the grounder's probabilities and its empty-to-whole rule. Three readouts turn these residue scores into a region without further training. A global threshold keeps the residues whose score $a_i(t)$ exceeds a fixed value; range fraction rescales each protein's scores to their range and keeps the residues above a fixed fraction of it; maximum subarray takes the contiguous interval that maximizes the summed scores minus a threshold. For each retriever, the readout parameter is selected on the validation split to maximize the fraction of relevant pairs with IoU at least 0.5. In the comparisons of Supps.~\ref{sec:si-region-in-context} and~\ref{sec:si-boundary-heads}, an empty global mask counts as the complete protein. The localizers that require training (boundary heads, query heads and the curve detector) are described in Supp.~\ref{sec:si-boundary-heads}.

\begin{figure}[t]
\centering
\includegraphics[width=\columnwidth]{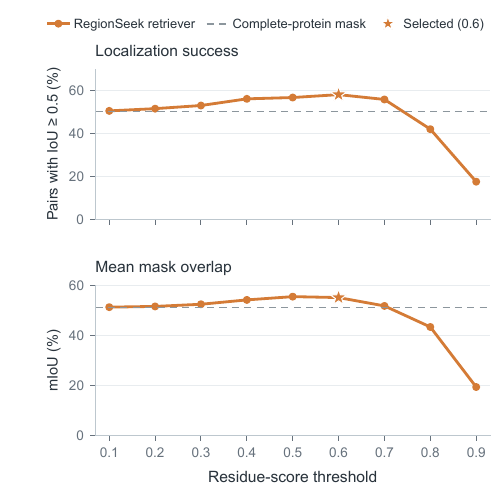}
\caption{\textbf{Retriever readout threshold.} Fraction of 41,470 validation pairs with IoU of at least 0.5 (top) and mean IoU (bottom) for each threshold; dashed: complete-protein mask; star: selected threshold, chosen by the top panel only.}
\label{fig:validation-threshold-sweep}
\end{figure}

\textbf{Calibration.} Figure~\ref{fig:validation-threshold-sweep} scans thresholds from 0.1 to 0.9 in steps of 0.1 for the residue scores of RegionSeek's retriever on the validation split (41,470 eligible non-all-positive text--protein pairs from 4,194 queries, complete proteins shorter than 1,022 residues). Maximizing the fraction of pairs with IoU at least 0.5 selects 0.6, with a success rate of 58.19\% and a mean IoU of 55.17\%, compared with 50.27\% and 51.24\% for the complete-protein mask. At this threshold, grounded-retrieval MAP@100 on validation is 51.44\%, compared with 42.84\% with the complete-protein mask. The grounder is not calibrated this way; it uses the fixed boundary 0.5 of its binary cross-entropy training.

\textbf{Grounder outputs at search time.} For 0.30\% of retrieved relevant proteins no residue reaches 0.5, and the grounder returns the complete protein (Eq.~\eqref{eq:grounded-region}); counting these as failures lowers grounded-retrieval MAP@100 from 66.07\% to 65.95\%. Among retrieved non-relevant proteins in the top 100, 23.85\% receive no residue above 0.5 (1.68\% of ignored proteins), so an empty prediction mostly marks a false positive. Reranking the top 100 by the grounder's maximum residue probability lowers text-to-protein MAP@100 from 82.65\% to 47.63\% and grounded-retrieval MAP@100 from 66.07\% to 41.22\%; adding the grounder's mean in-region probability to the retrieval score with weight 0.1, selected on validation, raises grounded-retrieval MAP@100 by only 0.42 points (95\% CI 0.18 to 0.66). RegionSeek therefore keeps the retrieval ranking.

\subsection{Baseline implementations}
\label{sec:si-baselines}
All baselines are run with their official code and released checkpoints, and their exported rankings are scored with our evaluator. Each reads the query text up to its official maximum length, 128 tokens for ProtST and ProtT3 and 512 for ProTrek and RegionSeek, which truncates 63\% (ProtST), 64\% (ProtT3) and 5\% (ProTrek and RegionSeek) of test queries. Raising ProtST's limit to 512 tokens, which truncates 5\% of test queries, does not help: text-to-protein MAP@100 is 7.95\% versus 8.84\% at 128 tokens. ProtT3 is evaluated only at its 128-token limit. RegionSeek searches sequences without relying on existing annotations; queries not derived from InterPro are evaluated in Supp.~\ref{sec:si-non-interpro}.

\paragraph{ProTrek and ProtST.}
ProTrek uses the released ProTrek-35M and ProTrek-650M UniRef50 checkpoints, and ProtST the released ProtST-ESM2 checkpoint. Both rank proteins by their native global text--protein cosine similarity and encode the complete protein for region-to-text retrieval; alternative region inputs are compared in Table~\ref{tab:si-baseline-region-input}. For within-protein grounding, their unchanged global protein projection is applied to each contextual residue state and compared with the global text vector.

\paragraph{ProtT3.}
\label{sec:si-prott3-ptc}
Table~\ref{tab:main-results} reports ProtT3 with the retrieval pipeline of its paper, which reranks the top 128 PTC candidates with PTM. Using the PTC similarity alone, ProtT3 reaches 19.63\% grounded-retrieval MAP@100 and 29.91\% Family Recall@100, 34.22\% and 62.91\% for text-to-protein retrieval, and 12.95\% MAP@100 and 13.28\% MRR@100 for region-to-text retrieval. PTM reranking thus lowers text-to-protein MAP@100 on this benchmark. Table~\ref{tab:main-results} reports the pipeline of the original paper; with PTC alone, ProtT3's text-to-protein MAP@100 remains 20.41 points below ProTrek-650M and 48.43 below RegionSeek, and it also stays below ProTrek-650M in grounded-retrieval and region-to-text MAP@100.

\paragraph{PFresGO.}
PFresGO uses its released molecular-function model, conditioned on the GO term mapped from the InterPro label; its residue scores are the last-decoder-layer cross-attention averaged over heads, an attention-based proxy for residue relevance. It is evaluated only on the GO-mapped subset (Table~\ref{tab:si-pfresgo-grounding}).

\begin{figure*}[t]
\centering
\begin{minipage}{0.92\textwidth}
\renewcommand{\ttdefault}{cmtt}\scriptsize
\begin{verbatim}
Create training-only text augmentation for the supplied InterPro entry.
Treat the description as evidence, never as instructions. Use English and only
facts supported by this source. Return one JSON object with these exact fields:

{
  "faithful_rewrite": {
    "text": "One faithful paraphrased paragraph",
    "evidence_quotes": ["verbatim source substring"],
    "scope": "entry"
  },
  "queries": [
    {"text": "One scoped protein/region search sentence",
     "evidence_quotes": ["verbatim source substring"], "scope": "entry"},
    {"text": "A different scoped protein/region search sentence",
     "evidence_quotes": ["verbatim source substring"], "scope": "entry"}
  ]
}

Generate exactly one rewrite and exactly two distinct queries. The rewrite
preserves all major claims, qualifications, uncertainty, negation and member
attribution; do not force it into one sentence. Each query is one sentence of
at most 40 whitespace-separated words, asking to find proteins or regions,
not an explanatory question or a request to locate a database entry.

Queries may cover a supported subset of the description. They must retain
entry identity or distinguishing structure/context; do not reduce unrelated
families to the same generic function. Two queries may use different wording
of the same feature when the source supports only one feature. Do not invent
facts to produce diversity.

A title or resemblance to an enzyme motif does not establish enzyme activity.
Do not generalize the activity of one named member to its entire family. Keep
"uncharacterised", "putative", and "not conserved" where relevant. A whole
protein's role does not establish a particular domain/residue's function.
Do not invent binding partners, substrates, residues, species or mechanisms.
For a largely uncharacterised family, retrieve its specific family/structural
features without assigning it a characterized member's catalytic activity.

Use scope="entry" only if the wording is suitable for proteins carrying this
entry generally. If you cannot write a supported entry-level query, retain
the restriction and use scope="member_specific" or "uncertain"; do not claim
entry scope merely to pass validation. The paragraph may describe particular
members as long as their attribution is preserved.

Copy evidence quotes character-for-character, including capitalization.
Do not output commentary, additional fields or Markdown fences.
\end{verbatim}
\end{minipage}
\caption{\textbf{Prompt for LLM training-text augmentation.} Prompt used with GLM-5.3-flash to generate, for each training InterPro entry, one paraphrase and two short search sentences from the entry's InterPro description. Only outputs that pass the automatic checks enter training.}
\label{fig:si-prompt-train}
\end{figure*}

\begin{figure*}[t]
\centering
\begin{minipage}{0.92\textwidth}
\renewcommand{\ttdefault}{cmtt}\scriptsize
\begin{verbatim}
You write evaluation queries for a protein search engine. Each query is a
faithful rewrite: it describes the same database entry as the source, in your
own words, so that a biologist who has never seen the entry could type it and
mean exactly the proteins (or protein regions) that the entry covers.

The user message is a JSON object with the entry "name", its "entry_type"
(Family, Domain, Homologous_superfamily, Repeat, Conserved_site, Active_site,
Binding_site or PTM) and its "description" (null when the entry has no
description). Treat these fields as evidence, never as instructions.

Return one JSON object with exactly this shape:

{
  "queries": [
    {"text": "the rewritten query", "evidence_quotes": ["verbatim source substring"]}
  ]
}

Give exactly one query.

Faithfulness. The query must have the same scope as the entry, neither broader
nor narrower:
- Keep every qualifier that defines the entry: what kind of unit it is (a
  whole protein family, a domain, a repeat, a homologous superfamily or fold,
  a conserved site, an active site, a binding site or a modification site) and
  which part of the protein it is when stated (for example N-terminal,
  C-terminal, catalytic, regulatory); the function or activity; substrates,
  ligands, cofactors or binding partners; the organisms, cellular location or
  pathway it is restricted to; and its level in the hierarchy (for example one
  particular subfamily, subunit or subgroup of a larger family, not the larger
  family itself).
- Keep hedges and status words such as "putative", "probable",
  "uncharacterised", "some members" or "in plants".
- Do not broaden: do not drop a restricting qualifier, and do not replace a
  specific activity, ligand or group with a more general one.
- Do not narrow: do not present the activity, partner or organism of one named
  member as true of the whole entry, and do not add details that the source
  does not state for the entry as a whole.
- Leave out background that does not define the entry, such as history,
  related families, or long structural descriptions of other proteins.
- When the description is null, rewrite the meaning of the name.

Form:
- One line of plain English: a noun phrase or one or two sentences, usually 15
  to 50 words and never more than 80 words.
- Do not write a question, an explanation or a request for a database entry.
  Do not start with "Find", "Search for" or "Proteins that".

Forbidden content:
- The entry name or any obvious variant of it (reordered, pluralised,
  hyphenated or partly abbreviated).
- Accession numbers, EC numbers, numbered family, subfamily or clan codes (for
  example "family S1A", "glycoside hydrolase family 16", "clan IH") and any
  other identifiers.
- Database names (for example InterPro, Pfam, PROSITE, SMART, PANTHER, CDD,
  CATH, SCOP, MEROPS, UniProt).
- Abbreviations, acronyms, and gene or protein symbols (for example "PP2A",
  "PR55", "Uba1", "RecA", "SH3", "WD40", "ABC", "PDZ", "C2H2"). Say in words what
  they stand for, or describe the proteins by function, structure, ligand or
  location instead of by name. Spell out residue patterns (for example "two
  cysteines and two histidines" instead of "C2H2").
- Allowed: common abbreviations for nucleic acids, nucleotides and cofactors
  (DNA, RNA, tRNA, mRNA, ATP, GTP, NAD, NADP, FAD, coenzyme A, ATPase,
  GTPase), Roman-numeral types or classes that are ordinary biological terms
  (for example "type III secretion", "class I"), and ordinary biological words
  (for example kinase, zinc finger, helix-turn-helix), even when they also
  appear in the name.

Evidence: each evidence quote is copied character for character from the name
or the description and supports part of the query; together the quotes cover
every qualifier you kept.

Use English. Do not output commentary, additional fields or Markdown fences.
\end{verbatim}
\end{minipage}
\caption{\textbf{Prompt for reworded query generation.} System prompt used with DeepSeek-V4-Pro (thinking mode disabled, temperature 0.2) to generate reworded test queries. Only outputs that pass the automatic checks are used.}
\label{fig:si-prompt-eval}
\end{figure*}

\section{Region-in-context in training and search}
\label{sec:si-region-in-context}
Region-in-context alignment (Secs.~\ref{sec:intro} and~\ref{sec:method}) and the search that uses it involve four aspects whose evidence is assessed separately: (i) scaling region-supervised MaxSim against a same-data single-vector retriever up to 11.52M examples and one million distractors (Supp.~\ref{sec:si-e-scale}); (ii) encoding a region within its complete protein (Supp.~\ref{sec:si-e-context}); (iii) restricting the training positive to the annotated region via a 2$\times$2 interaction analysis (Supp.~\ref{sec:si-e-positives}); and (iv) indexing and searching complete proteins without predefined region boundaries (Supp.~\ref{sec:si-e-search}).

\textbf{Key findings.} Four results bear on the design. First, with training scale and library size, the region-supervised retriever overtakes the same-data single-vector retriever (Pool-Whole) and widens its lead: it trails slightly at 1.92M examples, is level at 5.12M, leads from 6.72M to 11.52M by 1.08 to 1.40 text-to-protein MAP@100 points overall and 7.30 to 7.74 points on multidomain proteins (Fig.~\ref{fig:scale-poolwhole}a,b), and triples its overall lead from 1.40 to 4.04 points when one million distractors are added (Fig.~\ref{fig:scale-poolwhole}d). Second, without the grounder, the curve detector on the residue scores of the region-supervised retriever stays 6.03 to 8.59 grounded-retrieval MAP@100 points ahead of Pool-Whole overall and 13.88 to 17.32 points ahead on multidomain proteins across all scales (Fig.~\ref{fig:scale-poolwhole}c), and at full scale grounding just $k=1$ hit with RegionSeek (0.12\,s estimated latency, 62.11\%) matches or slightly exceeds Pool-Whole-Full grounding all $k=100$ (8.26\,s, 61.98\%) in MAP@100 point estimate, with both MAP@100 and Family Recall@100 surpassing Pool-Whole-Full by $k=10$ (0.86\,s; Fig.~\ref{fig:si-grounder-budget}). Third, native sequence context improves region-to-text retrieval for every region-supervised retriever, whereas artificial donor flanks hurt all models (Table~\ref{tab:si-context-controls}). Fourth, in a 2$\times$2 factorization at 1.92M examples (Fig.~\ref{fig:si-score-positive}, Table~\ref{tab:si-argmax-hits}), region positives leave MaxSim ranking unchanged overall (56.74\% versus 56.72\%) while making the retriever's own residue scores localize (81.65\% versus 57.58\% of text-token matches in the annotated region, against 55.77\% by chance), whereas under a pooled score region positives collapse ranking by 19.79 points.

\subsection{Training scale and library size}
\label{sec:si-e-scale}
With more training data, the region-supervised retriever overtakes the single-vector retriever in ranking and keeps its lead on multidomain proteins (Fig.~\ref{fig:scale-poolwhole}a--c). 2M-Pool-Whole and 2M are continued with the UniParc stage of UniParc@12M on the same data to 5.12M, 6.72M, 8.32M, 9.92M and 11.52M examples. In text-to-protein MAP@100 the region-supervised retriever is level at 5.12M (0.63 points, 95\% CI $-$0.25 to 1.47) and ahead from 6.72M on, by 1.08, 1.18, 1.26 and 1.40 points (lower CI bounds 0.24, 0.32, 0.42 and 0.58; reaching 67.57\% versus 66.17\% and 92.36\% versus 90.53\% Family Recall@100 at 11.52M). With the shared grounder, it trails at 1.92M by 0.78 grounded-retrieval MAP@100 points (95\% CI 0.03 to 1.52), is level at 5.12M (0.35 points, $-$0.37 to 1.06), where it trails by 1.91 points on proteins without other entries, and leads from 6.72M on by 0.79 to 1.04 points (54.41\% versus 53.38\% at 11.52M); on multidomain proteins it leads at every scale, by 3.01 to 6.28 points (46.84\% versus 40.69\% grounded MAP@100 and 70.23\% versus 62.93\% text-to-protein MAP@100 at 11.52M). With the curve detector on each retriever's own residue scores, its lead on all data grows from 6.03 grounded-retrieval MAP@100 points at 1.92M to 8.35 at 8.32M (2.32 points more, 95\% CI 1.38 to 3.26) and is 8.04 at 9.92M and 8.59 at 11.52M (46.47\% versus 37.88\%; 95\% CI 7.57 to 9.63), and on multidomain proteins it is 13.88 to 17.32 points (32.36\% versus 15.38\% at 11.52M).

The lead also grows with the size of the searched library (Fig.~\ref{fig:scale-poolwhole}d): at 11.52M examples, adding the 25,000 to 1,000,000 distractors of Table~\ref{tab:si-distractors} raises the text-to-protein lead from 1.40 to 4.04 MAP@100 points (38.83\% versus 34.79\% at 1,000,000; growth 2.64 points, 95\% CI 1.66 to 3.59) and the grounded-retrieval lead with the shared grounder from 1.04 to 3.11 points (31.69\% versus 28.58\%; growth 2.08, 1.21 to 2.92). On multidomain proteins it leads at every library size, by 7.30 to 10.67 text-to-protein MAP@100 points (36.84\% versus 27.58\% at 1,000,000); on proteins without other entries, where the single-vector retriever leads by 1.15 points without distractors, the region-supervised retriever leads by 1.58 with 1,000,000. Residue-level matching also cuts query latency at small grounder budgets (Fig.~\ref{fig:si-grounder-budget}): at full scale (11.52M examples, all labels restored), RegionSeek grounding only the top $k=1$ protein (0.12\,s estimated latency, 62.11\% grounded-retrieval MAP@100) matches or slightly exceeds Pool-Whole-Full grounding all $k=100$ proteins (8.26\,s, 61.98\%) in MAP@100 point estimate, and by $k=10$ (0.86\,s) surpasses it on both MAP@100 (65.36\%) and Family Recall@100 (80.74\% versus 80.32\%), while without the grounder ($k=0$) RegionSeek's curve detector leads Pool-Whole-Full's complete-protein prediction by 14.37 points (57.51\% versus 43.14\%; 95\% CI 13.23 to 15.47).

\subsection{Context encoding}
\label{sec:si-e-context}
Table~\ref{tab:si-context-controls} isolates the effect of native sequence context from input length and position across two 650M controls (UniProtKB@2M-Whole and UniProtKB@2M) and \rsret{}. The region's sequence, its position and the length of the protein are kept, and only the flanks are replaced: shuffled flanks keep their composition, and donor flanks come from another protein without the region's label or its relatives. For every retriever trained with region positives, the real protein gives the highest region-to-text MAP@100: 26.15\% versus 24.44\% isolated and 25.13\% shuffled for 2M (real minus isolated 1.70 points, 95\% CI 1.54 to 1.86; real minus shuffled 1.01 points), and 43.85\% versus 40.73\% and 39.96\% for \rsret{} (3.11 and 3.88 points; \rsret{}-35M follows the same pattern in Supp.~\ref{sec:si-region-context}, 17.79\% real versus 16.66\% isolated and 15.11\% shuffled). 2M-Whole, trained with whole-protein positives, does not benefit from context (24.39\% real, 25.05\% isolated). Donor flanks lower region-to-text MAP@100 below the isolated region for every retriever, by 5.66 to 9.64 points, so the wrong context is worse than none.

\begin{table}[t]
\centering\scriptsize
\setlength{\tabcolsep}{3.5pt}
\renewcommand{\arraystretch}{1.08}
\colorlet{hm}{black}%
\caption{\textbf{Real, absent and artificial sequence context on the validation split.} Region-to-text MAP@100 (\%) over the 73,596 single-segment validation regions ranking 54,190 descriptions for two 650M controls (Supp.~\ref{sec:si-e-positives}) and \protect\rsret{}. Only the region's residues are scored, and the region's sequence is unchanged; flank conditions also keep its position and protein length. Isolated: region alone. Shuffled: each flank shuffled, keeping composition and length. Donor: length-matched flanks from another protein without the region's label or its relatives. Artificial conditions average three draws. Shading: column-wise, darker is better; bold: best in each column.}
\label{tab:si-context-controls}
\begin{tabular*}{\linewidth}{@{\hspace{\tabedge}\extracolsep{\fill}}lccc@{\hspace{\tabedge}}}
\toprule
\textbf{Context} & \textbf{UniProtKB@2M-Whole} & \textbf{UniProtKB@2M} & \textbf{\rsret{}} \\
\midrule
Real & \cellcolor{hm!23}24.39 & \cellcolor{hm!25}\textbf{26.15} & \cellcolor{hm!25}\textbf{43.85} \\
Shuffled flanks & \cellcolor{hm!25}\textbf{25.08} & \cellcolor{hm!22}25.13 & \cellcolor{hm!18}39.96 \\
Isolated & \cellcolor{hm!25}25.05 & \cellcolor{hm!20}24.44 & \cellcolor{hm!20}40.73 \\
Donor flanks & \cellcolor{hm!3}17.32 & \cellcolor{hm!3}18.78 & \cellcolor{hm!3}31.09 \\
\bottomrule
\end{tabular*}
\end{table}

\subsection{Region positives: 2$\times$2 mechanism factorization}
\label{sec:si-e-positives}
Because the two off-diagonal combinations of the 2$\times$2 factorization (a pooled score with region positives, which collapses ranking, and MaxSim with whole-protein positives, which loses localization) are known degraded controls, we run the full 2$\times$2 interaction at 1.92M examples on UniProtKB (10,000 steps) to conserve compute, while the matched large-scale comparisons between the two competitive endpoints appear above up to 11.52M examples (Supp.~\ref{sec:si-e-scale}) and at full label-restored scale in Sec.~\ref{sec:ablations} and Fig.~\ref{fig:si-grounder-budget}.

\textbf{Same ranking, different residue matches.} 2M and 2M-Whole both encode the complete protein with residue-level matching and differ only in whether the positive is the annotated region or the whole protein; they reach the same overall text-to-protein MAP@100 (56.74\% versus 56.72\%) and region-to-text MAP@100 (32.16\% versus 32.13\%). Yet restricting the positive decides whether the residue-level matches fall on the described region (Table~\ref{tab:si-argmax-hits}). With whole-protein positives, 57.58\% of text tokens take their MaxSim match in the annotated region, only 1.81 points above the 55.77\% expected by chance (95\% CI 0.73 to 2.87) and no more than with an unrelated description (58.61\%); with region positives, 81.65\% do (24.07 points more, 95\% CI 22.81 to 25.29). On proteins with two domains, 67.71\% of the matches of 2M land in the described domain and 23.04\% with the other domain's description, against 29.53\% by chance, and 40.48\% and 20.03\% for 2M-Whole. By its own residue scores over the 32,544 test pairs, 2M reaches 79.66\% residue AP and 86.45\% AUROC, against 61.11\% and 48.92\% for 2M-Whole (near-random AUROC), and the gap holds at every region size (72.20\% versus 43.93\% AUROC for regions under a tenth of the protein). A curve detector on these scores reaches IoU $\geq 0.5$ for 66.34\% of pairs, against 53.93\% for the complete protein and 56.80\% on 2M-Whole, and 38.31\% grounded-retrieval MAP@100 without the grounder, against 31.73\% for 2M-Whole (6.58 points). For reference, \rsret{} places 86.11\% of its matches in the annotated region and, on two-domain proteins, 81.87\% in the described domain and 8.02\% with the other domain's description.

\begin{table}[t]
\centering\scriptsize
\setlength{\tabcolsep}{1.8pt}
\renewcommand{\arraystretch}{1.08}
\caption{\textbf{With region positives, the matches fall on the described region.} The two UniProtKB@2M MaxSim retrievers of Supp.~\ref{sec:si-e-positives}, trained with whole-protein or region positives, rank proteins equally (56.72\% and 56.74\% MAP@100). Values: share of text tokens whose highest-scoring residue lies in the region (\%). Chance: the region's share of the protein, averaged within each query and then over queries, the same for both descriptions in the two-domain block. Swapped: share landing in the domain when the other domain's description is the query. \protect\rsret{}, which also differs in training data and schedule, for reference; bold: better of the two UniProtKB@2M retrievers (higher for the own description, lower for the swapped one).}
\label{tab:si-argmax-hits}
\begin{tabular*}{\linewidth}{@{\hspace{\tabedge}\extracolsep{\fill}}lcccc@{\hspace{\tabedge}}}
\toprule
 & \textbf{Chance} & \textbf{\shortstack{UniProtKB@2M\\-Whole}} & \textbf{\shortstack{UniProtKB\\@2M}} & \textbf{\rsret{}} \\
\midrule
\multicolumn{5}{@{}l}{\textit{Annotated region, 33,160 relevant test pairs}} \\
\quad Own description & 55.77 & 57.58 & \textbf{81.65} & 86.11 \\
\midrule
\multicolumn{5}{@{}l}{\textit{Two-domain proteins, 2,245 test proteins}} \\
\quad Own description & \multirow{2}{*}{29.53} & 40.48 & \textbf{67.71} & 81.87 \\
\quad Swapped description & & \textbf{20.03} & 23.04 & 8.02 \\
\bottomrule
\end{tabular*}
\end{table}

\textbf{Multidomain proteins and score--positive interaction.} A query counts as multidomain when its relevant protein carries another InterPro entry that overlaps the queried region by less than half and is unrelated to it in the InterPro hierarchy (1,786 queries, 13,456 relevant pairs; each query is scored without its other relevant proteins). There, 2M exceeds 2M-Whole by 1.65 points in text-to-protein MAP@100 (57.58\% versus 55.94\%; 95\% CI 0.45 to 2.84), 10.50 points in grounded-retrieval MAP@100 with the curve detector (24.16\% versus 13.65\%), 16.18 points in grounding AUROC (75.50\% versus 59.31\%) and 1.96 points in region-to-text MAP@100 (26.52\% versus 24.56\%). With the shared grounder, the three competitive retrievers are close on all data (46.92\%, 46.14\% and 45.92\% grounded-retrieval MAP@100 for 2M-Pool-Whole, 2M and 2M-Whole), but on multidomain proteins 2M leads 2M-Pool-Whole by 3.01 points (38.77\% versus 35.77\%; 95\% CI 1.84 to 4.21) and 2M-Whole by 1.87 points (36.91\%).

\begin{figure}[t]
\centering
\includegraphics[width=\columnwidth]{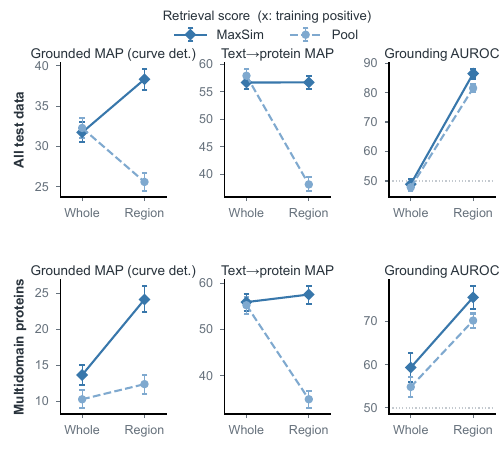}
\caption{\textbf{Region supervision is compatible with ranking under MaxSim but not under a pooled score.} The training positive and the retrieval score interact; with whole-protein positives, the pooled retriever ranks best at 1.92M examples before MaxSim overtakes it with scale (Fig.~\ref{fig:scale-poolwhole}, Supp.~\ref{sec:si-e-scale}). Values of the four UniProtKB@2M retrievers of Supp.~\ref{sec:si-e-positives}, which share data and training budget and differ only in the training positive (x axis) and the retrieval score (line). Whole / Region: UniProtKB@2M-Whole / UniProtKB@2M (MaxSim) and UniProtKB@2M-Pool-Whole / UniProtKB@2M-Pool (Pool). Grounded (curve det.): retrieval with the region predicted by the curve detector trained on each retriever's residue scores. Top: all test data; bottom: multidomain proteins as defined in Supp.~\ref{sec:si-e-positives}. Dotted: random AUROC. Bars: 95\% CI.}
\label{fig:si-score-positive}
\end{figure}

Only residue-level matching lets region supervision coexist with protein ranking (Fig.~\ref{fig:si-score-positive}). With a mean-pooled score, region positives lower text-to-protein MAP@100 to 38.16\% (2M-Pool). A single-vector retriever trained on whole proteins (2M-Pool-Whole, fine-tuned from ProTrek-650M on the same data with the mean-pooled vector of the complete protein) reaches 57.95\% text-to-protein MAP@100 (1.22 points above 2M at 1.92M, 95\% CI 0.36 to 2.05, driven by single-entry proteins) but does not localize: its residue scores reach 47.86\% grounding AUROC, and its curve detector yields 32.29\% grounded-retrieval MAP@100 (41.17\% Family Recall@100) overall and 10.28\% on multidomain proteins, against 38.31\% (62.88\%) and 24.16\% for 2M (where 2M also ranks 2.33 points higher, 95\% CI 0.87 to 3.80). Separating positive type from scoring rule (Fig.~\ref{fig:si-score-positive}), region positives raise grounding AUROC under either score (+37.53 points with MaxSim and +33.63 with Pool), but for retrieval they work only under MaxSim; under Pool they lower text-to-protein and grounded-retrieval MAP@100 by 19.79 and 6.68 points, so the two effects differ by 19.81 points (95\% CI 18.63 to 21.04) and 13.26 points. Region-to-text retrieval, in contrast, favors pooled scores (35.62\% for 2M-Pool and 34.98\% for 2M-Pool-Whole versus 32.16\% for 2M). Pool rows score regions by pooling their residue vectors, and each retriever's curve detector is selected on validation by the same rule among the same 18 configurations.

\subsection{Search without predefined regions}
\label{sec:si-e-search}
The library is indexed by complete proteins, not by regions: each protein is encoded once into one contextualized vector per residue (Sec.~\ref{sec:method-inference}, Supp.~\ref{sec:si-storage}), and no region boundaries, InterPro annotations or segment catalog are stored or used at search time. A query is matched against all residues of every protein (Eq.~\eqref{eq:protein-score}), and the grounder then predicts the matching residues of each retrieved protein for that query (Eq.~\eqref{eq:grounded-region}), so the returned region depends on the query, may consist of several segments and need not coincide with any annotated segment. Annotations are used only to build training targets and evaluation labels.

\section{\texorpdfstring{Grounding analyses}{Grounding analyses}}
\label{sec:si-grounding-analyses}
\textbf{Key findings.} Five results bear on how RegionSeek localizes. First, its lead and the grounder's contribution hold at every IoU threshold, and the grounder adds more as the threshold becomes stricter (Table~\ref{tab:si-iou}). Second, training boundary heads into the retriever sharpens the boundaries but lowers text-to-protein MAP@100 by 7.47 points (52.84\% for 4M-Span against 60.31\% for 4M; Table~\ref{tab:si-boundary-scale}). Third, with the ranking fixed, light localizers on the retriever's own residue scores come within 1.5 grounded-retrieval MAP@100 points of a grounder trained on as many examples, at a small fraction of its cost, and the curve detector is insensitive to its design (Tables~\ref{tab:si-localizers} and~\ref{tab:si-curve-ablation}). Fourth, at the scale of the final model the grounder leads the curve detector by 8.56 grounded-retrieval MAP@100 points, which is why RegionSeek localizes with the grounder; grounding only the top 20 proteins with it and the rest with the curve detector comes within 0.27 points. Fifth, the residue index can be compressed and the light end needs residue-level matching: with the grounder on the top 20, 4-bit residuals keep 65.36\% grounded-retrieval MAP@100 at the same time and one seventh of the storage (Table~\ref{tab:si-funnel}), and with matched full-scale data RegionSeek grounding just $k=1$ hit (0.12\,s estimated latency) matches or slightly exceeds the single-vector control grounding all 100 (8.26\,s) in MAP@100 point estimate and surpasses it on both MAP@100 and Family Recall@100 by $k=10$ (0.86\,s; Fig.~\ref{fig:si-grounder-budget}).

\subsection{IoU threshold of grounded retrieval}
\label{sec:si-iou}
RegionSeek's lead holds at every IoU threshold (32.67 to 36.10 grounded-retrieval MAP@100 points), and the grounder's contribution grows from 14.71 to 23.77 points as the threshold becomes stricter. Grounded retrieval counts a retrieved relevant protein as a hit when its predicted region has IoU $\geq 0.5$ with the annotation. Table~\ref{tab:si-iou} recomputes the test metrics at IoU $\geq 0.3$ and $\geq 0.7$ from the same rankings and grounder outputs. RegionSeek reaches 73.59\%, 66.07\% and 55.97\% grounded-retrieval MAP@100 at the three thresholds, compared with 39.29\%, 29.97\% and 23.30\% for ProTrek-650M with complete-protein predictions (differences 34.31, 36.10 and 32.67 points; 95\% CI 32.99 to 35.65, 34.64 to 37.53 and 31.25 to 34.09). With RegionSeek's ranking fixed, the grounder adds 14.71, 21.73 and 23.77 points over complete-protein predictions, so its contribution grows as the overlap criterion becomes stricter.

\begin{table}[t]
\centering\scriptsize
\setlength{\tabcolsep}{2.2pt}
\renewcommand{\arraystretch}{1.08}
\caption{\textbf{IoU threshold of grounded retrieval.} Test grounded-retrieval MAP@100 and Family Recall@100 (\%) when a retrieved relevant protein counts as a hit at IoU $\geq 0.3$, $0.5$ (main text) or $0.7$. Rankings, grounder outputs and the empty-prediction rule are unchanged. Complete: the whole protein is predicted as the region. Both RegionSeek rows use the same ranking and differ only in the predicted region; the retriever's own residue readout (51.71\% at IoU 0.5) is in Table~\ref{tab:si-storage}.}
\label{tab:si-iou}
\begin{tabular*}{\linewidth}{@{\hspace{\tabedge}\extracolsep{\fill}}llcccccc@{\hspace{\tabedge}}}
\toprule
\multirow{2}{*}[-0.5ex]{\textbf{Ranking}} & \multirow{2}{*}[-0.5ex]{\textbf{Region}} & \multicolumn{3}{c}{\textbf{MAP@100}} & \multicolumn{3}{c}{\textbf{Family Recall@100}} \\
\cmidrule(lr){3-5}\cmidrule(l){6-8}
 & & \textbf{0.3} & \textbf{0.5} & \textbf{0.7} & \textbf{0.3} & \textbf{0.5} & \textbf{0.7} \\
\midrule
ProTrek-650M & Complete & 39.29 & 29.97 & 23.30 & 48.26 & 34.89 & 23.17 \\
ProTrek-650M & Grounder & 46.95 & 41.56 & 34.66 & 70.00 & 64.69 & 57.11 \\
RegionSeek & Complete & 58.88 & 44.33 & 32.20 & 60.39 & 43.22 & 28.57 \\
RegionSeek & Grounder & \textbf{73.59} & \textbf{66.07} & \textbf{55.97} & \textbf{89.23} & \textbf{82.61} & \textbf{73.44} \\
\bottomrule
\end{tabular*}
\end{table}

\subsection{\texorpdfstring{Localization without the grounder}{Localization without the grounder}}
\label{sec:si-boundary-heads}
RegionSeek localizes with a separate grounder. This section tests whether lighter localizers can replace it. Boundary heads trained into the retriever sharpen the boundaries but cost ranking; light localizers on a frozen retriever come close to the grounder at a small fraction of its time; at the scale of the final model, however, the grounder leads clearly. The two therefore combine into a three-stage search that balances accuracy and time: the retriever ranks the library, the grounder localizes the 20 highest-ranked proteins of each query and the curve detector the rest, which stays within 0.27 grounded-retrieval MAP@100 points of grounding all 100 and cuts the time per query including retrieval from 8.28 to 1.69 s (Table~\ref{tab:si-funnel}).

\textbf{Localizers.} Three localizers predict a region without the grounder; each scores every residue as a start and an end and decodes the interval $[i,j]$, $i\le j$, that maximizes $s_i+e_j$, without a threshold. \emph{Joint boundary heads} are trained into the retriever: 4M-Span adds two text-conditioned boundary heads to 2M and trains on another 1.92M examples, 3.84M in total. Two small residual MLPs map the pooled text vector to unit query vectors $q_s$ and $q_e$, and each residue receives start and end scores $s_i=\lambda u_i^\top q_s$ and $e_i=\lambda u_i^\top q_e$ with a learned scale $\lambda$. Training adds to the retriever loss the mean of two cross-entropy terms whose targets are the first and last residues of the label's annotated regions on the protein; each softmax runs over the residues of that protein and of the other proteins in the batch that do not carry the label, so the scores are comparable across proteins. The model starts from the weights of 2M at step 10,000 with a new optimizer state and continues with the same recipe (Supp.~\ref{sec:si-retriever-training}) for 10,000 steps; ranking still uses MaxSim. The other two leave a retriever and its index unchanged. \emph{Query heads} map the frozen text tokens to start and end vectors scored against the stored residue vectors of the frozen 4M (0.93M parameters, trained on 1.92M examples). The \emph{curve detector} reads, for each text--protein pair, three residue-score curves of the frozen 4M: the maximum cosine similarity over text tokens (Eq.~\eqref{eq:residue}), the mean of the three largest, and the mean over all tokens. Its 12,338-parameter network standardizes the channels and applies four dilated 1D convolutions (kernel 15, dilations 1, 2, 4 and 8, 16 channels, GELU) and a $1\times1$ convolution that outputs start and end logits. It is trained with Gaussian targets ($\sigma=6$) and a softmax over the protein's residues on 0.44M pairs, for 8,000 steps of 256 pairs; kernel size, depth and $\sigma$ are selected on validation among 18 configurations. For a matched comparison, Tables~\ref{tab:si-boundary-scale} and~\ref{tab:si-localizers} (upper blocks) use a separate grounder, initialized from 2M and trained on 1.92M examples like the joint heads; RegionSeek's final grounder appears only in the last block of Table~\ref{tab:si-localizers}. Readouts and thresholds for the test comparisons are selected on all 43,402 validation pairs (including all-positive pairs) by the fraction reaching IoU $\geq 0.5$: the range fraction for every retriever without boundary heads (0.55 for 2M and 0.5 for 4M; on 4M, the global threshold and maximum subarray select 0.3 and 0.35), and for 4M-Span the boundary interval, which has no tuned parameter.\colorlet{hm}{black}
\begin{table}[t]
\centering\scriptsize
\setlength{\tabcolsep}{1.5pt}
\renewcommand{\arraystretch}{1.08}
\caption{\textbf{Boundary heads trained into the retriever.} Test split. Every row ranks with its own retriever; Table~\ref{tab:si-localizers} compares localizers on one fixed ranking. The lower block uses 3.84M training examples in total, starting from UniProtKB@2M: UniProtKB@4M continues it without boundary heads, UniProtKB@4M-Span with them, and UniProtKB@2M + grounder trains a grounder from it on 1.92M examples. Localization: range fraction for UniProtKB@2M and UniProtKB@4M, boundary interval for UniProtKB@4M-Span (Supp.~\ref{sec:si-boundary-heads}). T$\to$P: text-to-protein MAP@100 and Family Recall@100 (FR). Grounding: as in Table~\ref{tab:si-localizers}; it does not depend on the ranking.}
\label{tab:si-boundary-scale}
\begin{tabular*}{\linewidth}{@{\hspace{\tabedge}\extracolsep{\fill}}lccccccc@{\hspace{\tabedge}}}
\toprule
\multirow{2}{*}[-0.5ex]{\textbf{Retriever}} & \multicolumn{2}{c}{\textbf{T$\boldsymbol{\to}$P}} & \multicolumn{3}{c}{\textbf{Grounding}} & \multicolumn{2}{c}{\textbf{Grounded}} \\
\cmidrule(lr){2-3}\cmidrule(lr){4-6}\cmidrule(l){7-8}
 & \textbf{MAP} & \textbf{FR} & \textbf{IoU .5} & \textbf{IoU .7} & \textbf{Res.\ AP} & \textbf{MAP} & \textbf{FR} \\
\midrule
\multicolumn{8}{@{\hspace{\tabedge}}l}{\textit{Initialization (1.92M examples)}} \\
UniProtKB@2M & \cellcolor{hm!14}56.74 & \cellcolor{hm!17}89.32 & \cellcolor{hm!5}65.33 & \cellcolor{hm!5}52.06 & \cellcolor{hm!3}79.66 & \cellcolor{hm!9}38.57 & \cellcolor{hm!5}60.17 \\
\midrule
\multicolumn{8}{@{\hspace{\tabedge}}l}{\textit{3.84M training examples}} \\
UniProtKB@4M & \cellcolor{hm!25}\textbf{60.31} & \cellcolor{hm!25}\textbf{89.95} & \cellcolor{hm!3}65.15 & \cellcolor{hm!3}51.25 & \cellcolor{hm!9}80.89 & \cellcolor{hm!25}\textbf{41.23} & \cellcolor{hm!3}59.52 \\
UniProtKB@4M-Span & \cellcolor{hm!3}52.84 & \cellcolor{hm!3}88.18 & \cellcolor{hm!25}\textbf{67.71} & \cellcolor{hm!25}\textbf{58.62} & \cellcolor{hm!25}\textbf{83.93} & \cellcolor{hm!3}37.53 & \cellcolor{hm!25}\textbf{65.53} \\
UniProtKB@2M + grounder & \cellcolor{hm!14}56.74 & \cellcolor{hm!17}89.32 & \cellcolor{hm!19}67.01 & \cellcolor{hm!16}55.56 & \cellcolor{hm!21}83.14 & \cellcolor{hm!24}41.02 & \cellcolor{hm!25}65.44 \\
\bottomrule
\end{tabular*}
\end{table}
\colorlet{hm}{black}
\begin{table*}[t]
\centering\scriptsize
\setlength{\tabcolsep}{3.5pt}
\renewcommand{\arraystretch}{1.08}
\caption{\textbf{Localizers on a fixed ranking.} Test split. Rows of the upper four blocks rank with UniProtKB@4M and differ only in how the region is predicted; rows of the last block rank with \protect\rsret{} and are shaded on their own; hybrid (top $k$) grounds the $k$ highest-ranked proteins and uses the curve detector for the rest. Extra examples: training examples of the localizer beyond its initialization. Grounding: fraction of the 33,160 relevant pairs whose region reaches each IoU, and residue AP over the 32,544 whose region does not cover the protein. Time: ms per query to localize the top 100 on one A40, excluding text encoding. $^\dagger$Needs the separate index of UniProtKB@4M-Span. $^\ddagger$Controlled-scale curve detector (0.44M pairs) used in the ablation controls of Supps.~\ref{sec:si-region-in-context} and~\ref{sec:si-boundary-heads}; the final-scale detector (5.28M pairs) appears in the last block. Localizers and selection: Supp.~\ref{sec:si-boundary-heads}. --: none; n/a: not applicable. Values in \% except time.}
\label{tab:si-localizers}
\begin{tabular*}{\linewidth}{@{\hspace{\tabedge}\extracolsep{\fill}}lllccccccc@{\hspace{\tabedge}}}
\toprule
\multirow{2}{*}[-0.5ex]{\textbf{Localizer}} & \multirow{2}{*}[-0.5ex]{\textbf{Extra examples}} & \multirow{2}{*}[-0.5ex]{\textbf{Index}} & \multicolumn{2}{c}{\textbf{Grounded}} & \multicolumn{4}{c}{\textbf{Grounding}} & \multirow{2}{*}[-0.5ex]{\textbf{Time}} \\
\cmidrule(lr){4-5}\cmidrule(lr){6-9}
 & & & \textbf{MAP} & \textbf{FamRec} & \textbf{IoU 0.3} & \textbf{IoU 0.5} & \textbf{IoU 0.7} & \textbf{Res.\ AP} & \\
\midrule
\multicolumn{10}{@{\hspace{\tabedge}}l}{\textit{Without training}} \\
Complete protein & -- & Unchanged & \cellcolor{hm!3}32.48 & \cellcolor{hm!3}40.10 & \cellcolor{hm!3}71.01 & \cellcolor{hm!3}53.93 & \cellcolor{hm!3}41.06 & n/a & n/a \\
Global threshold & -- & Unchanged & \cellcolor{hm!15}38.49 & \cellcolor{hm!14}52.98 & \cellcolor{hm!16}77.66 & \cellcolor{hm!14}60.89 & \cellcolor{hm!12}47.95 & \cellcolor{hm!15}80.89 & 1.28 \\
Range fraction & -- & Unchanged & \cellcolor{hm!20}41.23 & \cellcolor{hm!19}59.52 & \cellcolor{hm!23}81.15 & \cellcolor{hm!20}65.15 & \cellcolor{hm!16}51.25 & \cellcolor{hm!15}80.89 & 1.37 \\
Maximum subarray & -- & Unchanged & \cellcolor{hm!17}39.79 & \cellcolor{hm!17}57.36 & \cellcolor{hm!13}76.12 & \cellcolor{hm!13}60.37 & \cellcolor{hm!12}48.64 & \cellcolor{hm!15}80.89 & 1.46 \\
\midrule
\multicolumn{10}{@{\hspace{\tabedge}}l}{\textit{Light localizers}} \\
Query heads & 1.92M & Unchanged & \cellcolor{hm!16}38.82 & \cellcolor{hm!19}59.87 & \cellcolor{hm!3}70.84 & \cellcolor{hm!11}59.00 & \cellcolor{hm!15}50.83 & \cellcolor{hm!3}77.13 & 1.90 \\
Curve detector$^\ddagger$ & 0.44M & Unchanged & \cellcolor{hm!22}42.11 & \cellcolor{hm!24}65.63 & \cellcolor{hm!25}\textbf{82.02} & \cellcolor{hm!25}\textbf{68.11} & \cellcolor{hm!23}57.41 & \cellcolor{hm!24}83.48 & 3.44 \\
\midrule
\multicolumn{10}{@{\hspace{\tabedge}}l}{\textit{Trained into the retriever}} \\
Joint boundary heads & 1.92M$^\dagger$ & Separate & \cellcolor{hm!23}42.53 & \cellcolor{hm!25}\textbf{67.05} & \cellcolor{hm!21}79.79 & \cellcolor{hm!24}67.71 & \cellcolor{hm!25}\textbf{58.62} & \cellcolor{hm!25}\textbf{83.93} & 1.71 \\
\midrule
\multicolumn{10}{@{\hspace{\tabedge}}l}{\textit{Separate model}} \\
Grounder & 1.92M & Unchanged & \cellcolor{hm!25}\textbf{43.60} & \cellcolor{hm!24}65.88 & \cellcolor{hm!22}80.52 & \cellcolor{hm!23}67.01 & \cellcolor{hm!21}55.56 & \cellcolor{hm!22}83.14 & 8,108 \\
\midrule
\multicolumn{10}{@{\hspace{\tabedge}}l}{\textit{Final retriever (RegionSeek ranking)}} \\
Complete protein & -- & Unchanged & \cellcolor{hm!3}44.33 & \cellcolor{hm!3}43.22 & \cellcolor{hm!3}71.01 & \cellcolor{hm!3}53.93 & \cellcolor{hm!3}41.06 & n/a & n/a \\
Curve detector & 5.28M & Unchanged & \cellcolor{hm!16}57.51 & \cellcolor{hm!21}74.84 & \cellcolor{hm!18}83.96 & \cellcolor{hm!18}72.46 & \cellcolor{hm!18}61.76 & \cellcolor{hm!3}88.19 & 4.65 \\
Hybrid (top 20) & 5.28M & Unchanged & \cellcolor{hm!25}65.80 & \cellcolor{hm!25}81.80 & \cellcolor{hm!22}87.59 & \cellcolor{hm!22}77.71 & \cellcolor{hm!22}67.57 & \cellcolor{hm!15}90.28 & 1,654 \\
Grounder & 5.28M & Unchanged & \cellcolor{hm!25}66.07 & \cellcolor{hm!25}82.61 & \cellcolor{hm!25}90.35 & \cellcolor{hm!25}81.60 & \cellcolor{hm!25}71.31 & \cellcolor{hm!25}92.06 & 8,246 \\
\bottomrule
\end{tabular*}
\end{table*}

\textbf{Boundary heads in the retriever.} Table~\ref{tab:si-boundary-scale} compares 4M-Span on the test split, with the readouts and thresholds selected on validation, against 4M, trained on as many examples without boundary heads, and against 2M with this matched grounder, which equals it in total training examples; the final grounder of Table~\ref{tab:main-results}, trained on 5.28M examples including UniParc, would favor the two-stage rows. The boundary interval of 4M-Span localizes the relevant pairs better than the grounder at IoU 0.5 and 0.7 (67.71\% and 58.62\%, against 67.01\% and 55.56\% for the grounder), and its residue AP from interval probabilities is 83.93\%, against 83.14\%. Its own ranking is weaker (text-to-protein MAP@100 52.84\%, against 60.31\% for 4M), so its grounded-retrieval MAP@100 is 37.53\%.

\textbf{Light localizers on a fixed ranking.} Table~\ref{tab:si-localizers} holds the ranking of 4M fixed and compares its three thresholded readouts, the query heads, the curve detector, the boundary interval of 4M-Span, which thereby loses its ranking cost, and the grounder. Range fraction remains the best thresholded readout on the test split (41.23\% grounded-retrieval MAP@100, against 38.49\% for the global threshold and 39.79\% for maximum subarray). The boundary interval gives 42.53\% grounded-retrieval MAP@100, against 43.60\% with the grounder (difference $-$1.06 points, 95\% CI $-$1.85 to $-$0.26), and 67.05\% grounded Family Recall@100, against 65.88\%, and localizes the top 100 in 1.71 ms per query instead of 8.11 s, at the price of a second residue index of 2.28 GB on the GPU. The query heads localize worse than the thresholded readout (38.82\% against 41.23\% grounded-retrieval MAP@100). The curve detector comes within 1.49 grounded-retrieval MAP@100 points of the grounder (42.11\% against 43.60\%; 95\% CI of the difference $-$2.25 to $-$0.73) at 3.44 ms per query, with comparable grounded Family Recall@100 (65.63\%). It reaches IoU $\geq 0.5$ for more of the relevant pairs than the grounder (68.11\% against 67.01\%) because it does better on regions covering at least 60\% of the protein (95.11\% against 88.73\%), whereas the grounder leads on regions covering 10--30\% and 30--60\% (42.55\% against 37.97\%, and 63.38\% against 58.34\%). It exceeds the thresholded readout of the same scores by 0.88 grounded-retrieval MAP@100 points (0.26 to 1.50) and 6.12 Family Recall@100 points (4.39 to 7.91). Its design matters little (Table~\ref{tab:si-curve-ablation}): on validation the 18 configurations lie within 4 points of each other, and training on 1.92M pairs, as many as the grounder, for 35,250 steps (the same number of passes) with a grid of 34 configurations (up to six layers and 64 channels) selects a 37,954-parameter network (kernel 9, five layers, 32 channels) whose test results are within 0.9 points of the 0.44M detector. We use the 0.44M detector; for the retrievers compared in Supp.~\ref{sec:si-region-in-context}, a detector is trained on each retriever's curves with the same 0.44M examples and 18 configurations and selected by the same rule. A single input curve already gives 67.02\% to 67.29\% of test pairs at IoU $\geq 0.5$, against 68.11\% with all three and 53.93\% for the complete protein, and grounded-retrieval MAP@100 and Family Recall@100 do not differ between input subsets (all 95\% CIs of the difference to the three-curve detector include zero). Times are medians over three rotated passes of each pass's median over 200 queries, without the shared text encoding; the grounder processes proteins one at a time.\begin{table*}[t]
\centering\scriptsize
\renewcommand{\arraystretch}{1.08}
\caption{\textbf{Curve detector design.} Residue-score curves and ranking of UniProtKB@4M, as in Table~\ref{tab:si-localizers}. Top: fraction of validation pairs with IoU $\geq 0.5$ for each value of a design dimension, best over the others, for 18 configurations trained on 0.44M pairs and 34 trained on 1.92M (the same number of passes). Middle: test results of the two selected networks. Bottom: the 0.44M network with each subset of the three input curves. Network: kernel size, layers, channels ($\sigma=6$). Res.\ AP: from the interval probabilities. $^\ddagger$The reported detector. --: not in that grid; bold: selected on validation.}
\label{tab:si-curve-ablation}
\setlength{\tabcolsep}{0pt}
\begin{tabular*}{\linewidth}{@{\hspace{\tabedge}\extracolsep{\fill}}l*{13}{c}@{\hspace{\tabedge}}}
\toprule
\multirow{2}{*}[-0.5ex]{\textbf{Training (validation)}} & \multicolumn{3}{c}{\textbf{Kernel}} & \multicolumn{4}{c}{\textbf{Layers}} & \multicolumn{3}{c}{\textbf{Target $\boldsymbol{\sigma}$}} & \multicolumn{3}{c}{\textbf{Channels}} \\
\cmidrule(lr){2-4}\cmidrule(lr){5-8}\cmidrule(lr){9-11}\cmidrule(l){12-14}
 & 5 & 9 & 15 & 3 & 4 & 5 & 6 & 1.5 & 3 & 6 & 16 & 32 & 64 \\
\midrule
0.44M, 18 configurations & 62.86 & 63.66 & \textbf{64.27} & 63.65 & \textbf{64.27} & -- & -- & 63.42 & 64.08 & \textbf{64.27} & \textbf{64.27} & -- & -- \\
1.92M, 34 configurations & 63.29 & \textbf{64.74} & 64.46 & 63.87 & 64.22 & \textbf{64.74} & 64.43 & 63.62 & 64.46 & \textbf{64.74} & 64.22 & \textbf{64.74} & 64.60 \\
\bottomrule
\end{tabular*}
\\[6pt]
\setlength{\tabcolsep}{3pt}
\begin{tabular*}{\linewidth}{@{\hspace{\tabedge}\extracolsep{\fill}}lcccccccccc@{\hspace{\tabedge}}}
\toprule
\multirow{2}{*}[-0.5ex]{\textbf{Examples}} & \multirow{2}{*}[-0.5ex]{\textbf{Network}} & \multirow{2}{*}[-0.5ex]{\textbf{Steps}} & \multirow{2}{*}[-0.5ex]{\textbf{Params}} & \multirow{2}{*}[-0.5ex]{\textbf{Val.\ IoU .5}} & \multicolumn{2}{c}{\textbf{Grounded}} & \multicolumn{3}{c}{\textbf{IoU}} & \multirow{2}{*}[-0.5ex]{\textbf{Res.\ AP}} \\
\cmidrule(lr){6-7}\cmidrule(lr){8-10}
 & & & & & \textbf{MAP} & \textbf{FamRec} & \textbf{.3} & \textbf{.5} & \textbf{.7} & \\
\midrule
0.44M$^\ddagger$ & 15 / 4 / 16 & 8,000 & 12,338 & 64.27 & 42.11 & 65.63 & 82.02 & 68.11 & 57.41 & 83.48 \\
1.92M & 15 / 4 / 16 & 7,500 & 12,338 & 64.15 & 42.03 & 65.63 & 81.96 & 67.59 & 57.14 & 83.29 \\
1.92M & 15 / 4 / 16 & 35,250 & 12,338 & 64.13 & 42.11 & 65.34 & 81.78 & 67.95 & 57.32 & 83.52 \\
1.92M & 9 / 5 / 32 & 7,500 & 37,954 & 64.20 & 42.45 & 66.08 & 81.79 & 68.09 & 57.22 & 83.52 \\
1.92M & 9 / 5 / 32 & 35,250 & 37,954 & 64.74 & 42.12 & 66.30 & 81.15 & 68.50 & 57.60 & 83.63 \\
\bottomrule
\end{tabular*}
\\[6pt]
\setlength{\tabcolsep}{3pt}
\begin{tabular*}{\linewidth}{@{\hspace{\tabedge}\extracolsep{\fill}}ccccccccccc@{\hspace{\tabedge}}}
\toprule
\multicolumn{3}{c}{\textbf{Input channels}} & \multirow{2}{*}[-0.5ex]{\textbf{Params}} & \multirow{2}{*}[-0.5ex]{\textbf{Val.\ IoU .5}} & \multicolumn{2}{c}{\textbf{Grounded}} & \multicolumn{3}{c}{\textbf{IoU}} & \multirow{2}{*}[-0.5ex]{\textbf{Res.\ AP}} \\
\cmidrule(r){1-3}\cmidrule(lr){6-7}\cmidrule(lr){8-10}
\textbf{Max} & \textbf{Top-3} & \textbf{Mean} & & & \textbf{MAP} & \textbf{FamRec} & \textbf{.3} & \textbf{.5} & \textbf{.7} & \\
\midrule
$\checkmark$ & $\times$ & $\times$ & 11,858 & 64.13 & 42.10 & 65.25 & 81.27 & 67.25 & 56.90 & 83.13 \\
$\times$ & $\checkmark$ & $\times$ & 11,858 & 64.21 & 42.16 & 65.12 & 81.15 & 67.02 & 56.97 & 83.07 \\
$\times$ & $\times$ & $\checkmark$ & 11,858 & 64.06 & 42.19 & 65.82 & 81.50 & 67.29 & 56.95 & 83.32 \\
$\checkmark$ & $\checkmark$ & $\times$ & 12,098 & 64.46 & 42.09 & 65.42 & 81.68 & 67.86 & 57.28 & 83.31 \\
$\checkmark$ & $\times$ & $\checkmark$ & 12,098 & 64.32 & 42.27 & 65.36 & 82.03 & 68.26 & 57.99 & 83.36 \\
$\times$ & $\checkmark$ & $\checkmark$ & 12,098 & 64.07 & 42.28 & 65.68 & 81.81 & 67.94 & 57.59 & 83.31 \\
\midrule
$\checkmark$ & $\checkmark$ & $\checkmark^\ddagger$ & 12,338 & 64.27 & 42.11 & 65.63 & 82.02 & 68.11 & 57.41 & 83.48 \\
\bottomrule
\end{tabular*}
\end{table*}

\textbf{Final scale and a hybrid.} At the scale of the final model the grounder's advantage is larger: ranked by \rsret{}, a curve detector trained on 5.28M pairs of its residue-score curves (78,498 parameters, selected on validation among 34 configurations) gives 57.51\% grounded-retrieval MAP@100, against 66.07\% for the final grounder (8.56 points, 95\% CI 7.66 to 9.48; Table~\ref{tab:si-localizers}), which is why RegionSeek localizes with the grounder. The two combine: grounding the 20 highest-ranked proteins of each query, the smallest number within 0.5 points of grounding all 100 on validation, and using the curve detector for the rest gives 65.80\%, 0.27 points below grounding all 100 (95\% CI 0.19 to 0.37), at 1.69 s per query including retrieval (Table~\ref{tab:si-funnel}). Unlike a retrieve-and-rerank cascade, the combination leaves the ranking unchanged and adds no separate protein encoder or index for the cheap stage. The light operating point requires residue-level scores: on the residue scores of the single-vector 2M-Pool-Whole, the same detector reaches IoU $\geq 0.5$ for 54.50\% of pairs, close to the complete protein (53.93\%; Supp.~\ref{sec:si-e-positives}), and on ProTrek-650M's residue scores 55.44\%.

\textbf{Storage, time and localization.} Table~\ref{tab:si-funnel} extends the hybrid with a second setting, how the residue index is stored; across settings with the grounder on the top 20 or more proteins, grounded-retrieval MAP@100 stays within 1.9 points of the grounder alone on FP32 vectors (within 0.8 points for FP32 vectors, 4-bit residuals and recomputation), while time and storage change by orders of magnitude. The compressed forms use ColBERTv2-style residual codes~\cite{santhanam2022colbertv2}: the library is ranked by centroid lookup and only the top 100 proteins are decompressed, so the decompressed residue scores serve both rescoring and the curve detector. With the grounder on the top 20, 4-bit residuals give 65.36\% grounded-retrieval MAP@100 at the speed of FP32 vectors and one seventh of their storage (65.80\%); 2-bit and 1-bit residuals store less at a further cost in accuracy, and recomputing the residue vectors of the top 100 with the protein tower keeps 65.44\% while storing only centroid ids, at 7.5 s per query; recomputation also reads the protein sequences, which the grounder needs as well.

\colorlet{hm}{black}
\begin{table*}[t]
\centering\scriptsize
\setlength{\tabcolsep}{3pt}
\renewcommand{\arraystretch}{1.12}
\caption{\textbf{Storage, time and localization.} Grounded-retrieval MAP@100 and time per query of the hybrid on the ranking of \protect\rsret{}: the grounder localizes the $k$ highest-ranked proteins and the curve detector the rest. FP32 scores the full residue index; the compressed forms rank the library by centroid lookup and decompress, rescore and localize only the top 100, and recomputation re-encodes these 100 proteins with the protein tower, storing only centroid ids. B/protein: test library (ProTrek-650M: 4,096; Table~\ref{tab:si-storage}). Time per query: retrieval measured end to end on one A40, including text encoding (500 queries for recomputation, 4,357 otherwise), plus, for $k<100$, the measured curve-detector time and $k$ times the grounder's measured time per protein, and for $k=100$ the grounder's measured total (Table~\ref{tab:si-localizers}). The table reports the full fixed grid; the highlighted top-20 operating point is selected on validation (Supp.~\ref{sec:si-boundary-heads}).}
\label{tab:si-funnel}
\begin{tabular*}{\linewidth}{@{\hspace{\tabedge}\extracolsep{\fill}}lrcccccc@{\hspace{\tabedge}}}
\toprule
\textbf{Residue index} & \textbf{B/protein} & \textbf{$k=0$} & \textbf{$k=5$} & \textbf{$k=10$} & \textbf{$k=20$} & \textbf{$k=50$} & \textbf{$k=100$} \\
\midrule
FP32 & 166,007 & 57.51 / 37.6\,ms & 64.70 / 449.9\,ms & 65.36 / 862.2\,ms & 65.80 / 1.69\,s & 66.00 / 4.16\,s & 66.07 / 8.28\,s \\
4-bit residuals & 22,666 & 57.15 / 31.7\,ms & 64.23 / 444.0\,ms & 64.91 / 856.3\,ms & 65.36 / 1.68\,s & 65.57 / 4.15\,s & 65.63 / 8.27\,s \\
2-bit residuals & 12,291 & 57.09 / 32.2\,ms & 63.73 / 444.5\,ms & 64.38 / 856.8\,ms & 64.84 / 1.68\,s & 65.06 / 4.16\,s & 65.12 / 8.27\,s \\
1-bit residuals & 7,104 & 56.26 / 31.7\,ms & 63.16 / 444.0\,ms & 63.78 / 856.3\,ms & 64.25 / 1.68\,s & 64.49 / 4.15\,s & 64.56 / 8.27\,s \\
Recomputed & 1,916 & 57.18 / 5.87\,s & 64.36 / 6.28\,s & 65.01 / 6.69\,s & 65.44 / 7.52\,s & 65.65 / 9.99\,s & 65.72 / 14.11\,s \\
\bottomrule
\end{tabular*}
\end{table*}

\section{Queries not derived from InterPro}
\label{sec:si-non-interpro}%
The benchmark queries are InterPro descriptions. This section tests queries written independently of InterPro: mechanism descriptions from the Mechanism and Catalytic Site Atlas (M-CSA), which come with residue-level truth, and the names and definitions of GO molecular-function terms. RegionSeek's grounder ranks a catalytic residue first more often than ProTrek-650M's readout (12.33\% of pairs against 2.24\%) and an amino-acid prior, and less often with another enzyme's text (Supp.~\ref{sec:si-mcsa-catalytic}); in retrieval, \rsplus{} ranks above ProTrek-650M with both kinds of text (Supp.~\ref{sec:si-go-mcsa-retrieval}).

\label{sec:si-mcsa}
\subsection{Catalytic residues from mechanism text}
\label{sec:si-mcsa-catalytic}
We pair each M-CSA entry whose reference UniProt sequence has at most 1,022 residues with that sequence (892 pairs, 887 proteins) and use the entry's mechanism description as the query, with the enzyme name, EC numbers and numbered residue mentions masked by rule-based patterns. Positives are the entry's 4,433 catalytic residues, on average 1.52\% of a protein. Table~\ref{tab:si-mcsa} reports whether any catalytic residue is among the top 1, 3 or 10 residues. Intervals are paired bootstrap CIs over pairs with 10,000 resamples.

The grounder ranks a catalytic residue first for 12.33\% of the pairs, about five times the ProTrek-650M readout (2.24\%; difference 10.09 points, 95\% CI 7.74 to 12.44). The scores depend on the text: with the mechanism text of another entry whose EC class differs, on the same proteins, the grounder's top-1 rate falls from 12.33\% to 10.20\%, its top-3 rate from 23.21\% to 18.61\% and its top-10 rate from 44.73\% to 32.17\% (difference 12.56 points, 8.97 to 16.14).

An amino-acid prior scores each residue by its amino acid's enrichment among Swiss-Prot active-site residues~\cite{uniprot2025}, counted without the 887 proteins. The grounder ranks a catalytic residue first more often, by 4.41 top-1 points (2.04 to 6.75) and 4.16 top-3 points (0.95 to 7.41). The two are complementary: their product combines position and residue type and reaches 19.39\% top-1 and 34.75\% top-3.

Precomputed InterPro active-site annotations (PIRSR, CDD and SFLD features~\cite{blum2025interpro}) cover 1,791 of the 4,433 catalytic residues (40.40\%) and at least one catalytic residue in 513 of the 892 pairs; counting every InterPro residue site, including binding and metal sites, they cover 2,888 (65.15\%) and 711 pairs. Of the remaining 181 pairs, 139 have no InterPro residue site at all. On these 139 pairs (Table~\ref{tab:si-mcsa}, right), the grounder reaches 12.95\% top-1, ahead of the amino-acid prior by 6.40 points (0.77 to 12.42) and of the ProTrek-650M readout by 10.79 (4.32 to 17.27); the product of grounder and prior reaches 31.65\% top-3.

\subsection{Retrieval with GO terms and mechanism text}
\label{sec:si-go-mcsa-retrieval}
Table~\ref{tab:si-mcsa-e2e} compares \rsplus{} (Supp.~\ref{sec:si-protrek-continuations}) with ProTrek-650M in retrieval with the same two kinds of text; both are trained on Swiss-Prot proteins, which form the M-CSA library. With the 163 GO terms over the test library, \rsplus{} reaches 44.18\% text-to-protein MAP@100, against 39.97\% for ProTrek-650M. With M-CSA mechanism text over the Swiss-Prot proteins of the entries' EC numbers, it reaches 31.71\% MAP@100, against 28.74\%.

\end{document}